\documentclass[times,twocolumn,final,longtitle]{elsarticle}
\usepackage[T1]{fontenc}
\usepackage[utf8]{inputenc} %

\usepackage{medima}
\usepackage{framed,multirow}
\usepackage{threeparttable}
\usepackage{booktabs}
\usepackage{amsmath}
\usepackage{captcont}

\usepackage{amssymb}
\usepackage{latexsym}

\usepackage{url}
\usepackage{xcolor}
\usepackage{soul}
\definecolor{accepted}{RGB}{170,235,170}
\DeclareRobustCommand{\hlg}[1]{#1}%

\usepackage{hyperref}

\definecolor{newcolor}{rgb}{.8,.349,.1}

\usepackage[switch]{lineno}%

\journal{Medical Image Analysis}

\makeatletter
\def\stmtitleheader{}
\def\ps@MEDIMATitle{\let\@oddhead\@empty\let\@evenhead\@empty\let\@oddfoot\@empty\let\@evenfoot\@empty}
\let\ps@pprintTitle\ps@MEDIMATitle
\def\ps@headings{%
  \def\@evenhead{{\titleheaderfont\rlap{\thepage}\hfill\@verso\hfill\mbox{}}}%
  \def\@oddhead{{\titleheaderfont\mbox{}\hfill\@verso\hfill\llap{\thepage}}}%
  \let\@oddfoot\relax\let\@evenfoot\relax}
\def\snm#1{#1}
\def\articleinfobox{\parbox[t]{.25\textwidth}{\vspace*{0pt}\unhbox\keybox}}
\renewenvironment{abstract}{\global\setbox\absbox=\vtop\bgroup
  \hsize=\textwidth\leftskip=.335\textwidth\noindent\unskip\ignorespaces}{\egroup}
\makeatother
\hypersetup{hidelinks}
\begin{document}

\verso{Bai \textit{et~al.}}

\begin{frontmatter}

\title{MVAA: A Global Benchmark for Mitral Valve Segmentation Across Multi-modality Cardiac Imaging}

\author[1]{Jieyun \snm{Bai}}

\author[2]{Jiake \snm{Li}}

\author[1]{Qinyuan \snm{Zeng}}

\author[2]{Bo \snm{Deng}}

\author[3]{Rodrigo \snm{Medell\'{i}n-Robles}}

\author[1]{Chingyi \snm{Ho}}

\author[4,5]{Mohamed \snm{Hammad}}

\author[60]{Yashu \snm{Liu}}

\author[6,7]{Han \snm{Wu}}

\author[6,8,9]{Dinggang \snm{Shen}}

\author[10]{Jie \snm{Xu}}

\author[10]{Bowen \snm{Guo}}

\author[10]{Yi \snm{Guo}}

\author[10]{Yuanyuan \snm{Wang}}

\author[10]{Zeju \snm{Li}}

\author[11]{Matej \snm{Gazda}}

\author[11]{David \snm{Paik}}

\author[12]{Zhuohang \snm{Li}}

\author[13]{Hongshun \snm{Ling}}

\author[14]{Harshit \snm{Agrawal}}

\author[15]{Yue \snm{Qi}}

\author[16]{Xin \snm{Yang}}

\author[17]{Asuka \snm{Shin}}

\author[18]{Kazuyuki \snm{Inoue}}

\author[19]{Sida \snm{Chen}}

\author[19]{Bo \snm{Du}}

\author[20]{Hui \snm{Xu}}

\author[20]{Yue \snm{Zhao}}

\author[21]{Eirik \snm{Fagerbakke}}

\author[21]{Arian \snm{Ranjbar}}

\author[22]{Junxiao \snm{Chen}}

\author[23]{Sanket \snm{Kachole}}

\author[23,56,57]{Spyridon \snm{Bakas}}

\author[24]{Zi \snm{Yang}}

\author[25]{Yu \snm{Fu}}

\author[26]{Sidratul \snm{Montaha}}

\author[26]{Nilanjan \snm{Ray}}

\author[27]{Xinyu \snm{Yang}}

\author[28]{Shunsuke \snm{Kikuchi}}

\author[10]{Han \snm{Xu}}

\author[10,59]{Roland \snm{Eils}}

\author[58]{Xihe \snm{Qiu}}

\author[29]{Yingfa \snm{Li}}

\author[29,30]{Yu \snm{Gu}}

\author[31,32,33]{Julia \snm{Mellert}}

\author[32,33,34,35]{Anja \snm{Hennemuth}}

\author[36]{Jiansong \snm{Zhang}}

\author[36,37]{Linlin \snm{Shen}}

\author[38]{Durgesh Kumar \snm{Singh}}

\author[38]{Anne Schistad \snm{Solberg}}

\author[39]{Donglin \snm{Yang}}

\author[39]{Wei \snm{Hu}}

\author[40]{Hang \snm{Yang}}

\author[41,42]{Daoming \snm{Lyu}}

\author[43]{Meijing \snm{Li}}

\author[43]{Runnan \snm{He}}

\author[43]{Xiuyun \snm{Liu}}

\author[44]{Abdul \snm{Qayyum}}

\author[44]{Steven A. \snm{Niederer}}

\author[45]{Sihan \snm{Chen}}

\author[45]{Jianning \snm{Chi}}

\author[53]{Taiping \snm{Qu}}

\author[54]{Hongkai \snm{Zhang}}

\author[55]{Xiaowei \snm{Xu}}

\author[46]{Fangyijie \snm{Wang}}

\author[46]{Kathleen \snm{Curran}}

\author[1]{Hua \snm{Lu}}

\author[1]{Shengjie \snm{Liao}}

\author[1]{Yufei \snm{Zhan}}

\author[1]{Yu \snm{Zhang}}

\author[47]{Mohammad \snm{Yaqub}}

\author[48]{Karim \snm{Lekadir}}

\author[53]{Henggui \snm{Zhang}}

\author[50]{Guang \snm{Yang}}

\author[51]{Jichao \snm{Zhao}}

\author[1]{Xiaoshen \snm{Zhang}}

\author[52]{Shuo \snm{Li}}

\address[1]{Department of Cardiovascular Surgery, The First Affiliated Hospital of Jinan University, Jinan University, Guangzhou, China}

\address[2]{Jinan University, Guangzhou, China}

\address[3]{Autonomous University of Quer\'{e}taro, Quer\'{e}taro, Mexico}

\address[4]{EIAS Data Science Lab, College of Computer and Information Sciences, Prince Sultan University, Riyadh, Saudi Arabia}

\address[5]{Faculty of Computers and Information, Menoufia University, Shibin El Kom, Egypt}

\address[6]{School of Biomedical Engineering \& State Key Laboratory of Advanced Medical Materials and Devices, ShanghaiTech University, Shanghai, China}

\address[7]{Lingang Laboratory, Shanghai, China}

\address[8]{Shanghai United Imaging Intelligence Co. Ltd., Shanghai, China}

\address[9]{Shanghai Clinical Research and Trial Center, Shanghai, China}

\address[10]{School of Intelligent Medicine Institute, Fudan University, Shanghai, China}

\address[11]{Laza Medical Inc, Campbell, CA, USA}

\address[12]{School of Computer Science, Shanghai Maritime University, Shanghai, China}

\address[13]{School of Biomedical Engineering, South-Central Minzu University, Wuhan, China}

\address[14]{AIATELLA Oy, Helsinki, Finland}

\address[15]{Beijing University of Technology, Beijing, China}

\address[16]{Shenzhen University, Shenzhen, China}

\address[17]{Advanced Course in Electrical, Electronics and Information Engineering, National Institute of Technology, Oita College, Oita, Japan}

\address[18]{Department of Information Engineering, National Institute of Technology, Oita College, Oita, Japan}

\address[19]{Wuhan University, Wuhan, China}

\address[20]{Harbin Institute of Technology, Harbin, China}

\address[21]{Medical Technology \& E-health, Akershus University Hospital, Lørenskog, Norway}

\address[22]{Department of Information, The Third Affiliated Hospital of Naval Medical University, Shanghai, China}

\address[23]{Division of Computational Pathology, Department of Pathology and Laboratory Medicine, Indiana University School of Medicine, Indianapolis, IN, USA}

\address[24]{The First Hospital of Lanzhou University, Lanzhou, China}

\address[25]{Lanzhou University, Lanzhou, China}

\address[26]{Department of Computing Science, University of Alberta, Edmonton, AB, Canada}

\address[27]{National University of Singapore, Singapore}

\address[28]{Jmees Inc., Kashiwa, Chiba, Japan}

\address[29]{School of Biomedical Engineering, Capital Medical University, Beijing, China}

\address[30]{Laboratory for Clinical Medicine and Beijing Key Laboratory of Fundamental Research on Biomechanics in Clinical Application, Capital Medical University, Beijing, China}

\address[31]{Department of Computer Vision and Remote Sensing, Technische Universität Berlin, Berlin, Germany}

\address[32]{Institute for Cardiovascular Computer-assisted Medicine, Deutsches Herzzentrum der Charité, Berlin, Germany}

\address[33]{Berlin Institute for the Foundations of Learning and Data (BIFOLD), Berlin, Germany}

\address[34]{Fraunhofer Institute for Digital Medicine MEVIS, Berlin, Germany}

\address[35]{DZHK (German Centre for Cardiovascular Research), Berlin, Germany}

\address[36]{School of Computer Science and Software Engineering, Shenzhen University, Shenzhen, China}

\address[37]{Computer Vision Institute, School of Artificial Intelligence, Shenzhen University, Shenzhen, China}

\address[38]{University of Oslo, Oslo, Norway}

\address[39]{Chongqing Normal University, Chongqing, China}

\address[40]{Sichuan University of Science and Engineering, Yibin, China}

\address[41]{School of Computer Science and Engineering, Sichuan University of Science and Engineering, Zigong, Sichuan, China}

\address[42]{Sichuan Engineering Research Center for Big Data Visual Analytics, Sichuan University of Science and Engineering, Yibin, China}

\address[43]{Tianjin University, Tianjin, China}

\address[44]{Imperial College London, London, United Kingdom}

\address[45]{School of Robotics Science and Engineering, Northeastern University, Shenyang, China}

\address[46]{University College Dublin, Dublin, Ireland}

\address[47]{Mohamed bin Zayed University of Artificial Intelligence, Abu Dhabi, United Arab Emirates}

\address[48]{Institució Catalana de Recerca i Estudis Avançats (ICREA) 
\& Universitat de Barcelona, Spain}

\address[50]{Department of Bioengineering, Imperial College London, London, United Kingdom}

\address[51]{Auckland Bioengineering Institute, The University of Auckland, Auckland, New Zealand}

\address[52]{University of North Carolina at Chapel Hill, NC, USA}

\address[53]{Beijing Academy of Artificial Intelligence, Beijing, China}

\address[54]{Department of Radiology, Beijing Anzhen Hospital, Beijing Institute of Heart, Lung \& Vascular Diseases, Capital Medical University, Beijing, China} 

\address[55]{ScaDS.AI Dresden/Leipzig, Leipzig University, Leipzig, Germany} 

\address[56]{Indiana University Melvin and Bren Simon Comprehensive Cancer Center, Indianapolis, IN, USA}

\address[57]{Departments of Radiology and Imaging Sciences; Biostatistics and Health Data Science; Neurological Surgery, Indiana University School of Medicine, Indianapolis, IN, USA}

\address[58]{School of Electronic and Electrical Engineering, Shanghai University of Engineering Science, Shanghai, China}

\address[59]{Berlin Institute of Health at Charité Universitätsmedizin Berlin, Berlin, Germany}

\address[60]{College of Computer Science, Inner Mongolia University, Huhhot, China}

\begin{abstract}
Accurate mitral valve (MV) segmentation is essential for quantitative anatomical assessment, patient-specific intervention planning, and intraoperative guidance. However, existing benchmarks predominantly focus on individual imaging modalities, limiting systematic evaluation across complementary cardiac imaging representations. We introduce the Mitral Valve Anatomy Analysis (MVAA) benchmark, a multimodal challenge covering cardiac computed tomography (CT), three-dimensional transesophageal echocardiography (3D TEE), and intraoperative surgical videos. The benchmark comprises 1,167 CT volumes (127 labelled), 175 labelled 3D TEE volumes, and 1,690 surgical video frames from 102 patients (311 labelled). A total of 171 participants from 56 teams registered for the challenge, with 35 teams completing the final evaluation. We systematically analyse the ten highest-ranked solutions through quantitative and qualitative evaluation, methodological comparison, and ranking sensitivity analysis. The results reveal modality-dependent architectural patterns: nnU-Net-based frameworks predominated in volumetric segmentation, whereas pretrained visual encoders, particularly DINO- and SAM-based models, were frequently adopted for surgical video analysis. Unlabelled data were extensively exploited in CT and surgical video tasks through self-supervised and semi-supervised learning strategies. The highest mean Dice similarity coefficients (DSCs) reached 0.8536, 0.9464, and 0.8546 for CT, 3D TEE, and surgical video, respectively. Anatomical refinement and boundary-aware optimization were commonly employed in volumetric segmentation, whereas surgical video segmentation required strategies to accommodate tissue deformation, instrument occlusion, and partial visibility. The overall winning team ranked first in 82.84\% of 5,151 metric-weighting configurations, indicating substantial ranking stability under alternative evaluation schemes. Collectively, MVAA provides a reproducible benchmark and systematic methodological insights into modality-specific segmentation strategies and annotation-efficient learning, supporting the development of anatomically faithful and clinically relevant MV segmentation across complementary cardiac imaging modalities.

\end{abstract}


\end{frontmatter}

\section{Introduction}

\subsection{Clinical Background}

Mitral valve (MV) disease is a major cause of cardiovascular 
morbidity and mortality, with an increasing burden in ageing 
populations. Degenerative MV disease predominates in high-income 
countries, whereas rheumatic MV disease remains
prevalent in low- and middle-income regions 
\citep{CheQin_Global_JAHA2024}. The MV is a dynamic 
three-dimensional structure comprising the anterior and 
posterior leaflets, a saddle-shaped annulus, chordae 
tendineae, and papillary muscles. These components work 
together to regulate blood flow between the left atrium 
and ventricle. Structural or functional abnormalities of 
the mitral apparatus can result in mitral regurgitation 
or stenosis. Without timely intervention, these conditions 
may lead to ventricular dysfunction, pulmonary hypertension, 
atrial fibrillation, and heart failure. Certain anatomical 
abnormalities, including mitral valve prolapse and mitral 
annular disjunction, are also associated with ventricular 
arrhythmias and sudden cardiac death 
\citep{sabbag2022ehra}. Accurate assessment 
of leaflet morphology, annular geometry, and their spatial 
relationships is therefore important for disease 
characterisation, risk stratification, treatment planning, 
and longitudinal follow-up.

Multimodality imaging plays an important role in the 
assessment and management of MV disease 
\citep{KimDae_Multimodality_ICC2024,PraFab_Guidelines_EHJ2025}. 
Transthoracic echocardiography (TTE) is the first-line 
modality for evaluating valvular function and haemodynamic 
consequences. 3D TEE provides detailed visualisation 
of leaflet morphology, annular geometry, and leaflet 
coaptation. It also supports real-time guidance of surgical 
and transcatheter interventions 
\citep{LitSte_Guidelines_JASE2026}. Cardiac computed 
tomography (CT) provides high-resolution volumetric 
information on the mitral apparatus, annular calcification, 
and adjacent cardiac structures, making it particularly 
valuable for preprocedural planning~\citep{blanke2015multimodality}. Cardiac magnetic 
resonance (CMR) complements these modalities by 
characterising ventricular remodelling, myocardial tissue 
properties, and regurgitant volume. During surgery, 
intraoperative video provides direct visualisation of 
the exposed valve and its interactions with surgical 
instruments~\citep{lan2025surgformer}.

These imaging modalities provide complementary information 
throughout the clinical care pathway. However, quantitative 
anatomical analysis often requires manual delineation of 
thin and geometrically complex valvular structures. This 
process is time-consuming and depends on specialised 
clinical expertise. Automated segmentation offers a means 
of reducing manual effort and improving the reproducibility 
of anatomical measurements. In particular, deep learning 
has enabled automated MV segmentation and patient-specific 
anatomical reconstruction from both 3D TEE 
\citep{CarPat_DeepMitral_MICCAI2021} and cardiac CT 
\citep{zheng2024automatic}.

\subsection{Related Work}
\label{sec:related_work}

Automated MV analysis has progressed from explicit 
anatomical modelling and atlas-based segmentation towards 
deep learning, anatomy-aware optimisation, and 
annotation-efficient learning. More recently, surgical 
vision methods have extended anatomical analysis to 
intraoperative optical images. Representative methods, 
datasets, and benchmarks are summarised in 
\textbf{Table~\ref{tab:related_mv_methods_benchmarks}}.

Automated MV analysis in cardiac CT has largely been driven by 
the need for patient-specific anatomical reconstruction and 
geometrically accurate delineation of thin valvular structures. 
Early approaches relied on learning-based anatomical modelling 
to capture the morphology and spatial relationships of the 
cardiac valves \citep{ionasec2010patient}. 
The importance of geometric fidelity extends beyond segmentation 
accuracy, as variations in valve delineation can affect 
haemodynamic parameters derived from computational fluid 
dynamics \citep{vellguth2019user}. This sensitivity motivates 
segmentation strategies that preserve local anatomical details 
rather than merely maximise volumetric overlap. Deep learning 
approaches have addressed this problem by incorporating 
anatomical information at different stages of the segmentation 
process. For instance, combining probability-map prediction 
with shape extraction facilitates the recovery of valve 
morphology \citep{masuda2024cnn}, while two-stage anatomy-aware 
frameworks exploit surrounding cardiac structures to constrain 
valve localisation and segmentation \citep{zheng2024automatic}. 
The methodological emphasis has thus shifted from explicit 
anatomical modelling towards learning-based representations 
that incorporate anatomical context.

Echocardiographic MV segmentation has evolved from static 
anatomical delineation towards dynamic functional assessment, 
with increasing attention to anatomical consistency and 
annotation efficiency. Early approaches incorporated explicit 
anatomical priors through multi-atlas label fusion and 
deformable modelling to preserve leaflet morphology and 
spatial relationships \citep{pouch2014fully}. 
The introduction of deep learning reduced reliance on explicit 
geometric models, with spatially regularised convolutional 
networks and residual U-Net architectures enabling automated 
segmentation of the mitral annulus and leaflets 
\citep{andreassen2020mitral,CarPat_DeepMitral_MICCAI2021}. Subsequent 
methods incorporated physiological information through cardiac 
phase-based \hlg{pretraining} and extended anatomical coverage 
through multi-decoder architectures, supporting more 
comprehensive characterisation of the mitral apparatus 
\citep{chen2023automatic,munafo2024deep}. Dynamic segmentation 
and automated device localisation in 3D TEE have further 
extended the application of deep learning to structural 
interventions and procedural assessment 
\citep{frost2025dynamic,munafo2025mitraclip}. Beyond volumetric 
segmentation in TEE, attention-guided feature learning and 
distance-map representations have been investigated in TTE 
to improve leaflet delineation, motion tracking, and 
anatomical quantification 
\citep{wifstad2024mitral,jansen2025automated}. More recent 
studies have explored continuous geometric representations 
of mitral valve motion from 3D+T echocardiography, as well 
as motion- and topology-consistency-guided learning for 
4D ultrasound segmentation 
\citep{ivantsits2024mv,chen2025mtcnet}. Doppler-based 
computational frameworks have further connected conventional 
2D ultrasound with 3D mitral valve dynamics and cardiac 
haemodynamics \citep{bahadormanesh2026doppler}. Meanwhile, 
the limited availability of expert annotations has motivated 
alternative learning strategies, ranging from unsupervised 
neural collaborative filtering to semi-supervised 
teacher--student frameworks that exploit unlabelled frames 
throughout the cardiac cycle 
\citep{corinzia2020neural,munafo2026automatic}.

\begin{table*}[!t]
\centering
\caption{Summary of representative methods, datasets, and 
benchmarks for cardiac and mitral valve image analysis 
across different imaging modalities. The table compares 
methodological approaches, anatomical targets, and dataset 
sizes, highlighting the evolution from explicit anatomical 
modelling and atlas-based segmentation towards deep learning, 
anatomy-aware optimization, and multi-task surgical image analysis.}
\label{tab:related_mv_methods_benchmarks}

\setlength{\tabcolsep}{3pt}
\renewcommand{\arraystretch}{1.15}

\resizebox{\textwidth}{!}{
\begin{tabular}{lllll}
\toprule

\textbf{Study}
& \textbf{Modality}
& \textbf{Method}
& \textbf{Targets}
& \textbf{Size} \\

\midrule

\citet{ionasec2010patient}
& CT, TEE
& Learning-based anatomical modelling
& AV, MV
& 690 CT/1516 TEE \\

\citet{pouch2014fully}
& TEE
& Multi-atlas fusion and deformable modelling
& AML, PML
& 20 patients \\

\citet{vellguth2019user}
& CT
& Landmark-guided active surface modelling
& MV leaflets, annulus
& 10 patients \\

\citet{andreassen2020mitral}
& TEE
& CNN with spatial regularization
& MV annulus
& 111 volumes \\

\citet{corinzia2020neural}
& \hlg{TTE}
& Unsupervised neural collaborative filtering
& MV
& \hlg{39 + 46 videos}\\

\citet{gonzales2021mvnet}
& CMR
& Dual-stage ResNet-50 (MVnet)
& MV insertion points
& 38,854 images/703 patients \\

\citet{CarPat_DeepMitral_MICCAI2021}
& TEE
& Residual U-Net (DeepMitral)
& MV leaflets
& 48 volumes \\

\citet{CarPat_MVSeg_MICCAI2023}
& TEE
& Mitral valve segmentation benchmark
& AML, PML
& 175 volumes \\

\citet{chen2023automatic}
& TEE
& 3D CNN with cardiac phase \hlg{pretraining}
& MV leaflets
& 14 volumes \\

\citet{munafo2024deep}
& TEE
& Multi-decoder residual U-Net
& AML, PML, annulus
& 115 volumes  \\

\citet{masuda2024cnn}
& CT
& U-Net and DenseNet for MV shape extraction
& MV
& 1,585 images/204 patients \\

\citet{zheng2024automatic}
& CT
& Two-stage anatomy-aware segmentation
& AV, MV
& 27 volumes \\

\citet{wifstad2024mitral}
& TTE
& Attention U-Net with deep supervision
& MV leaflets, annulus
& 2,931 images/127 patients \\

\citet{jansen2025automated}
& TTE
& Distance- and classification-map prediction
& MV leaflets
& 182 patients \\

\citet{munafo2026automatic}
& \hlg{TEE}
& Teacher–student learning
& AML, PML, annulus
& 120 volumes/60 patients \\

\citet{lan2025surgformer}
& Surgical video
& Phase and instrument recognition
& Surgical phases, instruments
& 57 videos \\

\citet{mellert2026synergies}
& Surgical video
& Multi-task learning (MiTriSurv)
& MV leaflets, instruments
& 20 patients \\

\bottomrule
\end{tabular}
}

\vspace{2pt}
\begin{minipage}{\textwidth}
\footnotesize
\textit{Abbreviations:}
MV, mitral valve;
AV, aortic valve;
AML, anterior mitral leaflet;
PML, posterior mitral leaflet;
CT, computed tomography;
\hlg{CMR, cardiac magnetic resonance};
TEE, transesophageal echocardiography;
TTE, transthoracic echocardiography;
CNN, convolutional neural network.
\end{minipage}

\end{table*}

Beyond CT and echocardiography, automated MV analysis has 
extended towards dynamic functional assessment in CMR and 
anatomical scene understanding in intraoperative surgical 
videos. In cine CMR, tracking mitral insertion points 
throughout the cardiac cycle provides a means of quantifying 
annular motion and cardiac function without requiring dense 
leaflet segmentation. The feasibility of this approach was 
demonstrated using MVnet, a dual-stage ResNet-50 framework 
evaluated on 38,854 images from 703 patients 
\citep{gonzales2021mvnet}. In contrast, intraoperative video 
analysis focuses on the exposed valve and its interactions 
with surgical instruments. Existing approaches range from 
surgical phase and instrument recognition and anticipation 
to multi-task frameworks integrating leaflet segmentation, 
instrument analysis, and stereo-based geometric reconstruction 
\citep{lan2025surgformer,mellert2026synergies}. These 
developments broaden the scope of automated MV analysis 
beyond anatomical delineation, encompassing both functional 
quantification and intraoperative scene understanding.

Existing studies have established an important foundation for 
automated MV segmentation, with publicly available datasets 
providing opportunities for standardised evaluation and 
methodological comparison. The MVSeg2023 challenge, organised 
at MICCAI 2023, released 175 annotated 3D TEE volumes with 
separate labels for the anterior and posterior leaflets, 
establishing a dedicated benchmark for supervised MV 
segmentation \citep{CarPat_MVSeg_MICCAI2023}. 
Complementing this resource, a dataset of 27 annotated cardiac 
CT volumes was made available for aortic and mitral valve 
segmentation \citep{zheng2024automatic}. These resources 
provide a basis for extending benchmark-based evaluation 
across complementary imaging modalities. However, differences 
in anatomical label definitions, annotation protocols, data 
partitions, and evaluation metrics warrant further investigation 
under a common benchmarking framework\hlg{, with transparent}
\hlg{reporting of challenge design and results}~\citep{maierhein2020bias}. \hlg{Related challenges have addressed suture detection in endoscopic mitral valve repair (AdaptOR 2021)}~\citep{adaptor2021design,sharan2021suture} \hlg{and whole-heart segmentation in CT and MRI (MM-WHS)}~\citep{zhuang2019mmwhs}\hlg{, but neither covers} MV segmentation across 
cardiac CT, 3D TEE, and intraoperative surgical videos. In parallel, recent 
advances in unsupervised and semi-supervised MV segmentation 
\citep{corinzia2020neural,munafo2026automatic} provide a basis 
for investigating how unlabelled data can complement limited 
expert annotations. These developments motivate two research 
directions: systematic evaluation of MV segmentation across 
complementary imaging modalities and investigation of 
annotation-efficient learning under different levels of 
supervision.

\subsection{Technical Challenges}

\begin{figure*}[t]
    \centering
    \includegraphics[width=\textwidth]{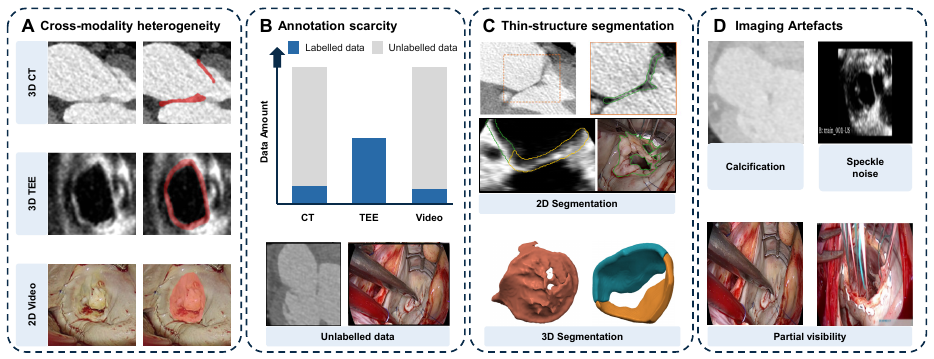}
    \caption{Principal technical challenges in multimodal 
    mitral valve segmentation. (A) Differences in image 
    formation, spatial dimensionality, and anatomical 
    label definitions across cardiac CT, 3D TEE, and 
    intraoperative surgical videos. (B) Limited expert 
    annotations and the risk of erroneous pseudo-labels 
    when exploiting unlabelled data. (C) Delineation of 
    thin valvular structures and preservation of 
    anatomical geometry. (D) Modality-specific imaging 
    artefacts, pathological variability, tissue 
    deformation, and partial anatomical visibility.}
    \label{core_challenges}
\end{figure*}

Although the underlying objective is to delineate the 
MV from surrounding structures, segmentation requirements 
differ substantially across imaging modalities. Four principal 
technical challenges are illustrated in 
\textbf{Fig.~\ref{core_challenges}}.

\begin{itemize}

    \item \textbf{Cross-modality heterogeneity.}
    Cardiac CT, 3D TEE, and intraoperative surgical 
    videos represent the MV through different image 
    formation mechanisms 
    \citep{KimDae_Multimodality_ICC2024,CarPat_DeepMitral_MICCAI2021,
    zheng2024automatic}. CT provides volumetric 
    information on tissue attenuation, whereas 3D TEE 
    depicts anatomy through acoustic reflections. 
    Surgical videos provide two-dimensional optical 
    observations of the exposed valve. Direct 
    feature sharing across modalities may therefore 
    introduce semantic ambiguity or negative transfer. 
    Conversely, excessive modality specialisation may 
    restrict the use of shared anatomical knowledge (\textbf{Fig.~\ref{core_challenges}A}).

    \item \textbf{Annotation scarcity.}
    Expert annotation of the MV is labour-intensive, 
    particularly in volumetric images where thin 
    anatomical boundaries must be delineated consistently 
    across slices 
    \citep{CarPat_DeepMitral_MICCAI2021,zheng2024automatic}. Self-supervised 
    and semi-supervised learning provide opportunities 
    to exploit unlabelled data 
    \citep{yang2023revisiting}. However, inaccurate 
    pseudo-labels may reinforce segmentation errors 
    around ambiguous boundaries and underrepresented 
    pathological structures (\textbf{Fig.~\ref{core_challenges}B}).

    \item \textbf{Thin-structure segmentation.}
    The MV leaflets are thin, curved structures with 
    irregular free edges and spatially varying 
    thickness. Their thickness may approach the 
    effective spatial resolution of volumetric 
    images, making them susceptible to partial-volume 
    effects and resolution loss during resampling 
    or feature extraction. The small proportion of 
    foreground voxels also introduces substantial 
    foreground--background imbalance 
    \citep{kervadec2021boundary}. Region-based 
    optimisation alone does not guarantee accurate 
    boundaries or preservation of local geometry 
    \citep{reinke2024metrics}. Accurate 
    segmentation therefore requires both reliable 
    anatomical localisation and precise boundary 
    delineation 
    (\textbf{Fig.~\ref{core_challenges}C}).

    \item \textbf{Imaging artefacts and partial visibility.}
    The visibility of the MV depends on the imaging 
    modality and acquisition conditions. In cardiac 
    CT, motion artefacts, partial-volume effects, 
    and calcification can obscure leaflet boundaries. 
    In 3D TEE, speckle noise, acoustic shadowing, 
    reverberation, and signal dropout may interrupt 
    anatomical boundaries 
    \citep{saric2026recommendations}. Surgical videos 
    present additional difficulties arising from 
    illumination changes, specular reflections, 
    camera motion, instrument occlusion, and tissue 
    manipulation. Pathological alterations, including 
    leaflet prolapse, thickening, and calcification, 
    further increase anatomical variability. Robust 
    segmentation requires the integration of local 
    image evidence with surrounding anatomical 
    context, without imposing restrictive shape 
    assumptions that fail to accommodate pathological 
    variation or partial visibility 
    (\textbf{Fig.~\ref{core_challenges}D}).

\end{itemize}

\subsection{Motivation and Contributions}
\label{sec:motivation}

To address these gaps, we establish the 
\textbf{Mitral Valve Anatomy Analysis (MVAA)} benchmark, 
the first dedicated multimodal challenge for MV 
segmentation across cardiac computed tomography (CT), 
three-dimensional transesophageal echocardiography (3D TEE), 
and intraoperative surgical videos. Beyond providing a unified 
evaluation framework, MVAA aims to systematically investigate 
how modality-specific imaging characteristics, limited expert 
annotations, and anatomical complexity influence the design 
and performance of contemporary segmentation methods. 
In particular, it provides an opportunity to examine the 
potential of leveraging unlabelled data and pretrained models 
to improve segmentation performance under annotation-constrained 
settings. The main contributions of this study are threefold:

\begin{enumerate}
    \item A dedicated multimodal benchmark and comprehensive 
    dataset integration.
    We establish the first dedicated benchmark for MV segmentation 
    across three complementary cardiac imaging modalities, 
    integrating multi-centre and multi-device data comprising 
    1,167 cardiac CT volumes, 175 3D TEE volumes, and 
    1,690 intraoperative surgical video frames from 102 surgical 
    recordings. Three modality-specific segmentation tasks are 
    established under standardized evaluation protocols. Notably, 
    the benchmark incorporates substantial unlabelled training data, 
    including 1,040 CT volumes and 1,379 surgical video frames, 
    providing opportunities to investigate annotation-efficient 
    and semi-supervised learning strategies.

    \item A comprehensive methodological analysis of 
    state-of-the-art solutions.
    We systematically investigate the ten highest-ranked solutions, 
    covering data preprocessing and augmentation, network 
    architectures, loss functions, pretrained representations, 
    semi-supervised learning paradigms, anatomical prior knowledge, 
    model ensembling, and post-processing strategies. Particular 
    attention is given to the use of unlabelled data and foundation 
    models, as well as the differences between modality-specific 
    and more generalizable segmentation architectures. This analysis 
    provides insights into the methodological choices that contribute 
    to competitive performance across heterogeneous imaging modalities.

    \item A systematic evaluation of segmentation performance, 
    anatomical fidelity, and ranking robustness.
    We conduct complementary quantitative and qualitative evaluations 
    using region-overlap and surface-distance metrics, including 
    the Dice similarity coefficient (DSC), Hausdorff distance (HD), 
    and average surface distance (ASD). We further examine 
    modality-dependent segmentation performance, boundary delineation, 
    and characteristic failure patterns, together with the sensitivity 
    of team rankings to different evaluation metric weightings. 
    These analyses reveal the strengths and limitations of existing 
    segmentation strategies and provide empirical evidence for 
    understanding their applicability across different imaging 
    conditions and clinical scenarios.
\end{enumerate}

\section{Materials and Setup}

\begin{table*}[ht]
\centering
\caption{Top 10 teams in the MVAA challenge, their affiliations, references, and source code.}
\label{tab:challenge-leaderboard}
\begingroup
\fontsize{8pt}{10pt}\selectfont
\setlength{\tabcolsep}{4pt}
\renewcommand{\arraystretch}{1.0}
\begin{tabular*}{\textwidth}{@{\extracolsep{\fill}}llll@{}}
\hline
Team & Affiliation & Reference & Source Code \\
\hline
Fitz  & ShanghaiTech University, Shanghai United Imaging Intelligence Co. Ltd.,  China
    & \citet{WuHan_MVAAUniSeg_MICCAISAT2026}
    & \href{https://zenodo.org/records/25433664}{Fitz (T1)} \\

FARM  & Fudan University, China
    & \citet{XuJie_From_MICCAISAT2026}
    & \href{https://zenodo.org/records/25433809}{FARM (T2)} \\

mgazda  & Laza Medical, USA
    & \citet{GazMat_GeometryAware_MICCAISAT2026}
    & \href{https://zenodo.org/records/25433895}{mgazda (T3)} \\

\hlg{MVAA\_LLL}  & Shanghai Maritime University, South-Central Minzu University, China 
    & \citet{LiYil_Mitral_MICCAISAT2026}
    & \href{https://zenodo.org/records/25433934}{\hlg{MVAA\_LLL} (T4)} \\

hars25  & AIATELLA, Helsinki, Finland
    & \citet{AgrHar_MitralValve_MICCAISAT2026}
    & \href{https://zenodo.org/records/25433962}{hars25 (T5)} \\

Deeper  & Beijing University of Technology, Shenzhen University, China
    & \citet{QiYue_HybridSupervised_MICCAISAT2026}
    & \href{https://zenodo.org/records/25434265}{Deeper (T6)} \\

SgmLab  & National Institute of Technology,  Japan
    & \citet{ShiAsu_AModalitySpecific_MICCAISAT2026}
    & \href{https://zenodo.org/records/25434296}{SgmLab (T7)} \\

Sigma & Wuhan University, China
    & \citet{CheSid_ModalitySpecific_MICCAISAT2026}
    & \href{https://zenodo.org/records/25434320}{Sigma (T8)} \\

HIT & Harbin Institute of Technology, China
    & \citet{XuHui_TaskSpecific_MICCAISAT2026}
    & \href{https://zenodo.org/records/25434341}{HIT (T9)} \\

Ahus\_AIM & Akershus University Hospital, Lørenskog, Norway
    & \citet{FagEir_Multimodal_MICCAISAT2026}
    & \href{https://zenodo.org/records/25434364}{Ahus\_AIM (T10)} \\
\hline
\end{tabular*}
\endgroup
\end{table*}

\subsection{The MVAA Challenge}
The MVAA focuses on automated segmentation of mitral valve anatomy by 
integrating data from different imaging modalities to advance accurate 
and reliable approaches for mitral valve structure segmentation. The 
challenge comprises three complementary tasks: mitral valve anatomical 
segmentation in CT, mitral valve 
segmentation in 3D TEE, and mitral valve segmentation in intraoperative surgical 
videos. This recurring biennial challenge held in conjunction with MICCAI, with the 2026 edition featuring a fixed submission deadline.

\subsubsection{Organization}

The MVAA challenge was coordinated by an international 
organizing committee led by Jieyun Bai, bringing together 
researchers from Jinan University, the University of Auckland, 
Mohamed bin Zayed University of Artificial Intelligence, 
the University of Toronto, the University of Barcelona, 
the University of Sydney, the University of Manchester, 
Chongqing Normal University, Prince Sultan University, 
and Case Western Reserve University, alongside clinical 
collaborators from the First Affiliated Hospital of Jinan 
University and other medical institutions. This interdisciplinary 
collaboration integrated expertise in artificial intelligence, 
medical image analysis, cardiac imaging, and cardiovascular 
surgery. The competition was administered through 
\href{https://www.codabench.org/competitions/15662/}
{\color{blue}Codabench}, while challenge paper submissions 
and peer reviews were coordinated through 
\href{https://openreview.net/group?id=MICCAI.org/2026/Workshop/MWM}
{\color{blue}OpenReview}. Challenge guidelines, schedules, 
and participation resources were disseminated through the 
\href{https://mwm2026.github.io/mvaa}
{\color{blue}official challenge website}, and the accepted 
challenge papers were made publicly accessible through the 
\href{https://papers.miccai.org/miccai-2026-sat/categories/\#MVAA}
{\color{blue}MICCAI 2026 Satellite Events proceedings website}
to facilitate methodological dissemination and reproducibility. 
The onsite challenge session was held on September 27, 2026, 
from 13:30 to 15:30 in Auditorium Cassin (G), as part of the 
\href{https://mwm2026.github.io/}
{\color{blue}1st MICCAI Workshop on Medical World Models}. 
The session featured 10 oral presentations and 27 poster 
presentations, providing an international forum for exchanging 
methodological advances, discussing competing approaches, 
and fostering collaboration between computational researchers 
and clinical specialists in mitral valve image analysis.

\subsubsection{Registration and Submission}
Participants were permitted to use publicly available external datasets and publicly released \hlg{pretrained} models for method development. The challenge provided training and validation datasets to support algorithm development and performance assessment. The training data were released on April 15, 2026, followed by the validation data on June 1, 2026.  Participants were required to package their algorithms as Docker containers and submit them through the designated \hlg{Codabench} platform. The scheduled evaluation period began on July 1, 2026, with the submission deadline set for August 1, 2026. Researchers affiliated with institutions represented among the organizers were permitted to participate but were ineligible for awards and excluded from the official leaderboard.

During the validation phase, teams were allowed up to five submissions per day to assess the technical validity and performance of their methods. Validation results were intended to support method development and submission verification but were not used for the final ranking. For the final evaluation, teams were required to submit executable Docker containers for evaluation on the hidden test datasets. Only the final successful Docker submission from each team was considered for ranking. The final evaluation was conducted using standardized evaluation protocols and metrics across the three tasks. Inference used one NVIDIA Tesla V100 GPU (32 GB) with 14 CPU cores, 28 GB of RAM, no network access, and a default time limit of 6 h (maximum 12 h). Submissions with missing predictions for one or more test cases were penalized by assigning \hlg{a DSC of 0 and a large penalty value for HD and ASD}, ensuring consistent treatment of incomplete results. Participants were also required to provide the source code of their implemented methods through a GitHub repository, together with the corresponding challenge paper, as prerequisites for award eligibility and further use of the data. The organizers planned to make the evaluation software and an official baseline implementation publicly available to facilitate reproducibility and fair comparison.

Throughout the challenge, access to the hidden test datasets and their ground-truth annotations was restricted exclusively to the organizers, and participating teams were not permitted to access the test annotations. All test labels were scheduled to be publicly released six months after the conclusion of the challenge. The challenge was designed as an open-call event, allowing submissions to continue after the MICCAI 2026 conference. The top 10 performing methods were to be publicly announced by the organizers, with certificates and cash awards offered to the top-performing teams, the team presenting the most innovative method, and teams providing particularly thorough method descriptions. The top 10 teams were also invited to deliver oral presentations at MICCAI 2026 and encouraged to submit extended versions of their work to the IEEE Transactions on Biomedical Engineering (TBME) Special Issue entitled ``Digital Twins, Simulation-Based AI and Medical World Models''.

\subsubsection{Participants}

The MVAA challenge attracted 171 registered participants 
from 56 teams, generating a total of 3,131 submissions 
during the validation phase. 
The validation results are publicly accessible through the 
\href{https://www.codabench.org/competitions/15662/#/results-tab}
{\color{blue}validation results page}. A total of 35 teams 
successfully completed the final evaluation on the hidden 
test datasets, with the corresponding results available 
on the 
\href{https://www.codabench.org/competitions/17301/#/pages-tab}
{\color{blue}test results page}. For this post-challenge 
report, the ten highest-ranked teams were selected for 
detailed methodological analysis and comprehensive 
performance evaluation. Their affiliations, corresponding 
publications, and source code repositories are summarized 
in \textbf{Table~\ref{tab:challenge-leaderboard}}.

\subsection{Dataset and Evaluation}
\subsubsection{Dataset}
The MVAA challenge comprises three independently constructed 
datasets, each corresponding to a distinct imaging modality 
and segmentation task: cardiac CT (Task~1), 3D TEE (Task~2), 
and intraoperative surgical video (Task~3).

\textbf{CT Dataset.} The CT dataset comprised 1,167 volumes collected from three institutions: Guangdong Provincial People's Hospital, the First Affiliated Hospital of Jinan University, and Beijing Anzhen Hospital. Of these, 127 volumes had MV annotations, whereas 1,040 were unlabelled for MV segmentation. The training set included 27 labelled and 1,040 unlabelled volumes. Specifically, 27 labelled and 1,000 unlabelled volumes were obtained from Guangdong Provincial People's Hospital, while an additional 40 unlabelled volumes were collected from Beijing Anzhen Hospital. The remaining 100 labelled volumes from the First Affiliated Hospital of Jinan University were divided into validation (30 volumes) and hidden-test (70 volumes) sets. The 27 labelled training volumes were obtained from the cardiac valve segmentation dataset published by \citet{zheng2024automatic}. All 27 scans were acquired using a Siemens SOMATOM Definition Flash CT scanner. Patient ages ranged from 38 to 76 years (mean: 57.6 years). Each volume contained 275--571 axial slices, with an in-plane matrix of $512 \times 512$ pixels and typical voxel dimensions of $0.25 \times 0.25 \times 0.50~\mathrm{mm}^3$. Two experienced radiologists annotated the volumes, with an annotation time of approximately 0.5--1.5 h per volume. The 1,000 unlabelled training volumes from Guangdong Provincial People's Hospital were obtained from ImageCAS \citep{zeng2023imagecas}, a retrospective coronary CT angiography (CCTA) dataset collected between April 2012 and December 2018. The source cohort included patients older than 18 years with a history of ischaemic stroke, transient ischaemic attack, and/or peripheral artery disease. Scans with inadequate image quality were excluded following assessment by a level III radiologist. The cohort included 414 female and 586 male patients, with mean ages of 59.98 and 57.68 years, respectively. All scans were acquired using a Siemens 128-slice dual-source CT scanner. Reconstructions at 30--40\% or 60--70\% of the cardiac cycle were selected according to coronary image quality. The images had an in-plane matrix of $512 \times 512$ pixels and an inter-slice spacing of 0.25--0.45 mm. ImageCAS provides coronary artery annotations but no MV annotations; therefore, these volumes were used as unlabelled training data for MV segmentation. An additional 40 unlabelled CT volumes were collected from Beijing Anzhen Hospital. The cohort included coronary artery calcium scoring and contrast-enhanced CCTA examinations. Calcium scoring was performed using a second-generation dual-source CT scanner (SOMATOM Definition Flash, Siemens Healthcare) with prospective ECG-triggered non-contrast acquisition at 120 kV and 3-mm section thickness. Contrast-enhanced CCTA was acquired using a 256-slice multidetector CT scanner (Revolution CT, GE Healthcare), with protocols tailored to patients' heart rate, cardiac rhythm, and body mass index. The scans covered the entire heart, with a $512 \times 512$ matrix and a reconstruction thickness of 0.625 mm. Tube voltage was set to 100 or 120 kV according to BMI, and ECG synchronization was adapted to heart rate and rhythm. Contrast medium (50--70 mL, 350--370 mg/mL) was injected at 4.5--5.0 mL/s, followed by a saline flush. These 40 volumes were used exclusively as unlabelled training data, without additional MV annotations. The validation and hidden-test sets comprised 100 labelled CT volumes from 100 patients at the Department of Cardiovascular Surgery, the First Affiliated Hospital of Jinan University. CT scans were acquired using Toshiba or Canon scanners. All patients underwent thoracoscopic cardiac valve surgery between January 3, 2023, and January 7, 2026. CT images from the Jinan University cohort were converted from DICOM to NIfTI format using pydicom and SimpleITK. Slice ordering was determined from the acquisition metadata. The volumes were cropped to the cardiac region of interest and resized to the target in-plane dimensions, with spatial metadata updated accordingly. Segmentation masks were resampled using nearest-neighbour interpolation, and all image--mask pairs were checked for spatial consistency. Reference annotations were generated using 3D Slicer. Two radiologists (Yu Zhang and Yufei Zhan), each with more than 8 years of experience in CT imaging, independently delineated the MV structures. Disagreements in anatomical boundaries and labelled regions were resolved through joint review. Unresolved cases were adjudicated by a senior radiologist (Hua Lu) with more than 15 years of experience.  The study was approved by the 
Institutional Review Board for Human Research of the 
First Affiliated Hospital of Jinan University 
(Approval No.~KY-2026-201) and Beijing Anzhen Hospital (Approval No.~KS20220585). The source dataset
 is distributed under the CC BY-NC 4.0 licence.

\textbf{TEE Dataset.} The dataset comprised 
175 labelled 3D TEE volumes from MVSeg2023, originally 
released for the Segmentation of the Mitral Valve from 
3D Transesophageal Echocardiography challenge \citep{CarPat_MVSeg_MICCAI2023}. The source dataset 
is distributed under the CC~BY-NC-ND~4.0 licence. 
The cohort included patients with clinically significant 
MV disease who underwent diagnostic echocardiography 
for intervention planning. Images were acquired by 
cardiac imaging experts using a Philips EPIQ ultrasound 
system during routine clinical examinations. 
Mid-oesophageal en-face views of the MV were obtained. 
Each case consisted of a single-frame 3D TEE volume 
acquired at end-diastole, immediately before valve 
closure, with its corresponding segmentation mask. 
Image quality was assessed by experts, and volumes 
unsuitable for reliable segmentation were excluded. 
Following the original training split, 105 volumes 
were used for training, while the remaining 70 volumes 
were divided into validation (20 volumes) and test 
(50 volumes) sets. Reference annotations were generated 
by the original MVSeg2023 contributors using a 
semi-automated approach. Initial segmentations of 
the anterior and posterior MV leaflets were obtained 
using DeepMitral \citep{CarPat_DeepMitral_MICCAI2021} and 
subsequently refined in 3D Slicer. Manual refinement 
was performed by two annotators: a senior cardiology 
fellow pursuing a PhD in MV disease under the 
supervision of mitral imaging experts, and a senior 
PhD candidate with 4 years of experience in MV 
segmentation. Both annotators reviewed and revised 
the segmentations until consensus was reached. 
The consensus masks served as the reference 
annotations. Because the original MVSeg2023 dataset had been publicly released before the MVAA challenge, prior exposure to some or all evaluation images and annotations could not be excluded. Furthermore, participating teams were permitted to use publicly available data, potentially resulting in differences in the amount of accessible labelled training information. Consequently, Task 2 was retained for methodological and descriptive performance comparisons but excluded from the overall competitive ranking. Its results should therefore be interpreted as a comparative assessment under potentially heterogeneous prior data exposure, rather than as a strictly blinded evaluation of generalization to previously unseen cases.

\textbf{Surgical Video Dataset.} The dataset 
comprised 1,690 de-identified intraoperative video frames 
retrospectively collected at the Department of Cardiovascular 
Surgery, the First Affiliated Hospital of Jinan University. 
The cohort included 102 patients who underwent thoracoscopic 
cardiac valve surgery between January 3, 2023, and January 7, 
2026. One surgical recording was collected per patient. 
The dataset was divided at the patient level into four 
non-overlapping subsets: 180 labelled training frames 
from 6 patients, 1,379 unlabelled training frames from 
45 patients, 48 validation frames from 2 patients, and 
83 hidden-test frames from 49 patients.
The inclusion criteria were: (1) age $\geq 18$ years; (2) thoracoscopic MV replacement, MV repair, or concomitant valve procedures for valvular heart disease; and (3) availability of complete intraoperative thoracoscopic recordings showing clear intracardiac exposure and manipulation of the atrioventricular valve. Patient ages ranged from 18 to 79 years, with a mean of $57.14 \pm 12.88$ years and a median of 58.50 years (interquartile range: 51.25--67.00 years).
The cohort included 64 patients who underwent thoracoscopic 
MV replacement (62.75\%) and 38 who underwent thoracoscopic 
MV repair or valvuloplasty (37.25\%). Surgical videos were 
acquired using a high-definition rigid thoracoscopic imaging 
system. The recordings captured MV inspection, repair, 
and replacement following left atriotomy. Clinical 
researchers manually selected representative frames 
covering valve exposure, leaflet traction and assessment, 
resection or trimming of diseased leaflets, annular 
suture placement, pledget seating, and implantation of 
prosthetic valves or annuloplasty rings. Extra-thoracic 
preparation and severely fogged or out-of-focus video 
segments were excluded. Before frame extraction, surgical 
recordings for the training and validation sets were 
transcoded from $3840 \times 2160$ pixels at 60 frames 
per second (fps) to $1280 \times 720$ pixels at 30~fps 
using Shutter Encoder (v19.9). Test frames were extracted 
at their native recording resolutions, including 51 frames 
at $1920 \times 1080$ pixels and 32 frames at 
$3840 \times 2160$ pixels. This partition allowed 
evaluation on unseen patients and at higher image 
resolutions than those used for model development. 
All frames were stored as lossless 8-bit RGB PNG images. 
For de-identification, burned-in timestamps, patient 
and device information, and device watermarks were 
permanently masked with black rectangles. Fixed 
picture-in-picture windows showing external operating 
room views were also masked where present. Reference 
annotations for the labelled training, validation, 
and hidden-test sets were generated by two surgeons 
(Chingyi Ho and Qinyuan Zeng), each with at least 
6 years of clinical experience. The annotation process 
was supervised by a physician (Yufei Zhan) with more 
than 10 years of clinical experience. Both annotators 
reviewed and revised the segmentations until consensus 
was reached. The consensus masks served as the final 
reference annotations. The study was approved by the 
Institutional Review Board for Human Research of the 
First Affiliated Hospital of Jinan University 
(Approval No.~KY-2026-201). The source dataset
 is distributed under the CC BY-NC 4.0 licence.

\subsubsection{Evaluation Metrics}

Segmentation performance was assessed using DSC, HD, 
and ASD\hlg{, combining overlap- and boundary-based metrics}~\citep{maierhein2024metrics}. Let $P$ and $G$ 
denote the predicted and ground-truth segmentation 
masks, respectively, and $S_P$ and $S_G$ their 
corresponding boundaries or surfaces.

\textbf{DSC} quantifies the regional overlap between 
the predicted and ground-truth segmentations:
\begin{equation}
\mathrm{DSC} =
\frac{2|P \cap G|}{|P|+|G|},
\end{equation}
where $|\cdot|$ denotes the number of pixels or voxels 
in the corresponding set.

\textbf{HD} measures the maximum discrepancy between 
the predicted and ground-truth surfaces:
\begin{equation}
\mathrm{HD} =
\max \left\{
\max_{\mathbf{x}\in S_P} d(\mathbf{x},S_G),
\max_{\mathbf{y}\in S_G} d(\mathbf{y},S_P)
\right\},
\end{equation}
where $d(\mathbf{x},S)$ denotes the minimum Euclidean 
distance from a point $\mathbf{x}$ to a surface $S$:
\begin{equation}
d(\mathbf{x},S) =
\min_{\mathbf{y}\in S}
\|\mathbf{x}-\mathbf{y}\|_2.
\end{equation}

\textbf{ASD} measures the mean bidirectional distance 
between the predicted and ground-truth surfaces:
\begin{equation}
\mathrm{ASD} =
\frac{1}{2}
\left(
\frac{\sum_{\mathbf{x}\in S_P}d(\mathbf{x},S_G)}{|S_P|}
+
\frac{\sum_{\mathbf{y}\in S_G}d(\mathbf{y},S_P)}{|S_G|}
\right),
\end{equation}
where $|S_P|$ and $|S_G|$ denote the numbers of points 
on the respective surfaces.

\hlg{For Task 2, metrics were averaged over the two leaflets within each case. If both prediction and reference were empty, DSC was set to 1 and HD and ASD to 0.}

\subsubsection{Ranking}
The overall ranking was determined using a rank-based normalization strategy integrating three evaluation metrics: DSC, HD, and ASD. For each task, teams were ranked independently for each metric, with higher DSC values and lower HD and ASD values indicating better performance; teams with identical raw metric values received the same rank. Metric ranks were converted into normalized scores ranging from 0 to 100 using the following piecewise function: $S(r)=100-40(r-1)/9$ for ranks 1--10 and $S(r)=60(35-r)/25$ for ranks 11--35. The task-level score was calculated as the arithmetic mean of the three normalized metric scores. Since Task 2 used a public dataset with an openly accessible test set, all eligible teams were assigned a fixed score of 100 points for this task, and its ranking was considered separately. The final overall score was calculated as the equally weighted average of the three task scores, according to \hlg{$\mathrm{Total\ Score}$}$=(T_1+100+T_3)/3$, with teams ranked in descending order of their final scores.

\subsubsection{Statistical Analysis}
For each evaluation metric, 
the best-performing method was compared with each of 
the remaining methods using the Wilcoxon signed-rank 
test on paired case-level results. The Holm--Bonferroni 
method was applied to adjust $P$ values for multiple 
comparisons and control the family-wise error rate 
\citep{wiesenfarth2021methods}. Differences were 
considered statistically significant at an adjusted 
$P < 0.05$.

\section{Survey of Methods}
\subsection{Baseline}
The MVAA baseline adopts a modality-specific encoder--decoder framework for automated mitral valve segmentation across three imaging modalities. For Tasks~1 and 2, residual 3D U-Net~\citep{cicek20163dunet} architectures implemented in MONAI~\citep{cardoso2022monai} are employed for volumetric CT and 3D TEE segmentation, using the base and large configurations, respectively. Both models take single-channel volumes as input and generate voxel-wise segmentation predictions. Training is performed using patches with a default region of interest of $128 \times 128 \times 128$ voxels, followed by Gaussian-blended sliding-window inference to reconstruct full-volume predictions. CT intensities are clipped to $[-1000, 1000]$ and normalized to $[0, 1]$, whereas 3D TEE intensities are scaled from $[0, 255]$ to $[0, 1]$. Random flipping and rotation are applied to both volumetric branches, with additional affine transformations and intensity perturbations for 3D TEE. The supervised objective combines Dice loss and cross-entropy loss with weights of 0.8 and 0.2, respectively. For Task~1, an exponential moving average (EMA) teacher--student framework~\citep{tarvainen2017mean} is incorporated to exploit unlabelled CT volumes through confidence-filtered pseudo-label supervision. The teacher generates pseudo-labels from weakly augmented inputs, while the student is trained using more strongly perturbed inputs, including Gaussian noise and voxel dropout. A supervised warm-up stage is followed by a gradual introduction of the unsupervised loss. Task~2 is trained in a fully supervised manner using class-balanced random cropping to improve the sampling of foreground structures, with separate segmentation classes for the anterior and posterior mitral valve leaflets. For Task~3, a two-dimensional U-Net++~\citep{zhou2020unetpp} architecture with an EfficientNet-B4~\citep{tan2019efficientnet} encoder is employed for frame-wise surgical video segmentation. Input frames are resized to $448 \times 800$ pixels and normalized using ImageNet statistics. The supervised loss combines Dice loss and focal loss, weighted at 0.7 and 0.3, respectively. To exploit unlabelled surgical frames, an EMA-based teacher--student framework is adopted, in which pseudo-labels generated from weakly augmented inputs are filtered using asymmetric foreground and background confidence thresholds and minimum-area constraints before being used to supervise the student model. Foreground-balanced sampling is further employed to address the sparse distribution of mitral valve regions. All three branches are optimized using AdamW with cosine learning-rate scheduling. During inference, volumetric predictions are reconstructed using sliding-window aggregation and converted into discrete segmentation masks using the argmax operation. For surgical video, predictions are generated independently for each frame, with horizontal and vertical flip-based test-time augmentation (TTA), followed by threshold-based binarization. The resulting segmentation masks are formatted according to the unified MVAA submission protocol~\citep{DenBo_Baseline_MICCAISAT2026}.

\subsection{Description of the top 10 Methods}

\subsubsection{Fitz}
They developed MVAA-UniSeg, a query-conditioned universal segmentation framework that integrates shared representation learning with modality-specific expert models for multimodal mitral valve segmentation. The universal network jointly processes cardiac CT and 3D TEE volumes using a shared residual encoder--decoder architecture, with separate learnable task queries for each modality. \hlg{Task identity is injected} at two levels: a \hlg{modality-private input stem} enables task-specific feature extraction from the input, while a \hlg{learnable task-prompt bank} at the bottleneck generates \hlg{a discriminative prompt} that is concatenated with the encoded features before decoding. The shared network is trained jointly on labelled CT and 3D TEE data using a combination of Dice and cross-entropy losses, with balanced sampling between the two modalities. \hlg{For the Task~2 network}, a knowledge distillation branch is incorporated, in which \hlg{frozen CT and TEE teachers generate soft targets} to supervise the universal network through a distillation loss\hlg{, with the unlabelled CT volumes used for distillation in the CT branch}. The CT expert is implemented using a full-resolution 3D nnU-Net~\citep{isensee2021nnunet} initialized with VolumeFusion-based self-supervised pretraining~\citep{wang2025volumefusion} of both the encoder and decoder \hlg{on the unlabelled CT volumes}, followed by supervised fine-tuning on labelled CT volumes. The 3D TEE expert adopts a full-resolution 3D nnU-Net with a residual encoder~\citep{isensee2024revisited} and is trained using fully supervised learning. For surgical video segmentation, a separate frame-based expert is constructed \hlg{from three model families: two} U-Net++ models \hlg{with noisy-student}~\citep{xie2020noisystudent}\hlg{ EfficientNet-B5} encoders \hlg{and a DINOv2}~\citep{oquab2023dinov2}\hlg{ ViT-B/14 encoder with a DPT}~\citep{ranftl2021dpt}\hlg{ decoder}. These models are trained using labelled and unlabelled surgical frames \hlg{with UniMatch}~\citep{yang2023revisiting}\hlg{ and FixMatch}~\citep{sohn2020fixmatch}\hlg{ for the two U-Net++ models, respectively, and with an EMA teacher for the DINOv2 model}, incorporating weak-to-strong augmentation consistency and pseudo-label supervision. During inference, the CT predictions from \hlg{two} MVAA-UniSeg \hlg{variants} and the CT expert are combined through voxel-wise foreground union, followed by largest-connected-component selection and hole filling. The 3D TEE predictions are generated using MVAA-UniSeg, with class-wise largest-connected-component selection and hole filling applied independently. Surgical video predictions are generated independently by the frame expert without additional post-processing. Finally, predictions from multiple model folds are aggregated through softmax probability averaging for volumetric segmentation and frame-level prediction aggregation for surgical video segmentation~\citep{WuHan_MVAAUniSeg_MICCAISAT2026}.

\subsubsection{FARM}

They developed a modality-specific semi-supervised segmentation framework for the three MVAA tasks, combining supervised model ensembles, offline pseudo-label generation, uncertainty-based sample selection, and task-specific refinement. For Task~1, two \hlg{independently trained five-fold branches were ensembled: a 3D full-resolution STU-Net}~\citep{huang2023stunet}\hlg{ branch fine-tuned from the released STU-Net base checkpoint, and a} MONAI Auto3DSeg~\citep{myronenko2024auto3dseg} \hlg{SegResNetDS}~\citep{myronenko2019segresnet}\hlg{ branch trained with online FixMatch consistency on 906 unlabelled CT volumes and 3D CutMix}~\citep{yun2019cutmix}\hlg{. Their mean probabilities were fused with equal weights, thresholded at 0.40, and reduced to the largest 26-connected component}. For Task~2, a fully supervised 3D SegResNet-based pipeline was developed using MONAI Auto3DSeg with MRI-style volumetric preprocessing, including foreground cropping, spacing resampling, and intensity normalization. The network was trained using five-fold cross-validation with deep-supervision Dice and cross-entropy losses. During inference, predictions from the five folds were aggregated through probability averaging, together with eight-view test-time augmentation (TTA) covering all combinations of spatial-axis flipping. Voxel-wise argmax was used to obtain the initial segmentation, followed by class-wise largest 26-connected-component selection to remove isolated false-positive regions. For Task~3, SAM3~\citep{carion2025sam3} was adopted as the base segmentation model, using the text prompt ``mitral valve'' to generate frame-level segmentation masks without requiring manual point or bounding-box prompts. The model was adapted to the surgical domain through low-rank adaptation (LoRA)~\citep{hu2021lora}, with the backbone parameters frozen, and trained using five-fold cross-validation on labelled surgical frames. The five supervised models were subsequently used to generate pseudo-labels for unlabelled frames. Four-view TTA, comprising the original image and horizontal, vertical, and combined horizontal--vertical flips, was applied, with predictions averaged in probability space after inverse transformation to the original image coordinates. Sample-level uncertainty was estimated using predictive entropy, and the lowest-uncertainty 50\% of frames were retained. A FixMatch-style confidence-filtering strategy was then applied to generate pseudo-labels, assigning foreground and background labels to pixels with predicted probabilities above 0.95 and below 0.05, respectively, while ignoring uncertain pixels. The selected pseudo-labelled frames were combined with the original labelled data for semi-supervised retraining using the same five-fold configuration. The semi-supervised objective incorporated the original SAM3 loss components, with a weighting factor of 0.5 for pseudo-labelled samples. Finally, predictions from the five semi-supervised models were ensembled using four-view TTA and binarized using \hlg{a fixed threshold of 0.35}~\citep{XuJie_From_MICCAISAT2026}.

\subsubsection{mgazda}
They developed a geometry-aware and semi-supervised ensemble framework for mitral valve segmentation across three imaging modalities, with dedicated architectures and training strategies for each task. For Task~1, a large residual-encoder nnU-Net was employed for \hlg{fully supervised} 3D CT segmentation, with a 47-channel input representation designed to explicitly encode the thin-sheet geometry of mitral valve leaflets. The input comprised normalized CT intensities, a multi-scale Gaussian derivative bank, and six additional sheetness-related features, including windowed CT intensity, maximum multi-scale sheetness response, corresponding optimal scale, and three signed Hessian eigenvalues. The Gaussian and Hessian features were computed at four spatial scales ($\sigma = 0.45$, 0.9, 1.8, and 3.6~mm) using a separable-Gaussian CUDA implementation. The models were trained using five-fold cross-validation with $192 \times 192 \times 192$ voxel patches and a combined Dice and cross-entropy objective. To augment the limited labelled data, a shape-aware CarveMix~\citep{zhang2021carvemix} strategy was introduced, in which donor regions were determined from level sets of the leaflet-label distance transform and mixed directly in the \hlg{intensity volume} before feature extraction. For Task~2, a \hlg{medium} residual-encoder nnU-Net was employed for fully supervised 3D TEE segmentation. Volumes were resampled to the median dataset spacing and trained using five-fold cross-validation with a multiclass Dice and cross-entropy loss. During inference, probability maps from the five folds were averaged before voxel-wise argmax classification. Mirroring-based test-time augmentation was restricted to \hlg{two array axes, motivated by orientation reversals found in a subset of acquisitions}. A conservative, class-specific post-processing pipeline was further applied, retaining the largest connected component and additional spatially relevant components based on their physical volume and distance from the main component, followed by geodesically restricted morphological opening to remove thin false-positive protrusions while preserving leaflet boundaries. For Task~3, three complementary segmentation profiles were constructed using a DINOv3~\citep{simeoni2025dinov3} ViT-L/16 encoder pretrained on the LVD-1689M image corpus and a dense prediction transformer (DPT) decoder. The encoder and decoder were fine-tuned using separate learning rates, with a combined Dice and focal loss. The training strategy incorporated Mean Teacher semi-supervision on 1,379 unlabelled surgical frames, using an exponential moving average (EMA) teacher with a warm-up period and progressively increased consistency loss. Pseudo-labels were accepted according to confidence thresholds for foreground and background predictions, together with a minimum-area constraint. To improve robustness to surgical instruments and tissue occlusion, 600 synthetic occlusion frames were generated by transferring annotated sutures, needles, and pledgets from other surgical videos into recipient frames, followed by masked generative adversarial network (GAN)-based inpainting within the pasted regions. Three model profiles were constructed: a standard configuration, a configuration incorporating an auxiliary three-class valve/ventricle prediction head, and a configuration combining the auxiliary head with higher-resolution inputs and \hlg{global intensity non-linear} (GIN) augmentation~\citep{ouyang2023causality}. The final video prediction ensemble combined six leave-one-video-out (LOVO) checkpoints from each profile, yielding 18 models. During inference, predictions from the original and horizontally flipped images were averaged after inverse transformation, followed by profile-specific logit calibration and probability averaging. The final segmentation masks were obtained using a foreground threshold selected from pooled out-of-fold predictions~\citep{GazMat_GeometryAware_MICCAISAT2026}.

\subsubsection{MVAA\_LLL}
They developed MV-MASeg, a modality-adaptive segmentation framework for mitral valve delineation across cardiac CT, 3D TEE, and intraoperative surgical videos, employing task-specific architectures and semi-supervised learning strategies. For Task~1, a 3D full-resolution PlainConvUNet architecture based on nnU-Net v2 was employed for binary CT segmentation. The network consists of an encoder--decoder architecture with repeated 3D convolutions, instance normalization, and LeakyReLU activations. Five-fold cross-validation was adopted, with foreground oversampling and deep supervision to optimize a combined Dice and cross-entropy loss. To exploit the available unlabelled CT volumes, a quality-guided pseudo-label self-training strategy was introduced. Five fold-specific teacher models first generated predictions for the unlabelled scans, and their outputs were evaluated using inter-model segmentation agreement, foreground confidence, boundary confidence, predicted volume consistency, and connected-component characteristics. Additional geometric constraints based on the foreground-volume distribution of the labelled cases were applied to exclude anatomically implausible predictions. A composite quality score was subsequently calculated to select high-confidence pseudo-labelled cases. The selected pseudo-labels were combined with the original labelled data to fine-tune the fold-specific student models, using a dynamically scheduled pseudo-label loss weight\hlg{; in the submitted ensemble, only the fold-3 model was replaced by its student}. During inference, predictions from the five models were averaged using mirrored TTA, followed by probability thresholding and largest-connected-component selection. For Task~2, the same nnU-Net v2 framework was employed for fully supervised 3D TEE segmentation, using a full-resolution PlainConvUNet architecture with the default data-driven preprocessing configuration generated by the nnU-Net planner. The preprocessing included intensity normalization, target-spacing determination, foreground cropping, and patch extraction. Five-fold cross-validation was performed using deep-supervised Dice and cross-entropy losses. During inference, predictions from the five models were combined through probability averaging, with mirroring-based TTA. Voxel-wise argmax classification was followed by foreground connected-component filtering to remove small isolated predictions while preserving thin leaflet structures. For Task~3, a semi-supervised DINOv2-UNet framework was developed for frame-level surgical video segmentation. The architecture employed a pretrained DINOv2 ViT-L/14 encoder and a lightweight convolutional decoder. Input images were resized to $336 \times 588$ pixels and divided into $14 \times 14$ patches, producing a spatial token representation that was projected to 256 channels and upsampled to the input resolution. To preserve local anatomical details, a shallow CNN stem was introduced to extract low-level image features, which were concatenated with the upsampled Transformer features and integrated through a convolutional fusion module to generate the final segmentation predictions. A freeze--thaw training strategy was adopted, keeping the pretrained DINOv2 encoder frozen during the first 20 epochs while optimizing the decoder, followed by encoder fine-tuning with a lower learning rate. Semi-supervised learning was implemented using a Mean Teacher framework, in which the teacher parameters were updated through exponential moving averaging of the student parameters with a decay coefficient of 0.99. The supervised objective combined Dice loss and focal loss with weights of 0.7 and 0.3, respectively, while an unsupervised consistency loss was progressively introduced through warm-up and ramp-up scheduling. The teacher generated pseudo-labels for unlabelled surgical frames, which were used to provide additional supervision for the student network. During inference, predictions were aggregated across five-fold models with mirrored TTA, and the resulting foreground probability maps were converted into binary segmentation masks. The three task-specific pipelines were integrated into a unified inference framework for multimodal mitral valve segmentation~\citep{LiYil_Mitral_MICCAISAT2026}.

\subsubsection{hars25}
They developed a multimodal segmentation framework with modality-specific architectures and semi-supervised learning strategies for the three MVAA tasks. For Task~1, cardiac CT segmentation was implemented using nnU-Net v2 in its full-resolution 3D configuration. A five-fold supervised ensemble was first trained on the 27 labelled CT volumes, and the resulting models were used to generate pseudo-labels for the 1,040 unlabelled volumes. Rather than relying solely on prediction confidence, pseudo-label acceptance was governed by anatomical and acquisition-related constraints derived from the labelled cohort. Specifically, candidate masks were required to be non-empty, dominated by a single connected component, and consistent with the labelled-data distributions of foreground volume and foreground fraction. An additional constraint on the finest-axis voxel spacing was applied to exclude low-resolution out-of-distribution scans. Accepted pseudo-labels underwent largest-connected-component refinement before being incorporated into self-training. The final CT ensemble comprised eight nnU-Net models from two complementary families: five models trained using the selected pseudo-labelled data and three supervised models trained with enlarged input patches. Predictions from the two families were combined through equal-weight probability averaging, followed by foreground thresholding and largest-connected-component filtering. For Task~2, a single fully supervised nnU-Net v2 model in the full-resolution 3D configuration was trained for 250 epochs. An enlarged patch size of $128 \times 192 \times 224$ voxels was adopted to accommodate the volumetric anatomy. To preserve the anatomical identities of the anterior and posterior leaflets, mirroring augmentation was restricted to the left--right and superior--inferior axes, excluding the anterior--posterior axis. During inference, the predicted masks were refined by retaining the largest connected component for each foreground class, without applying test-time augmentation. For Task~3, an ensemble of three DINOv2 ViT-B/14 encoders equipped with dense-prediction transformer (DPT) decoders was developed for frame-level surgical video segmentation. The encoders were initialized using SurgeNetXL~\citep{jaspers2026surgenet,dejong2026surgenetdino} surgical-domain self-supervised pretrained weights and fine-tuned jointly with their corresponding decoders. The models were trained using a UniMatch V2-inspired~\citep{yang2025unimatchv2} semi-supervised consistency framework with an exponential moving average (EMA) teacher, leveraging all 1,379 unlabelled surgical frames. The training strategy incorporated decoder-only warm-up, followed by full-backbone optimization, two strongly augmented views, CutMix, and complementary dropout. \hlg{Two members were each trained with one labelled video held out, and the third was trained on all six labelled videos; the} final ensemble combined the three \hlg{members} with equal weights. During inference, \hlg{eight-view} test-time augmentation (D4)\hlg{ was applied to each member}. Predictions were mapped back to the original image coordinates and averaged in probability space. The final binary segmentation masks were obtained using a foreground threshold of 0.45, without additional post-processing~\citep{AgrHar_MitralValve_MICCAISAT2026}.

\subsubsection{Deeper}
They developed a hybrid-supervised segmentation framework \hlg{with modality-specific models} for mitral valve segmentation across cardiac CT, 3D TEE, and intraoperative surgical video. For Task~1, a Vista3D-based~\citep{he2025vista3d} volumetric segmentation network (Vista3D SegNet) was developed by integrating a pretrained Vista3D encoder, a multi-class segmentation head, and a lightweight multi-scale feature refinement module. The refinement module employs frequency decomposition to extract low- and high-frequency features, which are combined through a weighted residual connection to refine coarse segmentation predictions and preserve fine anatomical boundaries. To exploit unlabelled CT volumes, the original UniMatch framework was extended to three-dimensional inputs using an exponential moving average (EMA) teacher--student architecture. During training, labelled volumes were subjected to \hlg{random flipping and 90-degree rotation} and supervised using a combination of Dice and cross-entropy losses, while unlabelled volumes underwent weak and strong augmentations and were processed by the teacher and student networks, respectively. The teacher generated soft pseudo-labels, and a consistency loss was imposed between teacher and student predictions, with low-confidence voxels excluded using \hlg{a confidence threshold that increased from 0.4 to 0.7 during training}. The unsupervised loss weight was progressively increased from 0 to 0.5, while the teacher parameters were updated using EMA with a decay coefficient of 0.995. Weak augmentation included single-axis random flipping and low-magnitude Gaussian noise, whereas strong augmentation incorporated multi-axis flipping, volumetric gamma transformation, 3D Gaussian noise, volume cutout, and Gaussian smoothing. The supervised objective further incorporated gradient-aware boundary regularization to improve the delineation of thin mitral valve structures. For Task~2, the same Vista3D SegNet architecture and multi-scale feature refinement module were employed for fully supervised 3D TEE segmentation. Unlike the CT branch, this task did not incorporate consistency regularization or pseudo-label supervision, and was optimized using a combined Dice and cross-entropy loss. For Task~3, a DINOv2-DPT architecture was developed for two-dimensional surgical frame segmentation, comprising a pretrained DINOv2 Vision Transformer encoder and a dense prediction transformer (DPT) decoder. The encoder extracted multi-scale semantic representations from RGB surgical frames, which were aggregated by the DPT decoder to generate pixel-level segmentation predictions. A semi-supervised EMA teacher--student framework was adopted, with \hlg{weak augmentation} applied to labelled frames and weak--strong dual augmentation applied to unlabelled frames to generate pseudo-labels and enforce prediction consistency. The supervised objective combined Dice \hlg{and focal losses, whereas high-confidence pseudo-labelled pixels were supervised with a binary cross-entropy loss.} The overall framework therefore employed modality-specific supervision strategies, with semi-supervised consistency learning for CT and surgical video and fully supervised learning for 3D TEE. During implementation, the volumetric branches were optimized using AdamW with cosine learning-rate scheduling, while the video branch employed AdamW with linear warm-up, cosine annealing, and early stopping~\citep{QiYue_HybridSupervised_MICCAISAT2026}.

\subsubsection{SgmLab}
They developed a modality-specific ensemble framework for multimodal mitral valve segmentation, combining heterogeneous segmentation architectures, confidence-guided probability fusion, and task-specific refinement strategies. For Task~1, four complementary volumetric prediction sources were constructed using nnU-Net v2 and MONAI-based models. The primary supervised branch employed a five-fold nnU-Net v2 ensemble with a full-resolution residual encoder (ResEnc-M), trained on the labelled CT volumes. Three additional five-fold nnU-Net variants were fine-tuned using 700 selected pseudo-labelled volumes, incorporating complementary objectives: top-$K$ cross-entropy focusing on the hardest 20\% of voxels, signed-distance-field regression based on morphological boundary shells, and boundary-restricted cross-entropy. An additional MONAI ensemble combined five 3D U-Net models trained with consistency-based semi-supervised learning. The resulting probability maps were combined using weighted averaging to construct an initial segmentation mask. To further refine the thin leaflet boundaries, seven complementary models provided binary foreground votes, which were incorporated into a signed-distance-based scoring scheme. Segmentation refinement was restricted to connected one-voxel boundary shells, where candidate voxels were selected according to their ensemble probabilities and voting agreement. Furthermore, a tri-planar \hlg{ConvNeXtV2-Tiny} FCMAE~\citep{woo2023convnextv2} was pretrained using masked image reconstruction on axial, coronal, and sagittal views of the labelled and unlabelled CT volumes. Separate segmentation models were subsequently trained for the three orientations using foreground-balanced sampling, and their predictions were incorporated into additional boundary-shell refinement. The final CT pipeline combined probability-based model fusion, multi-model voting, tri-planar predictions, and anatomically constrained connected-component refinement. For Task~2, a hybrid volumetric ensemble was constructed by combining a five-fold nnU-Net v2 ResEnc-M model with a MONAI ensemble comprising four 3D U-Net models and one SegResNet model. The MONAI models employed \hlg{Dice--cross-entropy losses, with additional} Hausdorff-distance-based loss regularization~\citep{karimi2020hausdorff} \hlg{for three of the four U-Nets}, whereas the nnU-Net branch was trained using all labelled 3D TEE volumes with data-driven preprocessing and mirroring augmentation. The two model families were combined through weighted probability averaging after predictions were restored to the native image space. Voxel-wise argmax classification was then applied, followed by independent largest-connected-component filtering for the anterior and posterior leaflet classes. For Task~3, an adaptive ensemble of eight heterogeneous segmentation models was developed, comprising U-Net++, DeepLabV3+~\citep{chen2018deeplabv3plus}, and SegFormer~\citep{xie2021segformer} architectures with EfficientNet-B4, EfficientNet-B6, SE-ResNeXt-50~\citep{hu2018senet}, and MiT-B5 encoders. The individual models were trained using ImageNet-pretrained weights, foreground-balanced sampling, and an exponential moving average (EMA) teacher--student framework. Their probability maps were combined using confidence-adaptive weighting, which integrated model-specific prior weights with frame-dependent foreground confidence. The fused predictions were subsequently refined through three complementary foundation-model-based components: detector-box-prompted \hlg{SAM3}, DINOv3 ViT-B/16 with a convolutional decoder, and a domain-adapted \hlg{ConvNeXtV2-Tiny} FCMAE. \hlg{SAM3} was fine-tuned by updating its feature pyramid network~\citep{lin2017fpn} neck, prompt encoder, and mask decoder while keeping the Vision Transformer backbone frozen. DINOv3 was trained using supervised learning, whereas FCMAE was pretrained through masked image reconstruction on labelled and unlabelled surgical frames, followed by segmentation fine-tuning. To exploit the unlabelled video data, confidence-filtered pseudo-labels were generated by the ensemble and selected according to detector-region availability, foreground area, prediction confidence, inter-model disagreement, and temporal consistency between neighbouring frames. An EfficientNetV2-S~\citep{tan2021efficientnetv2} feature pyramid network was subsequently trained as a noisy student using the labelled frames and selected pseudo-labelled samples. During inference, four-view test-time augmentation was applied to the video segmentation models, and predictions from the teacher ensemble and noisy student were temporally smoothed within each video. Their probability maps were combined using weighted averaging, followed by foreground thresholding and detector-guided component filtering to suppress spatially inconsistent false-positive predictions~\citep{ShiAsu_AModalitySpecific_MICCAISAT2026}.

\subsubsection{Sigma}
They developed a modality-specific segmentation framework for multimodal mitral valve analysis, combining out-of-fold calibration, complementary network architectures, probability-level fusion, and task-specific refinement strategies. For Task~1, a four-component pipeline was designed for binary CT segmentation, comprising a full-volume nnU-Net v2 ensemble (E0), a pseudo-supervised nnU-Net refinement branch (R2), a region-of-interest (ROI) segmentation model (\hlg{PrimusV3-S})~\citep{wald2025primus}, and a boundary false-negative recovery network (BFR). The E0 branch employed a five-fold nnU-Net v2 ensemble with \hlg{the default 3D full-resolution plan} to provide global anatomical localization and out-of-fold (OOF) probability predictions. These OOF predictions were further used to calibrate inference settings and guide pseudo-label selection. For semi-supervised learning, predictions from the five E0 models were averaged on the 1,040 unlabelled CT volumes, and candidate pseudo-labels were evaluated according to teacher-model agreement, boundary prediction variance, and foreground-volume deviation. \hlg{The top 312 ranked cases} (30\% \hlg{of the 1,040 unlabelled volumes}) were retained for pseudo-supervised training. The R2 branch was initialized from the corresponding E0 checkpoints and fine-tuned using the labelled and selected pseudo-labelled volumes. In parallel, the \hlg{PrimusV3-S} model performed ROI-based segmentation within regions extracted from the E0 predictions, providing complementary local anatomical refinement. The probability maps from E0, R2, and Primus were subsequently restored to the original CT geometry and combined through weighted probability averaging. To recover potentially missed leaflet regions, a lightweight 3D residual U-Net-based BFR module was trained using boundary-related inputs, including normalized CT intensities, fused segmentation probabilities, inter-model prediction differences, and signed distance representations. Its predictions were used exclusively to recover high-confidence voxels connected to the existing segmentation boundary, without removing the primary predicted regions. For Task~2, a MedNeXt-B~\citep{roy2023mednext} architecture with a large convolutional kernel size of 5 was employed for direct three-class 3D TEE segmentation, distinguishing the background, anterior mitral leaflet, and posterior mitral leaflet. Before \hlg{training-data conversion}, image--mask pairs were checked for consistency in spatial dimensions, affine transformations, orientation, intensity values, and label definitions. Input volumes were normalized by scaling intensities from $[0,255]$ to $[0,1]$ and divided into overlapping $128 \times 128 \times 128$ voxel regions with an overlap ratio of 0.25. Predictions from individual regions were aggregated using Gaussian-weighted blending, followed by restoration of the segmentation logits to the original image geometry. Final voxel-wise class assignments were obtained directly using the argmax operation, without additional probability thresholding or connected-component post-processing. For Task~3, a heterogeneous ensemble combining query-based and region-based segmentation models was developed for binary surgical video frame segmentation. The query-based branch comprised three Swin-Tiny~\citep{liu2021swin} Mask2Former~\citep{cheng2022mask2former} models, which retained their original query-based mask prediction objectives. The region-based branch consisted of seven ConvNeXtV2-Tiny U-Net models, including one standard model and six models trained with frequency-domain augmentation (FDA) to improve robustness to appearance variations. The U-Net models were optimized using Focal--Tversky loss~\citep{abraham2019focaltversky} with soft-boundary supervision, whereas the Mask2Former models employed their original mask and query objectives. All training and calibration procedures were organized using video-disjoint data partitions to prevent frames from the same surgical video from appearing in both training and validation subsets. During inference, predictions from the two model families were restored to the original frame resolution and combined using \hlg{fixed probability fusion weights}. \hlg{Four-view flip-based} test-time augmentation was applied to the \hlg{U-Net} models\hlg{, whereas the Mask2Former models used single-view inference. The fused probability map was thresholded, with picture-in-picture suppression in one recording and removal of small low-confidence components; all ten models were trained using labelled frames only.} All three task-specific branches restored their predictions to the original image or volume geometry before final segmentation decoding~\citep{CheSid_ModalitySpecific_MICCAISAT2026}.

\subsubsection{HIT}
They developed three independent, modality-specific segmentation pipelines for the MVAA challenge, employing semi-supervised volumetric segmentation for CT, supervised model ensembling for 3D TEE, and pretrained convolutional networks with semi-supervised learning for surgical video. For Task~1, a 3D full-resolution PlainConv configuration of nnU-Net v2 was adopted with a 30-GB GPU-memory planning configuration, using patches of $112 \times 160 \times 192$ voxels and a batch size of 6. An online Mean Teacher framework was incorporated to exploit the 1,040 unlabelled CT volumes. The student network was optimized using labelled volumes and strongly augmented unlabelled inputs, whereas the teacher network, updated through exponential moving averaging (EMA) of the student parameters, generated pseudo-labels from weakly augmented unlabelled volumes. Foreground and background pseudo-labels were selected using confidence thresholds of 0.80 and 0.15, respectively, with an EMA decay coefficient of 0.99. The unsupervised loss was initially disabled for 40 epochs and subsequently increased linearly to 0.25 over the next 40 epochs. In addition, a 3D ClassMix~\citep{olsson2021classmix} strategy was applied to unlabelled volumes, in which pseudo-labelled foreground regions from different volumes were mixed to construct augmented training samples and corresponding pseudo-labels. A minimum pseudo-foreground size of 64 voxels was required for ClassMix sampling. During inference, the selected student checkpoint was used to generate the final predictions, followed by largest-connected-component filtering to remove isolated false-positive regions. For Task~2, two independently trained nnU-Net v2 configurations were employed to perform supervised three-dimensional mitral leaflet segmentation: the default 3d\_fullres configuration and a residual-encoder (ResEnc) configuration. Both models were trained on the same fixed training split for 250 epochs, with their best-performing checkpoints selected for inference. The final prediction was obtained through equal-weight probability averaging of the softmax outputs from the two models:
\begin{equation}
P_{\mathrm{final}} =
0.5P_{\mathrm{default}} + 0.5P_{\mathrm{ResEnc}}.
\end{equation}
The resulting ensemble was implemented using the nnU-Net model ensemble utility. For Task~3, a frame-based U-Net++ architecture with ImageNet-pretrained EfficientNet encoders was developed for binary surgical video segmentation. Two principal branches using EfficientNet-B5 and EfficientNet-B6 encoders were trained with a weak-to-strong semi-supervised learning strategy. For labelled frames, data augmentation included random horizontal and vertical flipping, 90-degree rotations, brightness and contrast perturbations, and Gaussian noise. For unlabelled frames, the EMA teacher generated pseudo-labels from weakly augmented inputs, while the student learned from strongly augmented views incorporating more substantial brightness and contrast variations, gamma transformations, and Gaussian noise. The EMA decay coefficient was set to 0.99, with foreground and background pseudo-label confidence thresholds of 0.70 and 0.10, respectively. The unsupervised loss weight was progressively increased from zero to 0.3 over a 50-epoch ramp-up period. An additional hard-sample EfficientNet-B6 branch was introduced to emphasize challenging labelled frames. Frame difficulty was estimated from previous model prediction errors using a composite score incorporating Dice, Hausdorff distance, average surface distance, and a small-target weighting term. The resulting difficulty scores were converted into sampling weights, clipped to a predefined range, and used to adjust the labelled-frame sampling distribution during training. The three video models were combined through weighted probability averaging, assigning weights of 0.4, 0.4, and 0.2 to the EfficientNet-B6, EfficientNet-B5, and hard-sample EfficientNet-B6 branches, respectively. The fused probability map was thresholded at 0.40 to generate the binary segmentation. Finally, a layout-specific picture-in-picture (PIP) cleanup operation was applied to remove predictions within the fixed auxiliary video window in the affected recordings, while preserving the main surgical field. The three task-specific pipelines were integrated into a unified inference framework, with independent model configurations and prediction procedures for each imaging modality~\citep{XuHui_TaskSpecific_MICCAISAT2026}.

\subsubsection{Ahus\_AIM}
They developed a multimodal mitral valve segmentation framework combining modality-specific network architectures, unified pixel-, region-, and boundary-level supervision, cross-validation ensembling, and selective pseudo-label retraining. For Tasks~1 and 2, separate coarse-to-fine 3D U-Net architectures were designed for CT and 3D TEE segmentation. Each pipeline first employed a lightweight four-stage 3D foreground localization network to process the complete volume at 1-mm isotropic spacing, followed by a refinement network operating on higher-resolution regions of interest. The CT architecture used 6 and 12 base channels for the coarse and refinement networks, respectively, whereas the TEE architecture used 5 and 10 channels. The refinement networks consisted of repeated $3 \times 3 \times 3$ convolutions with Group Normalization and GELU activations. For TEE, normalized crop-local spatial coordinates were additionally incorporated into the input, and the network predicted three classes corresponding to the background and the anterior and posterior mitral valve leaflets. In contrast, CT was formulated as a binary segmentation task, with the two foreground logits combined using the log-sum-exp operation. The TEE refinement region was determined from the thresholded coarse prediction with a 10-voxel margin, while maintaining a minimum training region of $192 \times 192 \times 192$ voxels. CT refinement was performed over the complete high-resolution volume using Gaussian-weighted sliding-window inference with 25\% overlap\hlg{, such that the coarse CT prediction did not affect the final mask}. A unified training objective combining pixel-level focal cross-entropy, region-level soft Jaccard loss, and boundary-level Boundary Difference over Union (BDoU) loss~\citep{sun2023bdou} was adopted for all three tasks. The relative contribution of pixel- and region-level supervision was progressively reduced during training to increase the emphasis on boundary optimization. For the volumetric branches, an additional rotation-consistency loss was incorporated by \hlg{predicting a rotation matrix for randomly rotated views} and penalizing pairwise \hlg{cosine} disagreement. For Task~3, a DINOv3-L/16 vision transformer pretrained encoder was adapted using PiSSA-initialized~\citep{meng2024pissa} rank-8 LoRA modules with a scaling factor of 16, while keeping the original backbone parameters frozen. Intermediate features extracted from Transformer blocks 6, 12, 18, and 24 were reorganized into a four-level feature hierarchy, with image-guided upsampling used to recover high-resolution representations. A 256-channel UPerNet~\citep{xiao2018upernet} decoder with pyramid pooling and top-down feature fusion was employed to generate dense segmentation predictions. The decoder predicted eight semantic classes, including background, surgical instruments, sutures, atrial inner surface, mitral valve, ventricle, prosthetic valve, and pledgets or pads, while only the mitral valve probability was retained for the final challenge submission. To exploit unlabelled data, selective offline pseudo-label retraining was incorporated into Tasks~1 and 3. A fixed teacher ensemble comprising the selected model from each supervised fold generated pseudo-labels for all unlabelled samples. \hlg{For CT,} candidate pseudo-labels were \hlg{ranked using a composite score of inter-model agreement, foreground-volume plausibility and single-component coherence,} model confidence, predictive certainty, and agreement across \hlg{four axial rotations. For surgical video, frames were ranked by the agreement between ensemble masks from different training epochs.} The highest-ranked 25\% of \hlg{scored} samples were retained for a single pseudo-label retraining stage. For CT, pseudo-labels were generated \hlg{from four axial rotations, all of which were required to agree}, with foreground and background confidence thresholds of 0.80 and 0.98, respectively; uncertain voxels were excluded from pseudo-label supervision. For surgical video, predictions from native and horizontally flipped views were combined using the same confidence thresholds. Pseudo-labelled samples contributed 20\% of retraining examples, with their loss weighted by 0.5. Each fold was initialized from its corresponding supervised checkpoint and fine-tuned using the selected pseudo-labelled data. Five-fold case-level cross-validation was adopted for CT and TEE, whereas six-fold leave-one-recording-out cross-validation was used for surgical video to prevent frames from the same recording from appearing in different data splits. During inference, predictions from the five volumetric folds were averaged uniformly. CT predictions were generated using Gaussian-weighted sliding-window aggregation, restored to the native image geometry, thresholded, and refined by largest-connected-component filtering. TEE predictions were thresholded and decoded using voxel-wise argmax, followed by class-wise largest-connected-component filtering. For surgical video, predictions from the six recording-independent models were averaged across the original, horizontally flipped, and rotated views, followed by probability thresholding and restoration to the original frame resolution~\citep{FagEir_Multimodal_MICCAISAT2026}.

\subsection{Survey of the MVAA Methods}
\subsubsection{Task 1: 3D CT Segmentation}
\label{sec:task1_method_analysis}

To provide a comprehensive understanding of the methodological 
similarities and differences among the ten participating teams 
in Task 1, we systematically compared their final submitted 
segmentation pipelines from both implementation and methodological 
perspectives (\textbf{Table~\ref{tab:task1_method_comparison}} and \textbf{Table~\ref{tab:task1_method_comparisona}}). 

\begin{table*}[!t]
\centering
\caption{Comparison of model configurations and training 
strategies across ten participating teams in Task 1 (CT).
\hlg{{\#}Models: networks executed at inference. Params, GFLOPs and Epochs refer to a single network (range when networks differ): GFLOPs for one forward pass without TTA; Epochs include in-house pretraining and fine-tuning where reported. Values were self-reported by the teams.}}
\label{tab:task1_method_comparison}

\setlength{\tabcolsep}{3.5pt}
\renewcommand{\arraystretch}{1.25}

\resizebox{\textwidth}{!}{
\begin{tabular}{lcccccccccccccc}
\toprule

\textbf{Team}
& \textbf{Type}
& \textbf{Models}
& \textbf{Input size}
& \textbf{\hlg{Params/model} (M)}
& \textbf{GFLOPs\hlg{/forward}}
& \textbf{Batch size}
& \textbf{LR}
& \textbf{Epochs\hlg{/model}}
& \textbf{CV}
& \textbf{TTA}
& \textbf{External data}
& \textbf{Pretrained}
& \textbf{Optimizer}
& \textbf{Device} \\

\midrule

Fitz
& E2E
& \hlg{15}
& $112$--$128 \times 128$--$160 \times 160$--$192$
& \hlg{30.79--110.81}
& \hlg{1044.7--2698.8}
& 2
& $1\times10^{-2}$
& \hlg{250--650}
& Yes
& Yes
& No
& Yes\hlg{$^{a}$}
& SGD
& A100 \\

FARM
& E2E
& \hlg{10}
& $112 \times 128 \times 160$--$160 \times 128 \times 96$
& 58.16--87.16
& 1089.28--1220.00
& 1-2
& {$1\times10^{-3}$--$2\times10^{-4}$}
& 1000--1250
& Yes
& No
& No
& Yes
& SGD\hlg{/AdamW}
& RTX~4090 \\

mgazda
& E2E
& \hlg{5}
& $192 \times 192 \times 192$
& 102.4
& 5779
& 2
& $1\times10^{-2}$
& \hlg{250}
& Yes
& Yes
& No
& No
& SGD
& H200 \\

MVAA\_LLL
& E2E
& \hlg{5}
& $112 \times 128 \times 160$
& 88.21
& N/A
& 2
& \hlg{$1\times10^{-3}$}
& \hlg{250--350}
& Yes
& Yes
& No
& No
& SGD
& PRO 6000 \\

hars25
& 2S
& \hlg{8}
& $112 \times 128$--$160$ $\times 160$--$192$
& \hlg{30.79}
& \hlg{1044.7--1567.1}
& 2
& $1\times10^{-2}$
& 250
& Yes
& Yes
& No
& No
& SGD
& PRO 6000 \\

Deeper
& E2E
& \hlg{2}
& $128 \times 128 \times 128$
& 217.97
& 2943
& 1
& $1\times10^{-4}$--$1\times10^{-3}$
& 200
& No
& Yes
& No
& Yes
& AdamW
& V100 \\

SgmLab
& MS
& \hlg{49}
& $112$--$128 \times 128$ $\times 128$--$160$\hlg{; $224 \times 224$}
& \hlg{16.115--101.940$^{b}$}
& \hlg{14.451--1578.032$^{b}$}
& \hlg{1--16}
& \hlg{$2\times10^{-5}$}--$1\times10^{-2}$
& \hlg{100--1000$^{b}$}
& Yes
& Yes
& No
& \hlg{Yes$^{a}$}
& SGD/AdamW
& RTX 4090 \\

Sigma
& MS
& \hlg{20}
& $96$--$112 \times 96$--$128$ $\times 112$--$160$
& \hlg{1.37--71.19}
& \hlg{186.92--1044.72}
& 2
& $3\times10^{-4}$--\hlg{$1\times10^{-2}$}
& \hlg{100--500}
& Yes
& Yes
& No
& Yes\hlg{$^{a}$}
& SGD/AdamW
& RTX 4090 \\

HIT
& E2E
& \hlg{1}
& $112 \times 160 \times 192$
& 30.79
& 1747.94
& 2, 6
& $1\times10^{-2}$\hlg{$^{c}$}
& 250
& No
& No
& No
& No
& SGD\hlg{$^{c}$}
& RTX 5090 \\

Ahus\_AIM
& 2S
& \hlg{10}
& $160 \times 160 \times 128$
& 5.63\hlg{$^{d}$}
& 293.582\hlg{$^{d}$}
& 1
& $3.7\times10^{-3}$
& \hlg{35}
& Yes
& No
& No
& No
& Muon
& RTX 5090 \\

\bottomrule
\end{tabular}
}

\vspace{2pt}
\begin{minipage}{\textwidth}
\footnotesize
E2E: end-to-end; 
2S: two-stage; 
MS: multi-stage; 
CV: cross-validation; 
TTA: test-time augmentation; 
SGD: stochastic gradient descent;
N/A: not available.
\hlg{$^{a}$In-house checkpoints only; no external weights.}
\hlg{$^{b}$Range over the architectures reported by the team; the parameters and GFLOPs of the ResEnc-L voter were not reported.}
\hlg{$^{c}$nnU-Net v2 default; value not stated by the team.}
\hlg{$^{d}$Per ensemble member, i.e., one coarse and one fine network.}
\end{minipage}

\end{table*}

\begin{table*}[!t]
\centering
\caption{Comparison of model architectures, preprocessing, loss functions,
data augmentation, and postprocessing in Task 1 (CT).}
\label{tab:task1_method_comparisona}

\setlength{\tabcolsep}{3.5pt}
\renewcommand{\arraystretch}{1.25}

\resizebox{\textwidth}{!}{%
\begin{tabular}{llllll}
\toprule

\textbf{Team} &
\textbf{Architecture} &
\textbf{Preprocessing} &
\textbf{Loss functions} &
\textbf{Data augmentation} &
\textbf{Postprocessing} \\

\midrule

Fitz &
nnU-Net and two MVAA-UniSeg variants &
CLP, NZ, RS &
Dice--CE; VolumeFusion reconstruction &
Rot, Scl, Def, Noi, Blr, Bri, Con, Res,
Gam, Mir, Shp, Ers, Filt, Inv &
Restoration; Thresholding; LCC; Filling; Fallback \\

FARM &
Dual-branch ensemble of \hlg{STU-Net and SegResNetDS} &
CLP, NZ, RS &
Dice--CE; online FixMatch consistency &
Rot, Scl, Mir, Jit, CutMix &
Thresholding; LCC \\

mgazda &
\hlg{ResEnc-L} nnU-Net &
CLP, NZ, RS &
Dice--CE &
Rot, Scl, Noi, Blr, Bri, Con, Res, Gam, Mir, CarveMix &
Thresholding; LCC \\

\hlg{MVAA\_LLL} &
nnU-Nets with deep supervision &
CLP, NZ, RS &
Dice--CE; Weighted pseudo-label &
Rot, Scl, Mir, Noi, Blr, Bri, Con, Gam, Res &
Argmax; LCC \\

hars25 &
nnU-Nets with deep supervision &
CLP, NZ, RS &
Dice--CE &
Rot, Scl, Noi, Blr, Bri, Con, Res, Gam, Mir &
Argmax; LCC \\

Deeper &
Pretrained Vista3DBase &
CLP, NZ, RS, Pad &
Dice--CE; \hlg{Boundary}; Consistency &
Mir, \hlg{Rot}, Noi, Gam, Ers, Blr &
Thresholding; LCC; Closing; Filling; Restoration \\

SgmLab &
nnU-Net v2 and MONAI 3D U-Nets &
CLP, RS &
Dice--CE; Smooth L1 SDF; Hausdorff DT &
Default, Noi &
Restoration; Thresholding; LCC; Growth; Fallback \\

\hlg{Sigma} &
nnU-Net, PrimusV3-S, 3D residual U-Net &
CLP, NZ, RS &
Dice--CE; Focal &
Rot, Scl, Noi, Blr, Bri, Con, Res, Gam, Mir &
Thresholding; Filtering; Growth; Connectivity \\

HIT &
nnU-Net &
CLP, NZ, RS, \hlg{FG cropping} &
Dice--CE; Pseudo-label &
Default, ClassMix &
LCC \\

\hlg{Ahus\_AIM} &
Coarse and fine 3D U-Nets &
CLP, NZ, RS &
Focal; Jaccard; \hlg{BDoU}; Consistency &
NZ, Bri, Rot, Jit, Spc &
Restoration; Thresholding; LCC; Fallback \\

\bottomrule
\end{tabular}%
}

\vspace{3pt}
\begin{minipage}{\textwidth}
\footnotesize
\textit{Abbreviations.}
CLP: clipping; NZ: normalization; RS: resampling;
Pad: padding; CE: cross-entropy;
LCC: largest connected component;
SDF: signed distance function;
DT: distance transform; \hlg{BDoU: boundary difference over union; FG: foreground}.
Rot: rotation; Scl: scaling; Def: deformation;
Noi: noise; Blr: blur; Bri: brightness; Con: contrast;
Res: resolution; Gam: gamma; Mir: mirroring;
Shp: sharpening; Ers: erasing; Filt: filtering;
Inv: inversion; Jit: jittering; Spc: spacing.
\end{minipage}

\end{table*}

\textbf{\textit{Preprocessing and Data Augmentation.}}
All ten teams formulated Task~1 as a volumetric segmentation 
problem, with patch-based 3D processing being the predominant 
strategy. As summarised in \textbf{Table~\ref{tab:task1_method_comparisona}}, 
most methods followed the data-driven preprocessing pipeline 
of nnU-Net, including intensity clipping, normalisation, 
spatial resampling, foreground cropping, and foreground-aware 
patch sampling. Intensity preprocessing mainly involved 
percentile-based clipping, z-score normalisation, HU windowing, 
linear intensity scaling, and nonlinear intensity transformations. 
Spatial preprocessing included canonical orientation 
standardisation, resampling to dataset-specific or isotropic 
voxel spacing, native-spacing processing, and prediction-guided 
region-of-interest (ROI) extraction. Inference-time spacing 
correction was also introduced to handle unreliable spatial 
metadata. Beyond conventional preprocessing, explicit geometric 
features, including multiscale Gaussian derivatives, Hessian 
components, and sheetness descriptors, were incorporated to 
characterise the thin, sheet-like geometry of the MV leaflets. 
Probability maps, inter-model prediction disagreement, and 
signed distance fields were used to guide boundary refinement, 
while tri-planar adjacent-slice representations provided 
complementary anatomical information from axial, coronal, 
and sagittal views. Conventional data augmentation strategies 
included random rotation, scaling, mirroring, elastic deformation, 
Gaussian noise and blur, brightness and contrast perturbations, 
gamma correction, and low-resolution simulation. More extensive 
augmentation strategies involved random region erasure, intensity 
inversion, crop-centre perturbation, voxel-spacing jitter, and 
HU intensity offsets. Sample-mixing techniques, including 
3D CutMix, ClassMix, and anatomy-aware CarveMix, were employed 
to increase training diversity. Weak-to-strong augmentation 
was also adopted in online semi-supervised learning to enforce 
prediction consistency under different input perturbations. 
Overall, these strategies addressed intensity variability, 
spatial heterogeneity, foreground--background imbalance, 
and annotation scarcity, with explicit anatomical feature 
construction and structure-preserving augmentation extending 
conventional preprocessing and augmentation pipelines.

\textbf{\textit{Architecture and Loss Functions.}}
Convolutional encoder--decoder architectures dominated 
the submitted methods, with eight of the ten teams 
incorporating nnU-Net or its variants into their 
segmentation pipelines. As summarised in 
\textbf{Table~\ref{tab:task1_method_comparisona}}, the architectures 
ranged from conventional PlainConvUNet and residual-encoder 
nnU-Net to pretrained volumetric segmentation models, 
including STU-Net and VISTA3D. Cross-modal architectures 
incorporating modality-specific input stems, shared 
encoders, learnable task prompts, and task-specific 
segmentation heads were explored to exploit complementary 
anatomical information from CT and TEE. Multi-stage 
architectures combined initial segmentation, ROI-based 
segmentation, and boundary refinement. Volumetric 
segmentation was also complemented by tri-planar 
networks based on ConvNeXtV2 and feature pyramid 
networks. Dice loss combined with cross-entropy (CE) 
loss was the predominant supervised objective, frequently 
accompanied by deep supervision. Alternative region-based 
objectives included focal loss, binary cross-entropy 
(BCE), and Jaccard loss. To improve the delineation of 
thin valvular structures, additional objectives included 
contour-aware Dice loss, boundary-band cross-entropy, 
signed distance field regression, Hausdorff 
distance-transform loss, and Boundary Difference over 
Union (BDoU) loss. Top-$K$ cross-entropy and focal 
loss were employed to emphasise difficult-to-classify 
voxels, while rotation-consistency regularisation 
was introduced to improve spatial representation 
learning. Semi-supervised objectives primarily 
involved weak-to-strong consistency learning, 
confidence-filtered teacher--student supervision, 
and weighted pseudo-label supervision. Strategies 
for mitigating pseudo-label noise included dynamic 
loss weighting, anatomical quality screening, and 
the exclusion of uncertain voxels from loss 
computation. Overall, the submitted methods were 
predominantly based on established volumetric 
segmentation architectures, with methodological 
extensions focusing on cross-modal knowledge transfer, 
anatomical boundary refinement, and learning under 
limited supervision.

\textbf{\textit{Post-processing and Model Ensembling.}}
Model ensembling was widely adopted, with nine of the 
ten teams combining multiple segmentation models. 
Five-fold cross-validation-based ensembling was the 
predominant strategy, while different architectures, 
patch sizes, and learning paradigms were used to 
increase model diversity. As summarised in 
\textbf{Table~\ref{tab:task1_method_comparisona}}, ensemble fusion 
was primarily performed through probability-level or 
logit-level averaging, using equal or hierarchical 
weights across individual models and model families. 
Alternative strategies included selective replacement 
of supervised ensemble members with pseudo-label-refined 
models and voxel-wise foreground union to retain 
complementary leaflet predictions. Mirror-based test-time 
augmentation (TTA) was widely employed to further 
aggregate predictions under spatial transformations. 
Connected-component filtering was the most common 
post-processing strategy, with nine teams applying 
largest-connected-component (LCC) filtering to final 
or intermediate predictions. Component-size filtering, 
3D hole filling, and slice-wise morphological closing 
were also employed to remove isolated false positives 
and improve structural continuity. Beyond conventional 
morphological operations, anatomy-constrained boundary 
refinement strategies included add-only connected-shell 
growth and learnable boundary false-negative recovery 
(BFR). These approaches incorporated multi-model 
agreement, signed distance information, and local 
boundary predictions to recover missing foreground 
voxels without removing the primary segmentation. 
Foreground decisions were obtained using voxel-wise 
argmax, fixed probability thresholds ranging from 
0.25 to 0.51, or adaptive percentile-based thresholding. 
Fallback mechanisms were introduced in several methods 
to prevent empty predictions. Overall, model ensembling 
and connected-component filtering remained the dominant 
inference strategies, while label-level fusion and 
anatomy-constrained boundary refinement were explored 
to address the under-segmentation of thin valvular 
structures.

\textbf{\textit{Specification of the Learning Process.}}
Given the limited availability of manually annotated CT 
volumes, nine of the ten teams exploited challenge-provided 
unlabelled data through self-supervised or semi-supervised 
learning. Self-supervised representation learning involved 
VolumeFusion pretraining and fully convolutional masked 
autoencoder (FCMAE)-based image reconstruction, while 
cross-modal joint learning further exploited labelled 
TEE volumes. Semi-supervised learning was broadly divided 
into offline pseudo-label-based self-training and online 
teacher--student learning. Five teams adopted offline 
self-training, retaining between 200 and 921 pseudo-labelled 
CT volumes. Pseudo-label quality control relied on 
inter-model agreement, prediction confidence, boundary 
uncertainty, anatomical volume, connected-component 
consistency, predictive entropy, and acquisition-related 
characteristics. Dynamic loss weighting, uncertain-voxel 
exclusion, and balanced sampling of manually labelled 
and pseudo-labelled volumes were employed to mitigate 
the influence of unreliable pseudo-labels. \hlg{Four} teams 
adopted online semi-supervised learning based on FixMatch, 
UniMatch, or exponential moving average (EMA) teachers, 
incorporating weak-to-strong augmentation, confidence- 
and entropy-based filtering, and sample-mixing strategies. 
Model initialisation included random initialisation, 
external pretrained weights from STU-Net and VISTA3D, 
in-domain self-supervised pretraining, and transfer from 
internally trained supervised checkpoints. No additional 
external task-specific imaging datasets were reported. 
As summarised in \textbf{Table~\ref{tab:task1_method_comparison}}, stochastic 
gradient descent (SGD) with Nesterov momentum and polynomial 
learning-rate decay was the predominant optimisation 
strategy for nnU-Net-based architectures, while AdamW 
was commonly employed in alternative architectures. 
The Muon optimiser was also explored as an alternative 
optimisation strategy. Initial learning rates of $10^{-2}$ 
and $10^{-3}$ were commonly used for supervised training 
and fine-tuning, respectively. Most conventional nnU-Net 
models were trained for 250 epochs per fold with a batch 
size of two, although training schedules varied from 
30 supervised epochs followed by five pseudo-label 
retraining epochs to 1,250 epochs per model. Eight teams 
employed five-fold cross-validation in at least part of 
their training pipelines, while the remaining two adopted 
fixed internal validation partitions. Overall, the submitted 
methods exhibited substantial diversity in unlabelled 
data utilisation, pseudo-label quality control, model 
initialisation, and optimisation. However, the independent 
contributions of these design choices cannot be established 
without controlled comparisons under matched training 
and inference conditions.

\subsubsection{Task 2: 3D TEE Segmentation}
\label{sec:task2_method_analysis}

\begin{table*}[!t]
\centering
\caption{Comparison of model configurations and training 
strategies across ten participating teams in Task 2 (3D TEE).
\hlg{Column definitions as in} Table~\ref{tab:task1_method_comparison}\hlg{.}}
\label{tab:task2_method_comparison}

\setlength{\tabcolsep}{3.5pt}
\renewcommand{\arraystretch}{1.25}

\resizebox{\textwidth}{!}{
\begin{tabular}{lcccccccccccccc}
\toprule

\textbf{Team}
& \textbf{Type}
& \textbf{\hlg{{\#}Models}}
& \textbf{Input size}
& \textbf{\hlg{Params/model} (M)}
& \textbf{GFLOPs\hlg{/forward}}
& \textbf{Batch size}
& \textbf{LR}
& \textbf{Epochs\hlg{/model}}
& \textbf{CV}
& \textbf{TTA}
& \textbf{External data}
& \textbf{Pretrained}
& \textbf{Optimizer}
& \textbf{Device} \\

\midrule

Fitz
& E2E
& \hlg{5}
& $112 \times 128 \times 160$
& 102.93
& 1574.3
& 2
& $1\times10^{-3}$ to $1\times10^{-5}$
& \hlg{150}
& Yes
& Yes
& Yes
& Yes
& SGD
& A100 \\

FARM
& E2E
& \hlg{5}
& $224 \times 160 \times 96$
& 87.16
& 2135.29
& 1
& $2\times10^{-4}$
& \hlg{1500}
& Yes
& Yes
& No
& No
& AdamW
& RTX~4090 \\

mgazda
& E2E
& \hlg{5}
& $96 \times 128 \times 128$
& \hlg{102.3}
& 1656
& 2
& $1\times10^{-2}$
& \hlg{250}
& Yes
& Yes
& No
& No
& SGD
& H200 \\

MVAA\_LLL
& E2E
& \hlg{5}
& $96 \times 128 \times 160$
& 88.43
& N/A
& 2
& $1\times10^{-2}$
& \hlg{250}
& Yes
& Yes
& No
& No
& SGD
& PRO 6000 \\

hars25
& E2E
& \hlg{1}
& $128 \times 192 \times 224$
& 31.11
& 2942.8
& 2
& $1\times10^{-2}$
& 250
& \hlg{No}
& No
& Yes
& No
& SGD
& PRO 6000 \\

Deeper
& E2E
& \hlg{1}
& $128 \times 128 \times 128$
& 217.97
& 2943
& 1
& $1\times10^{-4}$--$1\times10^{-3}$
& 100
& No
& No
& No
& Yes
& AdamW
& V100 \\

SgmLab
& MS
& \hlg{10}
& $96$--$128 \times 128 \times 128$
& \hlg{16.117--102.268}
& \hlg{73.920--1565.281}
& \hlg{1, }2
& \hlg{$5\times10^{-4}$--}$1\times10^{-2}$
& \hlg{160--1000}
& Yes
& Yes
& No
& No
& SGD/AdamW
& RTX 4090 \\

Sigma
& E2E
& \hlg{1}
& $128 \times 128 \times 128$
& 10.956
& 410.00
& 2
& $5\times10^{-4}$
& \hlg{200}
& No
& No
& No
& No
& AdamW
& RTX 4090 \\

HIT
& E2E
& \hlg{2}
& $96$--$144 \times 128$--$192 \times 160$--$192$
& \hlg{31.11--102.27}
& \hlg{1169.90--5590.47}
& 2\hlg{$^{a}$}
& $1\times10^{-2}$\hlg{$^{a}$}
& \hlg{250}
& No
& No
& No
& No
& SGD\hlg{$^{a}$}
& RTX 5090 \\

Ahus\_AIM
& 2S
& \hlg{10}
& $192 \times 192 \times 192$
& \hlg{3.915$^{b}$}
& 277.849\hlg{$^{b}$}
& 1
& $1\times10^{-3}$
& \hlg{100}
& Yes
& No
& No
& No
& Muon
& RTX 5090 \\

\bottomrule
\end{tabular}
}

\vspace{2pt}
\begin{minipage}{\textwidth}
\footnotesize
E2E: end-to-end; 
2S: two-stage; 
MS: multi-stage; 
CV: cross-validation; 
TTA: test-time augmentation; 
SGD: stochastic gradient descent;
N/A: not available.
\hlg{$^{a}$nnU-Net v2 default or automatically planned; value not stated by the team.}
\hlg{$^{b}$Per ensemble member, i.e., one coarse and one fine network.}
\end{minipage}

\end{table*}

\begin{table*}[!t]
\centering
\caption{Comparison of model architectures, preprocessing, loss functions,
data augmentation, and inference strategies in Task 2 (3D TEE).}
\label{tab:task2_method_comparisona}

\setlength{\tabcolsep}{3.5pt}
\renewcommand{\arraystretch}{1.25}

\resizebox{\textwidth}{!}{%
\begin{tabular}{llllll}
\toprule

\textbf{Team} &
\textbf{Architecture} &
\textbf{Preprocessing} &
\textbf{Loss functions} &
\textbf{Data augmentation} &
\textbf{Inference and postprocessing} \\

\midrule

Fitz &
MVAA-UniSeg&
NZ, RS, FG cropping &
Dice--CE; Selective dual KD &
Rot, Scl, Def, Noi, Blr, Bri, Con, Res,
Gam, Mir, Shp, Ers, Filt, Inv &
SW; Mir TTA; 5-fold fusion; Argmax;
Class-wise LCC and filling \\

FARM &
Auto3DSeg SegResNetDS &
RAS, FG cropping, NZ, RS &
Dice--CE &
Aff, Mir, Blr, Noi, Scl &
SW; 8-view TTA; 5-fold fusion; Class-wise LCC \\

mgazda &
ResEnc-M nnU-Net &
NZ, RS, FG cropping &
Dice--CE &
Rot, Scl, Noi, Blr, Bri, Con, Res, Gam, Mir (2 axes) &
SW; 4-view TTA; 5-fold fusion;
Distance-aware component filtering; Geodesic opening \\

MVAA\_LLL &
nnU-Net v2 PlainConvUNet with DS &
NZ, RS, FG cropping &
Dice--CE &
Rot, Scl, Mir, Noi, Blr, Bri, Con, Gam, Res &
SW; Mir TTA; 5-fold fusion;
FG component filtering ($<50$ voxels) \\

hars25 &
nnU-Net v2 PlainConvUNet with DS &
NZ, RS, FG cropping &
Dice--CE &
Rot, Scl, Noi, Blr, Bri, Con, Res, Gam, Mir (2 axes) &
SW; No TTA; Argmax; Class-wise LCC \\

Deeper &
Pretrained Vista3DBase (SegResNet) &
CLP, NZ, FG cropping &
$0.8$ Dice $+$ $0.2$ CE &
Rot, Aff, Mir, Noi, Gam, Shift, Blr &
SW; Single model; No TTA; Argmax \\

SgmLab &
nnU-Net, 3D U-Nets and SegResNet &
NZ, RS, Percentile NZ &
Dice--CE; Hausdorff DT &
Rot, Scl, Mir, Noi, Blr, Bri, Con, Gam, Res; cropping (MONAI) &
$0.45$ nnU-Net $+$ $0.55$ MONAI;
Mir TTA; Argmax; Class-wise LCC \\

\hlg{Sigma} &
3D MedNeXt-B &
CLP, Scaling to $[0,1]$ &
$0.8$ Dice $+$ $0.2$ Focal &
Aff, Mir, Rot, Noi, Gam, Shift, Blr &
SW; Single model; No TTA; Argmax \\

HIT &
nnU-Net v2 PlainConvUNet and ResEnc &
NZ, RS, FG cropping &
Dice--CE &
Rot, Scl, Mir, Noi, Blr, Bri, Con, Gam, Res &
Equal-weight branch fusion; No additional PP \\

\hlg{Ahus\_AIM} &
Coarse-to-fine 3D U-Net &
CLP, NZ, RS, Coord &
Focal; Jaccard; BDoU; Rot consistency &
Gam, Rot, Crop jitter, RS jitter, Gain, Speckle &
Coarse-to-fine; 5-fold logit fusion;
FG thresholding; Class-wise LCC \\

\bottomrule
\end{tabular}%
}

\vspace{3pt}
\begin{minipage}{\textwidth}
\footnotesize
\textit{Abbreviations.}
CLP: clipping; NZ: normalization; RS: resampling;
FG: foreground; RAS: right--anterior--superior;
Coord: coordinate channels; CE: cross-entropy;
KD: knowledge distillation;
LCC: largest connected component;
DT: distance transform; BDoU: boundary difference over union;
DS: deep supervision;
SW: sliding window; TTA: test-time augmentation;
PP: postprocessing; NA: not available.
Rot: rotation; Scl: scaling; Def: deformation;
Noi: noise; Blr: blur; Bri: brightness; Con: contrast;
Res: resolution; Gam: gamma; Mir: mirroring;
Shp: sharpening; Ers: erasing; Filt: filtering;
Inv: inversion; Aff: affine transformation.
\end{minipage}

\end{table*}

\hlg{The final pipelines submitted for Task~2 are compared in} \textbf{Table~\ref{tab:task2_method_comparison}} and \textbf{Table~\ref{tab:task2_method_comparisona}}.

\textbf{\textit{Preprocessing and Data Augmentation.}}
All ten teams formulated Task~2 as a three-class volumetric 
segmentation problem, distinguishing the anterior and 
posterior MV leaflets from the background. As summarised 
in \textbf{Table~\ref{tab:task2_method_comparisona}}, patch-based 3D 
processing remained the predominant strategy, with 
modality-specific preprocessing adapted to ultrasound 
intensity characteristics and anisotropic voxel spacing. 
Intensity preprocessing mainly included z-score normalisation, 
percentile-based clipping, and linear intensity scaling. 
Spatial preprocessing involved canonical orientation 
standardisation, foreground cropping, and resampling to 
dataset-specific or isotropic voxel spacing, while some 
methods retained native voxel spacing. Coarse-to-fine 
preprocessing strategies additionally incorporated 
zero-intensity border removal and prediction-guided 
region-of-interest (ROI) extraction. Normalised spatial 
coordinates were introduced as auxiliary input channels 
to provide explicit positional information. Conventional 
data augmentation strategies included random rotation, 
scaling, mirroring, elastic deformation, Gaussian noise 
and blur, brightness and contrast perturbations, gamma 
correction, and low-resolution simulation. Extended 
augmentation strategies involved random affine 
transformations, intensity shifts, crop-centre 
perturbations, and in-plane spacing jitter. Unlike 
Task~1, the separate delineation of the anterior and 
posterior leaflets motivated anatomy-aware augmentation, 
particularly the restriction of mirroring to selected 
spatial axes to preserve leaflet identity. Ultrasound-specific 
augmentation, including gain perturbation and speckle 
simulation, was also explored to account for variations 
in acoustic appearance. Foreground-aware and class-balanced 
patch sampling were employed to increase the representation 
of leaflet voxels during training. Overall, preprocessing 
and augmentation strategies focused on ultrasound intensity 
variability, spatial anisotropy, class imbalance, and the 
preservation of anatomical relationships between the two 
MV leaflets.

\textbf{\textit{Architecture and Loss Functions.}}
Convolutional encoder--decoder architectures dominated 
the submitted methods, with six of the ten teams 
incorporating nnU-Net or its variants into their 
segmentation pipelines. As summarised in 
\textbf{Table~\ref{tab:task2_method_comparisona}}, the architectures 
included conventional PlainConvUNet, residual-encoder 
nnU-Net, SegResNetDS, MedNeXt-B, and pretrained VISTA3D 
models. Architectural diversity was further introduced 
through heterogeneous ensembles combining different 
encoder--decoder architectures and patch sizes. 
Cross-modal segmentation networks incorporated 
modality-specific input stems, shared residual encoders, 
learnable task prompts, and task-specific segmentation 
heads to exploit complementary anatomical information 
from CT and TEE. Additional architectural extensions 
included class-query-based segmentation heads, 
frequency-aware logit refinement, and cascaded 
coarse-to-fine segmentation with explicit spatial 
coordinate channels. Regarding loss functions, the 
combination of multi-class Dice and cross-entropy (CE) 
losses remained the predominant supervised objective, 
frequently accompanied by deep supervision. Alternative 
region-based objectives included focal loss and Jaccard 
loss, with class-specific weighting employed to address 
imbalanced voxel distributions among the background, 
anterior leaflet, and posterior leaflet classes. 
Boundary-aware objectives, including Hausdorff 
distance-transform loss and Boundary Difference over 
Union (BDoU) loss, were introduced to improve leaflet 
boundary delineation. Rotation-consistency regularisation 
was employed to encourage spatially consistent feature 
representations, while dual selective knowledge 
distillation incorporated reliability-weighted soft 
targets from internally trained CT and TEE teachers. 
Compared with Task~1, the architectural and 
loss-function designs in Task~2 placed greater emphasis 
on multi-class discrimination, leaflet-specific boundary 
delineation, class imbalance, and cross-modal knowledge 
transfer, rather than pseudo-label-based self-training.

\textbf{\textit{Post-processing and Model Ensembling.}}
Model ensembling was adopted by seven of the ten teams, 
with five-fold cross-validation-based ensembling being 
the predominant strategy. As summarised in 
\textbf{Table~\ref{tab:task2_method_comparisona}}, ensemble fusion 
was mainly performed through probability-level or 
logit-level averaging, while heterogeneous architectures 
and different patch sizes were used to increase model 
diversity. Hierarchical probability fusion was also 
employed to aggregate predictions within and across 
different model families. Sliding-window inference 
with overlapping patches and Gaussian-weighted blending 
was widely adopted, with patch overlap ratios reaching 
80\%. Alternative inference strategies involved 
coarse-to-fine segmentation, in which an initial 
volumetric prediction defined an anatomical ROI for 
subsequent fine-resolution segmentation. Mirror-based 
test-time augmentation (TTA) was explicitly employed 
by five teams, using either all three spatial axes 
or selected axes to account for leaflet-specific 
anatomical relationships. Connected-component filtering 
remained the predominant post-processing strategy, 
with five teams employing class-wise 
largest-connected-component (LCC) filtering. 
Foreground-level component filtering was also adopted 
to preserve small but potentially valid leaflet 
fragments without altering their class identities. 
Additional geometric refinement strategies included 
class-wise hole filling, distance-aware component 
filtering, and geodesically restricted morphological 
opening, with component volumes and spatial distances 
used to constrain anatomical refinement. Three teams 
retained direct segmentation outputs without additional 
connected-component or morphological post-processing. 
Voxel-wise argmax was employed by nine teams, while 
an alternative strategy applied a threshold of 0.70 
to the summed leaflet probabilities before class 
assignment. All methods restored the final predictions 
to the original image geometry. Compared with Task~1, 
post-processing in Task~2 placed greater emphasis on 
class-wise anatomical refinement, preservation of 
valid leaflet fragments, and maintenance of the 
separate identities of the anterior and posterior 
MV leaflets.

\textbf{\textit{Specification of the Learning Process.}}
Unlike Task~1, Task~2 provided 105 manually labelled 
TEE volumes without a dedicated unlabelled training set. 
Supervised multi-class segmentation therefore constituted 
the predominant learning paradigm. Eight of the ten teams 
used only the challenge-provided TEE training volumes, 
while two incorporated additional labelled 
volume, from the publicly available 
MVSeg2023 dataset. Cross-modal joint learning and dual 
selective knowledge distillation were also explored to 
transfer anatomical knowledge between CT and TEE. Model 
initialisation strategies included random initialisation, 
end-to-end fine-tuning of externally pretrained VISTA3D 
weights, and knowledge transfer from internally trained 
cross-modal models. Six teams employed five-fold 
cross-validation in at least part of their final training 
pipelines, three adopted fixed internal validation 
partitions, and one trained its final model on all 
175 publicly available TEE volumes without an independent 
validation split. As summarised in 
\textbf{Table~\ref{tab:task2_method_comparison}}, stochastic gradient 
descent (SGD) with Nesterov momentum and polynomial 
learning-rate decay remained the predominant optimisation 
strategy for nnU-Net-based architectures, with initial 
learning rates of $10^{-2}$ for supervised training 
and $10^{-3}$ for cross-modal fine-tuning. AdamW was 
commonly employed in alternative architectures, with 
principal initial learning rates ranging from $10^{-4}$ 
to $5\times10^{-4}$. A hybrid Muon--AdamW optimisation 
strategy incorporating linear warm-up and cosine decay 
was also explored. Training budgets ranged from 100 
to 1,500 epochs per model, with 250 epochs being common 
among conventional nnU-Net-based methods. Compared 
with Task~1, the learning strategies in Task~2 relied 
primarily on supervised multi-class segmentation, 
pretrained representation transfer, and cross-modal 
knowledge distillation rather than pseudo-label-based 
self-training. However, the previous public release 
of the TEE dataset introduced a risk of overlap between 
supplementary training data and the challenge evaluation 
sets. Task~2 
performance was therefore reported separately and 
excluded from the overall competitive ranking to 
mitigate the influence of prior data exposure.

\subsubsection{Task 3: Surgical Video Segmentation}
\label{sec:task3_method_analysis}

\begin{table*}[!t]
\centering
\caption{Comparison of model configurations and training 
strategies across ten participating teams in Task 3.
\hlg{Column definitions as in} Table~\ref{tab:task1_method_comparison}\hlg{.}}
\label{tab:task3_method_comparison}

\setlength{\tabcolsep}{3.5pt}
\renewcommand{\arraystretch}{1.25}

\resizebox{\textwidth}{!}{
\begin{tabular}{lcccccccccccccc}
\toprule

\textbf{Team}
& \textbf{Type}
& \textbf{\hlg{{\#}Models}}
& \textbf{Input size}
& \textbf{\hlg{Params/model} (M)}
& \textbf{GFLOPs\hlg{/forward}}
& \textbf{Batch size}
& \textbf{LR}
& \textbf{Epochs\hlg{/model}}
& \textbf{CV}
& \textbf{TTA}
& \textbf{External data}
& \textbf{Pretrained}
& \textbf{Optimizer}
& \textbf{Device} \\

\midrule

Fitz
& E2E
& \hlg{18}
& $512 \times 896$; $518 \times 896$
& \hlg{31.91--100.04}
& \hlg{158.1--748.7}
& 6--16
& $1\times10^{-5}$--$3\times10^{-4}$
& \hlg{220--320}
& Yes
& Yes
& No
& Yes
& AdamW
& A100 \\

FARM
& 2S
& \hlg{5}
& $512 \times 288$; $1008 \times 1008$
& 18.50
& 6156.47
& 4
& $2\times10^{-4}$
& 100
& Yes
& Yes
& No
& Yes
& AdamW
& RTX~4090 \\

mgazda
& E2E
& \hlg{18}
& $704 \times 1248$; $640 \times 1152$
& 315.83
& \hlg{2965--3720}
& 3--6
& $1.5\times10^{-5}$--$2\times10^{-4}$
& 100
& Yes
& Yes
& No
& Yes
& AdamW
& H200 \\

MVAA\_LLL
& E2E
& \hlg{N/A}
& $336 \times 588$
& \hlg{320.2}
& N/A
& 8
& $1\times10^{-5}$--$2\times10^{-4}$
& 150
& No
& Yes
& No
& Yes
& AdamW
& PRO 6000 \\

hars25
& E2E
& \hlg{3}
& $448 \times 798$
& \hlg{88.99}
& \hlg{339.5}
& 2--4
& $5\times10^{-6}$--$2\times10^{-4}$
& \hlg{70}
& No\hlg{$^{a}$}
& Yes
& No
& Yes
& AdamW
& PRO 6000 \\

Deeper
& E2E
& \hlg{1}
& $448 \times 896$
& 97.526
& 240.664
& 4
& $1\times10^{-5}$
& 200
& No
& \hlg{Yes}
& No
& Yes
& AdamW
& V100 \\

SgmLab
& MS
& \hlg{N/A}
& $448$--$720 \times$ $800$--$1280$
& \hlg{12.024--86.826$^{b}$}
& \hlg{5.683--665.168$^{b}$}
& 2--8
& $2\times10^{-5}$--$3\times10^{-4}$
& \hlg{60--280$^{b}$}
& No
& Yes
& No
& Yes
& AdamW
& RTX 4090 \\

Sigma
& E2E
& \hlg{10}
& $448 \times 800$
& \hlg{31.98--47.40}
& \hlg{97.60--184.39}
& 2
& $5\times10^{-6}$--$1.5\times10^{-4}$
& 100
& \hlg{Yes$^{a}$}
& Yes
& No
& Yes
& AdamW
& RTX 4090 \\

HIT
& E2E
& \hlg{3}
& $448 \times 800$
& \hlg{31.91--44.67}
& \hlg{123.49--154.44}
& 3--8
& $2\times10^{-4}$
& 200
& No
& Yes
& No
& Yes
& AdamW
& RTX 5090 \\

Ahus\_AIM
& E2E
& \hlg{6}
& $512 \times 912$
& \hlg{17.003$^{c}$}
& \hlg{1737.021}
& 4
& $1\times10^{-4}$--$1\times10^{-3}$
& \hlg{65}
& Yes
& Yes
& No
& Yes
& Muon
& RTX 5090 \\

\bottomrule
\end{tabular}
}

\vspace{2pt}
\begin{minipage}{\textwidth}
\footnotesize
E2E: end-to-end; 
2S: two-stage; 
MS: multi-stage; 
CV: cross-validation; 
TTA: test-time augmentation; 
N/A: not available.
\hlg{$^{a}$Sigma trained all six leave-one-video-out folds; hars25 trained two of the six.}
\hlg{$^{b}$SAM3: 12.024~M trainable of 458.261~M parameters, GFLOPs not measured. The lowest GFLOPs value is the detector ($320 \times 320$ input), whose epochs were not reported.}
\hlg{$^{c}$320.132~M including the frozen encoder.}
\end{minipage}

\end{table*}

\begin{table*}[!t]
\centering
\caption{Comparison of model architectures, preprocessing, loss functions,
data augmentation, and inference strategies in Task 3 (Surgical Video).}
\label{tab:task3_method_comparisona}

\setlength{\tabcolsep}{3.5pt}
\renewcommand{\arraystretch}{1.25}

\resizebox{\textwidth}{!}{%
\begin{tabular}{llllll}
\toprule

\textbf{Team} &
\textbf{Architecture} &
\textbf{Preprocessing} &
\textbf{Loss functions} &
\textbf{Data augmentation} &
\textbf{Inference and postprocessing} \\

\midrule

Fitz &
U-Net++ (EfficientNet-B5) and DINOv2 with DPT &
IN, Rsz &
Dice--BCE; UniMatch; FixMatch; Boundary; Skeleton recall &
Rot, Scl, Shift, Mir, Noi, Blr, Bri, Con, Sat,
CutMix, Feature dropout &
4-view TTA; 6-fold fusion;
DINOv2/UniMatch/FixMatch ($0.3/0.3/0.4$);
Threshold $0.55$ \\

FARM &
Two-stage SAM3-LoRA &
Rsz &
SAM3 losses; Weighted pseudo-label supervision ($0.5$) &
Mir, Rot, Bri, Con &
5-fold teacher/student training; 4-view TTA;
Candidate union; Thresholding $0.35$ \\

mgazda &
DINOv3 ViT-L/16 with DPT (3 profiles) &
IN, Rsz &
$0.7$ Dice $+$ $0.3$ Focal;
Aux CE; Mean Teacher; Synthetic occlusion &
Mild Geo, Photo; GIN; Occlusion synthesis &
Mir TTA (horizontal); Logit calibration;
18-model probability fusion \\

MVAA\_LLL &
DINOv2 ViT-L/14 with CNN stem and U-Net decoder &
NZ, Rsz &
$0.7$ Dice $+$ $0.3$ Focal; Mean Teacher &
Geo, Photo; Weak/strong views &
Mir TTA; Probability averaging;
Thresholding; No additional PP \\

hars25 &
DINOv2 ViT-B/14 with DPT &
\hlg{IN,} Rsz &
$0.7$ Dice $+$ $0.3$ Focal; Masked BCE &
Mir, Rot90, Bri, Con, Noi; Weak/strong views &
8-view D4 TTA; 3-member probability fusion;
Thresholding \\

Deeper &
DINOv2 ViT-B/14 with DPT &
IN, Rsz &
$0.7$ Dice $+$ $0.3$ Focal; Confidence-masked BCE &
Mir, Rot, Bri, Con; Crop, Sat, Hue, Blr
(strong views) &
4-view TTA; Probability averaging;
Dual thresholding \\

SgmLab &
U-Net++, DeepLabV3+, SegFormer;
SAM3, DINOv3 &
Rsz, FG sampling &
Dice--Focal; BCE; IoU; Masked L1;
Pseudo-label supervision &
Box jitter, Aff, Photo, Noi; Masked pretraining &
Adaptive fusion; Sequential blending;
Temporal smoothing; Detector-based cleanup \\

Sigma &
Mask2Former and U-Net &
IN, Rsz, Pad &
Query loss; Focal--Tversky; Boundary BCE &
Bri, Con, Sat, Gam, FDA &
4-view TTA (U-Net); Weighted 10-model fusion;
Threshold $0.375$; Component filtering; PIP cleanup \\

HIT &
U-Net++ (EfficientNet-B6/B5/B6-hard) &
IN, Rsz &
$0.7$ Dice $+$ $0.3$ Focal; Pseudo-label consistency &
Mir, Rot90, Bri, Con, Gam, Noi &
4-view TTA; $0.4/0.4/0.2$ fusion;
Threshold $0.40$; PIP cleanup \\

Ahus\_AIM &
DINOv3 ViT-L/16 with UPerNet and LoRA &
IN, Rsz, HSV cap &
Similarity-aware Focal; Jaccard; BDoU &
Mir, Rot, Zoom, Gam, Bri, Con, Sat,
Gray, CLAHE, Copy-paste, CutMix &
4-view TTA (flip and $\pm5^\circ$);
6-fold logit fusion; Threshold $0.55$ \\

\bottomrule
\end{tabular}%
}

\vspace{3pt}
\begin{minipage}{\textwidth}
\footnotesize
\textit{Abbreviations.}
IN: ImageNet normalization; NZ: normalization;
Rsz: resizing; Pad: padding; FG: foreground;
CLP: clipping; RS: resampling;
CE: cross-entropy; BCE: binary cross-entropy;
IoU: intersection over union;
BDoU: boundary difference over union;
LCC: largest connected component;
TTA: test-time augmentation; PP: postprocessing;
NMS: non-maximum suppression;
PIP: picture-in-picture; FDA: frequency-domain augmentation;
GIN: global intensity non-linear augmentation;
LoRA: low-rank adaptation;
Geo: geometric augmentation; Photo: photometric augmentation.
Rot: rotation; Rot90: $90^\circ$ rotation;
Scl: scaling; Mir: mirroring; Aff: affine transformation;
Noi: noise; Blr: blur; Bri: brightness; Con: contrast;
Res: resolution; Gam: gamma; Sat: saturation;
Gray: grayscale; HSV: hue--saturation--value;
CLAHE: contrast-limited adaptive histogram equalization.
\end{minipage}

\end{table*}

\hlg{The final pipelines submitted for Task~3 are compared in} \textbf{Table~\ref{tab:task3_method_comparison}} and \textbf{Table~\ref{tab:task3_method_comparisona}}. 

\textbf{\textit{Preprocessing and Data Augmentation.}}
All ten teams formulated Task~3 as a two-dimensional 
(2D) frame-based segmentation problem, with full-frame 
processing being the predominant strategy. As summarised 
in \textbf{Table~\ref{tab:task3_method_comparisona}}, preprocessing 
primarily involved RGB image conversion, spatial resizing, 
intensity normalisation, and label-preserving interpolation. 
Seven teams explicitly employed ImageNet normalisation 
to match the input requirements of their pretrained visual 
encoders. Input resolutions varied considerably across 
methods, ranging from $336\times588$ to $720\times1280$ 
pixels for rectangular inputs, with a square input of 
$1008\times1008$ pixels used for SAM3 \hlg{by FARM after an initial resize to $512\times288$ pixels}. Additional 
preprocessing strategies included two-step resizing, 
aspect-ratio-preserving resizing, stride-aligned padding, 
and HSV-based brightness clipping. Transformer-based 
architectures generally employed input dimensions 
compatible with their encoder patch sizes. Conventional 
data augmentation included random flipping, rotation, 
scaling, brightness and contrast perturbations, gamma 
correction, Gaussian noise, and Gaussian blur. 
Weak-to-strong augmentation, CutMix, and feature-level 
dropout were incorporated into semi-supervised learning 
pipelines to encourage prediction consistency under 
different perturbations. More specialised appearance 
augmentation strategies included \hlg{global intensity non-linear} 
augmentation (GIN), frequency-domain augmentation (FDA), 
and contrast-limited adaptive histogram equalisation 
(CLAHE). Surgical-scene simulation through instrument 
copy-paste, synthetic occlusion, GAN-based rendering, 
and surgical-thumbnail overlays was explored to account 
for partial anatomical visibility and instrument-induced 
occlusion. Additional strategies included detector-box 
jittering for prompt-based segmentation and masked-image 
reconstruction for self-supervised representation 
learning. Foreground-aware sampling and hard-sample 
weighting were employed to increase the representation 
of foreground-containing and difficult training samples. 
Compared with Tasks~1 and~2, preprocessing and 
augmentation in Task~3 placed greater emphasis on 
visual appearance variability, surgical illumination, 
instrument occlusion, and compatibility with pretrained 
visual encoders. Frequency-domain augmentation and 
surgical-scene simulation represented modality-specific 
extensions beyond conventional image transformations.

\textbf{\textit{Architecture and Loss Functions.}}
Compared with the predominance of nnU-Net-based architectures 
in Tasks~1 and~2, Task~3 exhibited greater architectural 
diversity, with widespread adoption of pretrained visual 
foundation models and hybrid convolutional--transformer 
segmentation frameworks. As summarised in 
\textbf{Table~\ref{tab:task3_method_comparisona}}, seven teams 
incorporated DINO-family visual encoders, including DINOv2 
and DINOv3, while two employed SAM3-based prompt-conditioned 
segmentation. Representative convolutional architectures 
included U-Net++, DeepLabV3+, and U-Net with EfficientNet 
or ConvNeXtV2 encoders, whereas transformer-based approaches 
included SegFormer, Mask2Former, and DINO-based segmentation 
networks. Multi-scale feature integration was achieved 
through dense prediction transformer (DPT) decoders, 
UPerNet, feature pyramid networks, and image-guided 
feature upsampling. Low-rank adaptation (LoRA) was employed 
for parameter-efficient adaptation of pretrained foundation 
models. Additional architectural strategies included 
the integration of transformer representations with local 
convolutional features, auxiliary multi-class anatomical 
supervision, and heterogeneous teacher--student frameworks. 
Regarding loss functions, Dice loss combined with focal 
loss or binary cross-entropy (BCE) constituted the 
predominant supervised objective. Alternative region-based 
objectives included focal--Tversky loss, Jaccard loss, 
and intersection over union (IoU) loss. Boundary-aware 
objectives, including narrow-band boundary loss, 
skeleton-recall loss, soft-boundary BCE, and Boundary 
Difference over Union (BDoU) loss, were employed to 
improve the delineation of thin and partially visible 
valvular structures. Query-based segmentation incorporated 
Hungarian matching with classification, mask, and Dice 
losses, while auxiliary multi-class cross-entropy and 
similarity-aware focal losses were introduced to 
distinguish the MV from surrounding anatomical structures 
and surgical objects. Masked $\ell_1$ reconstruction 
was employed for self-supervised representation learning. 
Semi-supervised objectives primarily involved FixMatch, 
UniMatch, Mean Teacher, and their variants, incorporating 
weak-to-strong consistency learning, confidence-masked 
supervision, and weighted pseudo-label losses. Compared 
with Tasks~1 and~2, the architectural and loss-function 
designs in Task~3 placed greater emphasis on transferable 
visual representations, multi-scale feature integration, 
anatomical and surgical-object discrimination, boundary 
preservation, and learning from uncertain pseudo-labels.

\textbf{\textit{Post-processing and Model Ensembling.}}
Model ensembling was widely adopted in Task~3, with 
nine of the ten teams combining multiple segmentation 
models. Compared with Tasks~1 and~2, ensemble diversity 
was achieved through different training partitions, 
visual encoders, segmentation architectures, auxiliary 
objectives, and semi-supervised learning strategies. 
As summarised in \textbf{Table~\ref{tab:task3_method_comparisona}}, 
prediction fusion primarily involved probability-level 
or logit-level averaging, using equal weights, fixed 
model-specific weights, or hierarchical fusion strategies. 
Alternative approaches included candidate-mask aggregation 
with union selection, profile-specific logit calibration, 
confidence-adaptive weighting, and sequential probability 
refinement using complementary foundation models. 
Test-time augmentation (TTA) was employed by all ten 
teams in at least part of their inference pipelines. 
Common transformations included horizontal and vertical 
flipping, small-angle rotations, and eight-way dihedral 
($D_4$) transformations. Foreground decisions were 
primarily based on fixed probability thresholds ranging 
from 0.33 to 0.65. Unlike Tasks~1 and~2, conventional 
largest-connected-component (LCC) filtering was not 
adopted in the final Task~3 pipelines, as the visible 
MV may consist of multiple disconnected regions owing 
to surgical-instrument occlusion or partial anatomical 
visibility. Alternative post-processing strategies 
included confidence- and size-aware component filtering, 
video-specific picture-in-picture (PIP) artefact 
suppression, detector-guided region-of-interest (ROI) 
filtering, and adaptive thresholding for empty 
predictions. Although all ten teams adopted frame-based 
segmentation networks, only one explicitly incorporated 
temporal post-processing through Gaussian smoothing 
across neighbouring frames. Final predictions were 
mapped back to the required frame dimensions. Overall, 
inference strategies in Task~3 placed greater emphasis 
on prediction consensus, preservation of disconnected 
anatomical regions, and targeted false-positive 
suppression rather than global anatomical connectivity. 
The limited use of temporal information indicates that 
surgical video segmentation was predominantly approached 
as an independent image segmentation problem.

\begin{table*}[!t]
\centering
\caption{{Design choices. Each cell lists the tasks in which the submitted pipeline used the strategy (C: Task 1; T: Task 2; V: Task 3; --: \hlg{not used or} reported).}}
\label{tab:strategy_matrix}

\fontsize{8pt}{10pt}\selectfont
\setlength{\tabcolsep}{3.5pt}
\renewcommand{\arraystretch}{1.25}

\resizebox{\textwidth}{!}{%
\begin{tabular}{lcccccccccccc}
\toprule

\multirow{2}{*}{\textbf{Team}}
& \multicolumn{3}{c}{\textbf{Architecture}}
& \multicolumn{3}{c}{\textbf{Unlabelled Data}}
& \multicolumn{2}{c}{\textbf{Inference}}
& \multicolumn{2}{c}{\textbf{External Resources}}
& \multirow{2}{*}{\textbf{B.Loss}}
& \multirow{2}{*}{\textbf{C.Filtering}}\\

\cmidrule(lr){2-4}
\cmidrule(lr){5-7}
\cmidrule(lr){8-9}
\cmidrule(lr){10-11}

& \shortstack{{nnU-Nets}}
& \shortstack{{F.Encoder}}
& \shortstack{{S.Network}}
& {SSL}
& {Online}
& {Offline}
& {Ensemble}
& {TTA}
& \shortstack{{Data}}
& \shortstack{{Weights}}
\\

\midrule

Fitz\hlg{$^{\mathrm{a}}$}
& C, T & V & C, T
& C & V & --
& C, T, V & C, T, V
& T & V & V & C, T \\

FARM
& C & C, V & --
& -- & C & V
& C, T, V & T, V
& -- & C, V & -- & C, T \\

mgazda
& C, T & V & --
& -- & V & --
& C, T, V & C, T, V
& -- & V & -- & C, T \\

MVAA\_LLL
& C, T & V & --
& -- & V & C
& C, T, V\hlg{$^{\mathrm{b}}$} & C, T, V
& -- & V & -- & C, T \\

hars25
& C, T & V & --
& -- & V & C
& C, V & C, V
& T & V & -- & C, T \\

Deeper
& -- & C, T, V & --
& -- & C, V & --
& C & C, V
& -- & C, T, V & C & C \\

SgmLab
& C, T & V & --
& C, V & C, V & C, V
& C, T, V & C, T, V
& -- & V & C, T & C, T \\

Sigma
& C & -- & --
& -- & -- & C
& C, V & C, V
& -- & V & V & C, V \\

HIT
& C, T & -- & --
& -- & C, V & --
& T, V & V\hlg{$^{\mathrm{c}}$}
& -- & V & -- & C \\

Ahus\_AIM
& -- & V & --
& -- & -- & C, V
& C, T, V & V
& -- & V & C, T, V & C, T \\

\midrule

\textbf{Teams (C/T/V)}
& \textbf{8/6/0}
& \textbf{2/1/8}
& \textbf{1/1/0}
& \textbf{2/0/1}
& \textbf{4/0/7}
& \textbf{5/0/3}
& \textbf{9/7/9}
& \textbf{7/5/10}
& \textbf{0/2/0}
& \textbf{2/1/10}
& \textbf{3/2/3}
& \textbf{10/7/1} \\

\bottomrule
\end{tabular}%
}

\vspace{3pt}

\begin{minipage}{\textwidth}
\footnotesize
\textit{Abbreviations:}
nnU-Nets includes nnU-Net v1/v2, residual-encoder
variants, and STU-Net.
Foundation encoder (F.Encoder) includes DINOv2, DINOv3, SAM3,
VISTA3D, or STU-Net weights.
Shared network (S.Network) indicates a single network trained jointly
on more than one imaging modality.
Unlabelled data refers to challenge-provided unlabelled
images of the target modality, used for self-supervised
pretraining (SSL), online consistency or teacher--student
learning, or offline pseudo-labelling.
Ensemble indicates the combination of predictions
from multiple trained networks.
TTA denotes test-time augmentation.
External data refers to labelled images collected
outside the challenge.
External weights indicates initialisation from publicly
released pretrained weights, excluding checkpoints
pretrained by the participating teams themselves.
Boundary loss (B.Loss) includes boundary-, contour-, distance-,
or skeleton-based loss terms.
Component filtering (C.Filtering) includes largest-component
or component-size-based criteria.
$^{\mathrm{a}}$ The network submitted for TEE was also
distilled on unlabelled CT volumes through its CT branch\hlg{; no unlabelled TEE images were provided}.
\hlg{$^{\mathrm{b}}$} For video, the team reported five-fold
averaging but a single 80/20 data split; the number of
deployed networks is therefore not reported in
Table~\ref{tab:task3_method_comparison}.
\hlg{$^{\mathrm{c}}$} For CT, the team reported no custom TTA
beyond the nnU-Net defaults.
\end{minipage}
\end{table*}

\textbf{\textit{Specification of the Learning Process.}}
Given the limited availability of manually annotated 
surgical frames, nine of the ten teams incorporated 
unlabelled data into their learning pipelines. 
Semi-supervised learning strategies were broadly divided 
into online teacher--student consistency learning and 
offline pseudo-label-based self-training. \hlg{Seven} teams 
adopted online semi-supervised learning based on 
FixMatch, UniMatch, Mean Teacher, and their variants, 
in which predictions from weakly augmented unlabelled 
frames provided supervision for strongly augmented 
student inputs. Pseudo-label reliability was controlled 
through confidence-based filtering, separate foreground 
and background acceptance thresholds, minimum foreground 
area constraints, and progressive unsupervised loss 
weighting. Three teams employed offline self-training, 
retaining between 345 and 580 pseudo-labelled surgical 
frames. Pseudo-label screening strategies included 
entropy-based ranking, prediction confidence, foreground 
area, inter-model agreement, temporal-neighbour 
consistency, and prediction agreement across training 
epochs. Balanced sampling and uncertain-pixel exclusion 
were further employed to mitigate the influence of 
unreliable pseudo-labels. All ten teams adopted publicly 
released pretrained weights, including ImageNet-based 
EfficientNet and ConvNeXtV2 encoders, DINOv2, DINOv3, 
SAM3, Mask2Former, and the surgically pretrained 
SurgeNetXL encoder. Model adaptation strategies included 
end-to-end fine-tuning, staged encoder freeze--unfreeze 
training, and low-rank adaptation (LoRA), while 
masked-image reconstruction was additionally explored 
for in-domain self-supervised representation learning. 
No additional external task-specific segmentation 
datasets were reported. Video-level partitioning was 
widely adopted to reduce information leakage arising 
from correlations between frames within the same 
surgical recording. Representative partitioning 
strategies included five-fold video-level cross-validation, 
six-fold leave-one-video-out cross-validation, and 
fixed video-disjoint training--validation splits. 
As summarised in \textbf{Table~\ref{tab:task3_method_comparison}}, 
AdamW was the predominant optimiser, frequently 
combined with learning-rate warm-up, cosine annealing, 
polynomial decay, and differentiated encoder and decoder 
learning rates. Hybrid Muon--AdamW optimisation was 
also explored for foundation-model adaptation. Training 
schedules varied considerably across architectures 
and learning paradigms, including sequential supervised 
training, semi-supervised learning, pseudo-label 
retraining, and boundary-oriented fine-tuning. 
Validation-based checkpoint selection and early stopping 
were employed to mitigate overfitting. Compared with 
Tasks~1 and~2, the learning strategies in Task~3 
demonstrated greater reliance on pretrained visual 
representations, parameter-efficient adaptation, and 
unlabelled data utilisation. However, the independent 
contributions of foundation-model initialisation, 
semi-supervised learning, and model ensembling cannot 
be established without controlled comparisons under 
matched training and inference conditions.

\subsubsection{\texorpdfstring{\hlg{Cross-task synthesis of design choices}}{Cross-task synthesis of design choices}}
\label{sec:cross_task_synthesis}

\hlg{To relate these choices across tasks, }\textbf{Table~\ref{tab:strategy_matrix}} \hlg{maps the main strategies of the ten submitted pipelines onto the three tasks. With ten teams per task and co-occurring strategies, the counts are descriptive and do not support statistical or causal conclusions.}

\begin{table*}[!t]
\centering
\caption{Quantitative comparison of segmentation performance
across ten participating teams on three tasks.
Results are reported as mean (standard deviation)
\hlg{over 70 CT volumes, 50 TEE volumes (averaged over the two leaflets), and 83 video frames}.
The best results are highlighted in bold.
An asterisk (*) indicates a statistically significant
difference compared with the best-performing team
(Wilcoxon signed-rank test with Holm--Bonferroni correction,
adjusted $P<0.05$).}
\label{tab:segmentation_comparison}

\setlength{\tabcolsep}{5pt}
\renewcommand{\arraystretch}{1.15}

\resizebox{\textwidth}{!}{
\begin{tabular}{lccccccccc}
\toprule
\multirow{2}{*}{\textbf{Team}}
& \multicolumn{3}{c}{\textbf{CT}}
& \multicolumn{3}{c}{\textbf{TEE}}
& \multicolumn{3}{c}{\textbf{Surgical Video}} \\
\cmidrule(lr){2-4}
\cmidrule(lr){5-7}
\cmidrule(lr){8-10}
& DSC & HD (mm) & ASD (mm)
& DSC & HD (mm) & ASD (mm)
& DSC & HD (pixel) & ASD (pixel) \\
\midrule

Fitz
& \textbf{0.8536 (0.0868)}
& 5.0679 (6.1433)
& \textbf{0.3413 (0.7455)}
& 0.9002 (0.0234)$^{*}$
& 6.1489 (4.3089)$^{*}$
& 0.2954 (0.1462)$^{*}$
& 0.8501 (0.1792)
& 162.0872 (184.2721)$^{*}$
& 36.1385 (120.5702) \\

FARM
& 0.8462 (0.1177)$^{*}$
& 5.1020 (4.1658)
& 0.4439 (1.3376)$^{*}$
& 0.8608 (0.0504)$^{*}$
& 8.9664 (5.3030)$^{*}$
& 0.5288 (0.5022)$^{*}$
& \textbf{0.8546 (0.1744)}
& 167.5654 (244.6185)
& \textbf{28.4790 (86.1729)} \\

mgazda
& 0.8494 (0.1176)
& 4.9573 (2.6557)
& 0.4037 (1.0972)
& 0.8583 (0.0408)$^{*}$
& 9.1732 (4.4446)$^{*}$
& 0.4974 (0.3089)$^{*}$
& 0.8386 (0.1757)$^{*}$
& 170.4925 (222.6512)$^{*}$
& 35.7677 (120.1062)$^{*}$ \\

MVAA\_LLL
& 0.8390 (0.1353)$^{*}$
& 5.9526 (8.5211)
& 0.5536 (1.6948)$^{*}$
& 0.8569 (0.0425)$^{*}$
& 10.4119 (6.8542)$^{*}$
& 0.5123 (0.3523)$^{*}$
& 0.8460 (0.1838)
& \textbf{146.3001 (206.0126)}
& 31.1760 (118.4201) \\

hars25
& 0.8443 (0.1224)$^{*}$
& \textbf{4.9440 (3.2449)}
& 0.4163 (1.0997)
& \textbf{0.9464 (0.0076)}
& \textbf{3.1516 (3.4224)}
& \textbf{0.1367 (0.0313)}
& 0.8151 (0.1923)$^{*}$
& 243.2822 (530.7763)$^{*}$
& 105.1866 (528.6421)$^{*}$ \\

Deeper
& 0.8266 (0.1166)$^{*}$
& 5.2548 (2.5454)$^{*}$
& 0.3603 (0.3466)$^{*}$
& 0.8141 (0.0803)$^{*}$
& 11.7615 (7.6598)$^{*}$
& 0.7686 (0.7893)$^{*}$
& 0.8469 (0.1875)
& 181.5919 (285.4758)
& 60.4426 (266.5117) \\

SgmLab
& 0.8389 (0.1258)$^{*}$
& 5.8287 (7.3324)$^{*}$
& 0.5192 (1.5353)$^{*}$
& 0.8574 (0.0475)$^{*}$
& 9.3164 (5.1385)$^{*}$
& 0.5348 (0.4404)$^{*}$
& 0.8338 (0.2041)
& 172.0365 (214.5015)$^{*}$
& 36.4867 (115.6539)$^{*}$ \\

\hlg{Sigma}
& 0.8415 (0.1303)$^{*}$
& 6.4496 (12.0742)
& 0.5535 (1.6621)$^{*}$
& 0.7818 (0.0857)$^{*}$
& 17.4954 (10.6809)$^{*}$
& 1.0705 (1.0463)$^{*}$
& 0.8174 (0.1935)$^{*}$
& 177.7719 (151.5913)$^{*}$
& 34.6860 (58.6793)$^{*}$ \\

HIT
& 0.8408 (0.1224)$^{*}$
& 5.3266 (5.0978)
& 0.4775 (1.3703)$^{*}$
& 0.8528 (0.0461)$^{*}$
& 10.4321 (6.4301)$^{*}$
& 0.5460 (0.3699)$^{*}$
& 0.8013 (0.1895)$^{*}$
& 278.8223 (315.6323)$^{*}$
& 61.1210 (238.6632)$^{*}$ \\

Ahus\_AIM
& 0.8241 (0.1479)$^{*}$
& 6.0114 (10.9025)
& 0.6019 (2.4226)$^{*}$
& 0.8495 (0.0494)$^{*}$
& 9.7080 (5.5712)$^{*}$
& 0.5737 (0.5459)$^{*}$
& 0.8345 (0.1783)$^{*}$
& 153.5661 (226.4337)
& 32.3820 (129.8794) \\

\bottomrule
\end{tabular}
}
\end{table*}

Overall, ensembling was common to all three tasks, whereas backbone, use of unlabelled data, and post-processing differed by modality.
The cross-task analysis reveals distinct methodological patterns associated with the imaging modality and available supervision. Volumetric segmentation predominantly relied on nnU-Net-family architectures, adopted by eight teams for CT and six for 3D TEE, whereas eight teams incorporated pretrained foundation encoders for surgical video segmentation. \hlg{Only Fitz trained one network jointly on two modalities (CT and TEE), and no team used a single network for all three tasks.} The use of unlabelled data was similarly concentrated in CT and video, with nine teams exploiting unlabelled samples in each task, compared with no dedicated unlabelled TEE training cohort. Inference strategies also reflected differences in anatomical representation: connected-component filtering \hlg{(by size or largest component)} was adopted by all teams for CT and seven teams for TEE, but by only one team for surgical video. This difference is consistent with the need to preserve spatially disconnected visible valve regions under instrument occlusion and partial visibility. \hlg{Boundary-oriented losses were used by three teams for CT, two for TEE, and three for video.} 

\section{Results}

This section evaluates the top 10 teams across the three MVAA tasks, including quantitative and qualitative segmentation performance, task-specific and overall rankings, and ranking stability under different metric weightings.

\subsection{Quantitative Results}\label{sec:quantitative}

In the CT task (\textbf{Table~\ref{tab:segmentation_comparison}}), Fitz achieved the best performance in terms of both DSC and ASD, with values of 0.8536 (0.0868) and 0.3413 (0.7455), respectively. Fitz achieved a significantly higher DSC than FARM, MVAA\_LLL, hars25, Deeper, SgmLab, Sigma, HIT, and Ahus\_AIM (all Holm-adjusted $P < 0.05$), whereas the difference compared with mgazda was not statistically significant ($P_{\mathrm{adj}} = 0.4416$). For HD, hars25 achieved the lowest value of 4.9440 (3.2449), with significantly higher HD values observed for Deeper and SgmLab ($P_{\mathrm{adj}} = 0.0083$ and $0.0121$, respectively), while no statistically significant differences were found in comparisons with the other teams. Similarly, Fitz achieved the lowest ASD, with significantly lower values than those of FARM, MVAA\_LLL, Deeper, SgmLab, \hlg{Sigma}, HIT, and Ahus\_AIM (all Holm-adjusted $P < 0.05$), whereas the differences compared with mgazda and hars25 were not statistically significant. Overall, Fitz \hlg{achieved the best mean} DSC and ASD in the \hlg{CT} task.

In the TEE task (\textbf{Table~\ref{tab:segmentation_comparison}}), hars25 achieved the best performance across all three evaluation metrics, with a DSC of 0.9464 (0.0076), an HD of 3.1516 (3.4224), and an ASD of 0.1367 (0.0313). Compared with the other nine teams, hars25 demonstrated statistically significant differences in all three metrics (all Holm-adjusted $P < 0.05$), achieving a higher DSC and lower HD and ASD, indicating superior segmentation overlap and boundary accuracy. Notably, in addition to achieving the best mean performance, hars25 exhibited relatively low standard deviations for DSC and ASD (0.0076 and 0.0313, respectively), suggesting consistent performance across cases. Overall, \hlg{the TEE task} showed the clearest performance separation among the three tasks, with hars25 demonstrating statistically significant superiority across all evaluation metrics.

In the surgical video task (\textbf{Table~\ref{tab:segmentation_comparison}}), the participating teams exhibited substantial differences in performance across the evaluation metrics. For DSC, FARM achieved the highest value of 0.8546 (0.1744), although the differences compared with Fitz, MVAA\_LLL, Deeper, and SgmLab were not statistically significant. In contrast, FARM achieved significantly higher DSC than mgazda, hars25, Sigma, HIT, and Ahus\_AIM (all Holm-adjusted $P < 0.05$). For HD, MVAA\_LLL obtained the lowest value of 146.3001 (206.0126), with significantly lower HD than Fitz, mgazda, hars25, SgmLab, \hlg{Sigma}, and HIT (all Holm-adjusted $P < 0.05$). However, the differences compared with FARM, Deeper, and Ahus\_AIM were not statistically significant. For ASD, FARM achieved the best result of 28.4790 (86.1729), with significantly lower ASD than mgazda, hars25, SgmLab, \hlg{Sigma}, and HIT (all Holm-adjusted $P < 0.05$), whereas the differences compared with Fitz, MVAA\_LLL, Deeper, and Ahus\_AIM were not statistically significant. Overall, no single team demonstrated statistically significant superiority across all evaluation metrics in the \hlg{surgical video} task. FARM achieved the best mean performance in DSC and ASD, whereas MVAA\_LLL performed best in HD, highlighting potential differences in the trade-off between regional overlap accuracy and boundary distance accuracy among the participating methods.

\subsection{Qualitative Results}\label{sec:qualitative}

\begin{figure*}[t]
    \centering
    \includegraphics[width=0.95\textwidth]{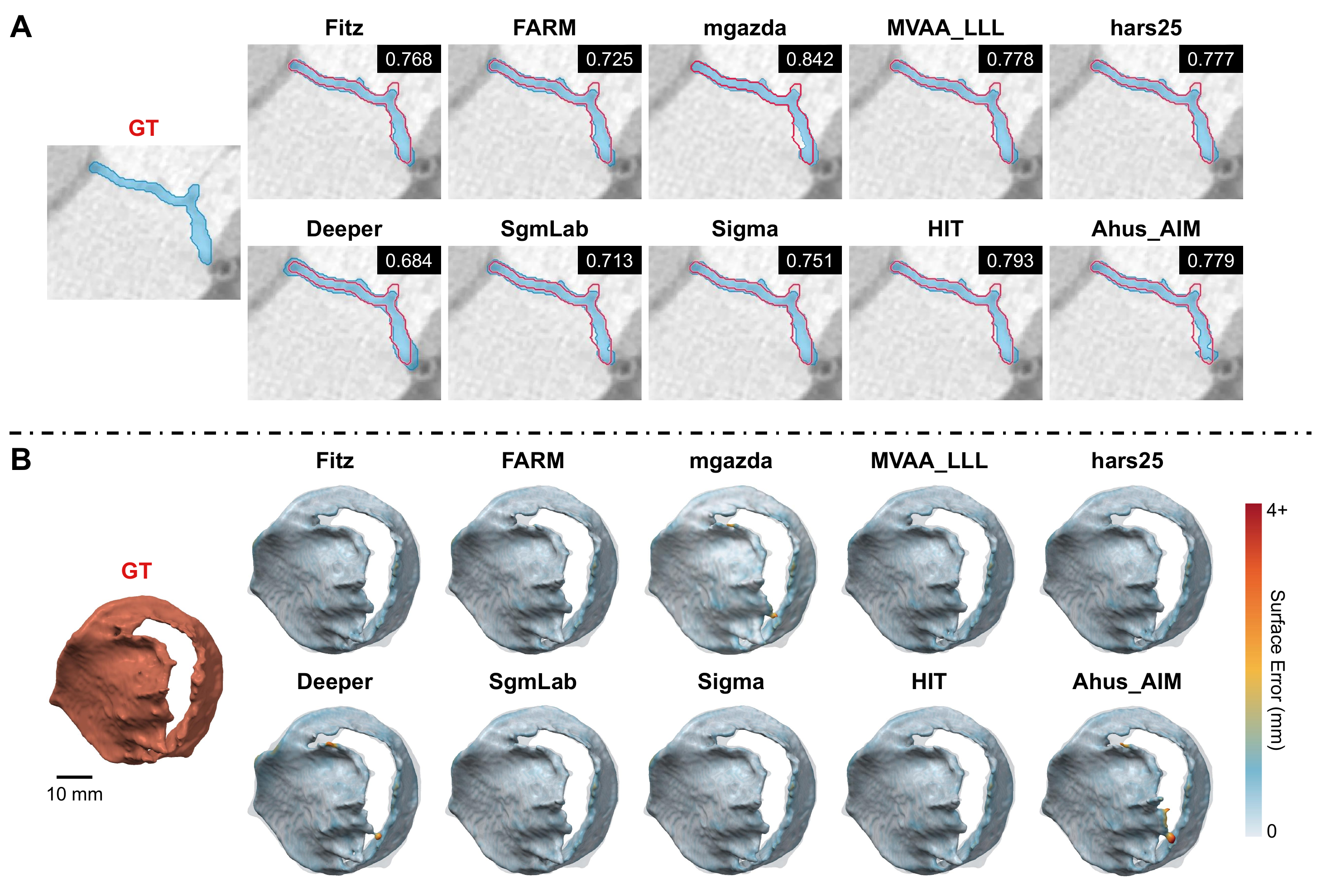}
    \caption{Qualitative comparison of Task 1 segmentation results on CT images. (A) Representative 2D segmentation results for the participating teams. \hlg{Blue} overlays indicate predicted regions, and \hlg{red} contours indicate the ground truth boundaries. Numbers indicate the Dice similarity coefficient (DSC) \hlg{on the displayed slice}. (B) Three-dimensional surface visualizations and corresponding surface error maps relative to the ground truth. The color bar represents surface errors in millimetres, with warmer colours indicating larger discrepancies.}
    \label{fig:task1_segmentation}
\end{figure*}

\textbf{Fig.~\ref{fig:task1_segmentation}} presents the 
qualitative segmentation results and spatial distribution 
of surface errors for Task~1. In the representative 2D 
CT slice (\textbf{Fig.~\ref{fig:task1_segmentation}A}), all teams 
successfully captured the overall shape and orientation 
of the target structure, although discrepancies remained 
along its thin and irregular boundaries. The 
DSC \hlg{on the displayed slice} ranged from 0.684 to 0.842. mgazda achieved the highest 
DSC (0.842), followed by HIT (0.793), Ahus\_AIM (0.779), MVAA\_LLL 
(0.778), hars25 (0.777), Fitz (0.768), Sigma (0.751), 
FARM (0.725), SgmLab (0.713), and Deeper (0.684). 
The 3D surface reconstructions (\textbf{Fig.~\ref{fig:task1_segmentation}B}) further reveal differences in geometric agreement with the ground truth. Most teams recovered the overall anatomical morphology, with FARM achieving the highest DSC (0.907), followed by Fitz and SgmLab (both 0.905) and Sigma (0.903). These methods exhibited relatively low surface errors across most of the reconstructed anatomy. mgazda, MVAA\_LLL, hars25 and HIT achieved DSC values of 0.892, 0.884, 0.886 and 0.885, respectively, with localized surface discrepancies. Deeper and \hlg{Ahus\_AIM} yielded lower DSC values of 0.856 and 0.866, respectively, accompanied by more pronounced focal errors. Ahus\_AIM exhibited several regions of elevated surface error along the leaflet boundaries.

\begin{figure*}[t]
    \centering
    \includegraphics[width=0.95\textwidth]{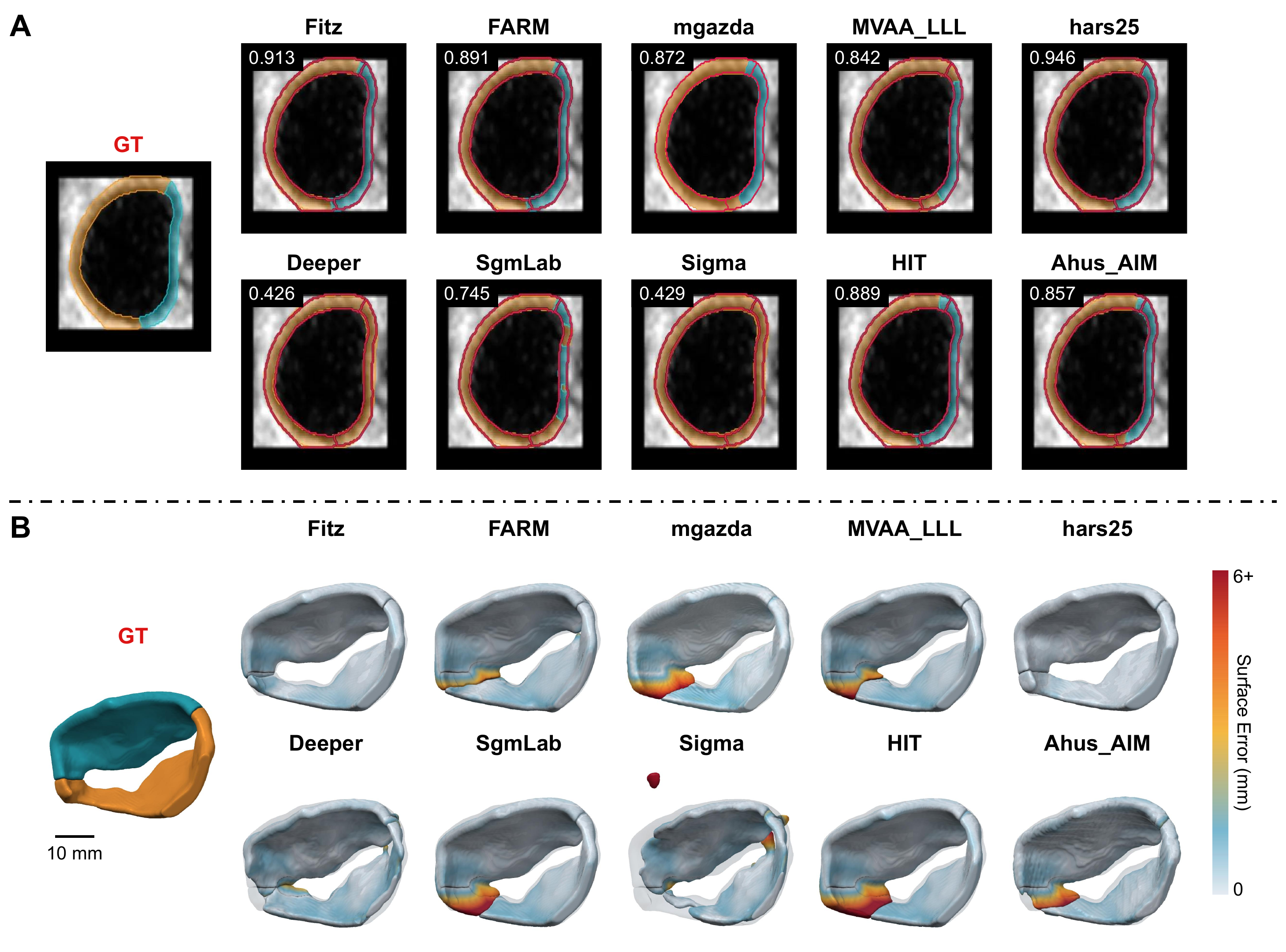}
    \caption{Qualitative comparison of 3D transesophageal echocardiography (TEE) segmentation results for Task 2. (A) Representative 2D segmentation results. Orange and cyan overlays represent the anterior and posterior mitral valve leaflets, respectively. \hlg{Red} contours indicate the ground truth boundaries. Numerical values indicate the Dice similarity coefficient (DSC) \hlg{on the displayed slice}. (B) Three-dimensional surface reconstructions and corresponding surface error maps relative to the ground truth. The colour scale ranges from 0 to 6+ mm, with warmer colours indicating larger surface discrepancies. }
    \label{fig:task2_segmentation}
\end{figure*}

\textbf{Fig.~\ref{fig:task2_segmentation}} presents the qualitative segmentation results and spatial distribution of surface errors for Task~2. In the representative 2D TEE image (\textbf{Fig.~\ref{fig:task2_segmentation}A}), most teams successfully delineated the overall morphology of the mitral valve leaflets, although differences remained in boundary alignment and the delineation of the leaflet junctions. The DSC \hlg{on the displayed slice} ranged from 0.426 to 0.946, with hars25 achieving the highest value (0.946), followed by Fitz (0.913), FARM (0.891), HIT (0.889), mgazda (0.872), Ahus\_AIM (0.857), and MVAA\_LLL (0.842). SgmLab achieved a DSC of 0.745, whereas Sigma and Deeper obtained substantially lower values of 0.429 and 0.426, respectively. The 3D surface reconstructions (\textbf{Fig.~\ref{fig:task2_segmentation}B}) further reveal differences in geometric fidelity across the participating methods. Most teams accurately reconstructed the overall leaflet morphology, with localized deviations concentrated around the leaflet junctions and free edges. The DSC values for the representative case ranged from 0.680 to 0.957. hars25 achieved the highest DSC of 0.957 and the lowest HD and ASD of 1.0~mm and 0.11~mm, respectively, indicating excellent agreement with the ground truth and minimal surface deviations. Fitz achieved the second-highest DSC of 0.885, with an HD of 2.8~mm and an ASD of 0.28~mm, followed by FARM (0.822), Ahus\_AIM (0.805), and MVAA\_LLL (0.802). The corresponding surface error maps revealed varying degrees of localized discrepancies, particularly at the junction between the anterior and posterior leaflets. SgmLab, mgazda, and HIT obtained DSC values of 0.797, 0.792, and 0.781, respectively, and exhibited more pronounced surface deviations in these regions. Deeper and Sigma yielded lower DSC values of 0.715 and 0.680, respectively. Notably, Sigma exhibited substantial local geometric deviations and a disconnected component, accompanied by the highest HD of 13.2~mm. 

\begin{figure*}[t]
    \centering
    \includegraphics[width=0.95\textwidth]{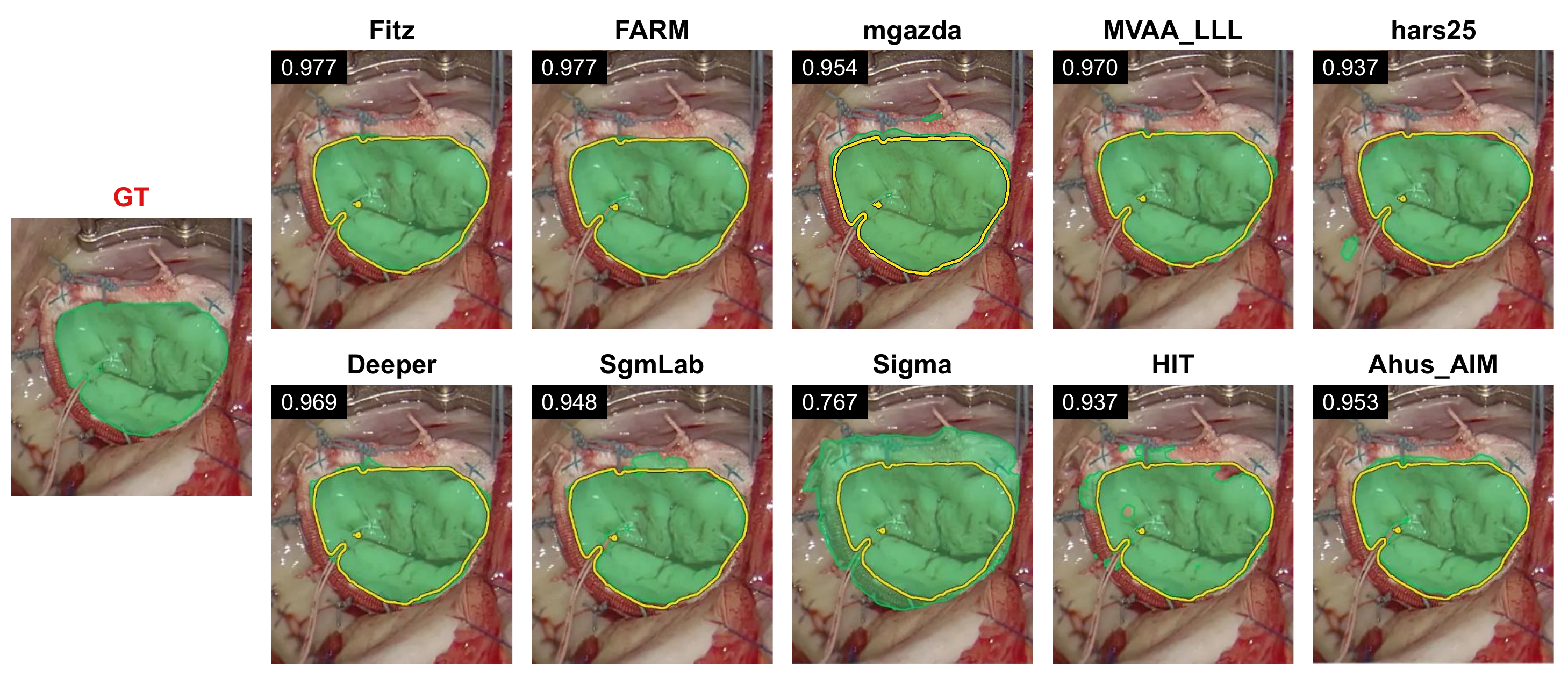}
    \caption{Qualitative comparison of Task 3 segmentation results on surgical video images. The ground truth (GT) and predictions from the participating teams are shown for a representative frame. \hlg{Green} overlays indicate predicted regions, and \hlg{yellow} contours indicate the ground truth boundaries. Numerical values indicate the Dice similarity coefficient (DSC).}
    \label{fig:task3_segmentation}
\end{figure*}

\textbf{Fig.~\ref{fig:task3_segmentation}} presents the 
qualitative segmentation results for Task~3 on a 
representative surgical video frame. Most methods 
successfully delineated the overall shape of the visible 
mitral valve, with predictions generally following the 
reference contours. The DSC ranged from 0.767 
to 0.977, with Fitz and FARM jointly achieving the highest 
value (0.977), followed by MVAA\_LLL (0.970) and Deeper 
(0.969). mgazda, Ahus\_AIM, and SgmLab achieved DSC values of 
0.954, 0.953, and 0.948, respectively, whereas hars25 and HIT 
both obtained 0.937. Sigma yielded the lowest DSC of 
0.767. Despite the relatively high DSC values achieved 
by most teams, qualitative differences were evident in 
boundary delineation and the extent of spurious 
predictions. Fitz, FARM, MVAA\_LLL, and Deeper exhibited 
relatively close alignment with the reference contours, 
whereas Sigma produced a prominent over-segmented 
region beyond the superior boundary of the target 
structure.

\subsection{Ranking Results}\label{sec:ranking}

\begin{table*}[ht]
\centering
\caption{Detailed ranking and normalized scores of the top 10 teams. The best score for each metric is highlighted in bold. \hlg{T1--T3 denote Tasks 1--3. T2 scores are for reference only; the total uses a fixed Task 2 score of 100.}}
\label{tab:top10-detailed-ranking}
\scriptsize
\setlength{\tabcolsep}{3pt}
\renewcommand{\arraystretch}{1.15}
\resizebox{\textwidth}{!}{%
\begin{tabular}{clrrrrrrrrrrrrr}
\hline
Rank & Team
& T1 DSC & T1 HD & T1 ASD
& T2 DSC & T2 HD & T2 ASD
& T3 DSC & T3 HD & T3 ASD
& T1 Score & T2 Score & T3 Score & Total Score \\
\hline
1 & Fitz
& \textbf{100.0000} & 91.1111 & \textbf{100.0000}
& 95.5556 & 95.5556 & 95.5556
& 91.1111 & 91.1111 & 73.3333
& \textbf{97.0370} & 95.5556 & 85.1852 & \textbf{94.0741} \\

2 & FARM
& 91.1111 & 86.6667 & 77.7778
& 86.6667 & 82.2222 & 57.6000
& \textbf{95.5556} & 86.6667 & \textbf{100.0000}
& 85.1852 & 75.4963 & \textbf{94.0741} & 93.0864 \\

3 & mgazda
& 95.5556 & 95.5556 & 91.1111
& 77.7778 & 73.3333 & 82.2222
& 77.7778 & 77.7778 & 77.7778
& 94.0741 & 77.7778 & 77.7778 & 90.6173 \\

4 & MVAA\_LLL
& 57.6000 & 57.6000 & 48.0000
& 57.6000 & 33.6000 & 68.8889
& 82.2222 & \textbf{100.0000} & 91.1111
& 54.4000 & 53.3630 & 91.1111 & 81.8370 \\

5 & hars25
& 86.6667 & \textbf{100.0000} & 86.6667
& \textbf{100.0000} & \textbf{100.0000} & \textbf{100.0000}
& 55.2000 & 50.4000 & 43.2000
& 91.1111 & \textbf{100.0000} & 49.6000 & 80.2370 \\

6 & Deeper
& 24.0000 & 82.2222 & 95.5556
& 19.2000 & 24.0000 & 19.2000
& 86.6667 & 64.4444 & 57.6000
& 67.2593 & 20.8000 & 69.5704 & 78.9432 \\

7 & SgmLab
& 55.2000 & 64.4444 & 64.4444
& 64.4444 & 55.2000 & 52.8000
& 64.4444 & 73.3333 & 68.8889
& 61.3629 & 57.4815 & 68.8889 & 76.7506 \\

8 & HIT
& 77.7778 & 77.7778 & 73.3333
& 45.6000 & 28.8000 & 43.2000
& 48.0000 & 45.6000 & 55.2000
& 76.2963 & 39.2000 & 49.6000 & 75.2988 \\

9 & Sigma
& 82.2222 & 33.6000 & 50.4000
& 16.8000 & 14.4000 & 14.4000
& 60.0000 & 68.8889 & 82.2222
& 55.4074 & 15.2000 & 70.3704 & 75.2593 \\

10 & Ahus\_AIM
& 21.6000 & 55.2000 & 28.8000
& 33.6000 & 50.4000 & 31.2000
& 68.8889 & 95.5556 & 86.6667
& 35.2000 & 38.4000 & 83.7037 & 72.9679 \\
\hline
\end{tabular}%
}
\end{table*}

\begin{figure*}[t]
    \centering
    \includegraphics[width=0.95\textwidth]{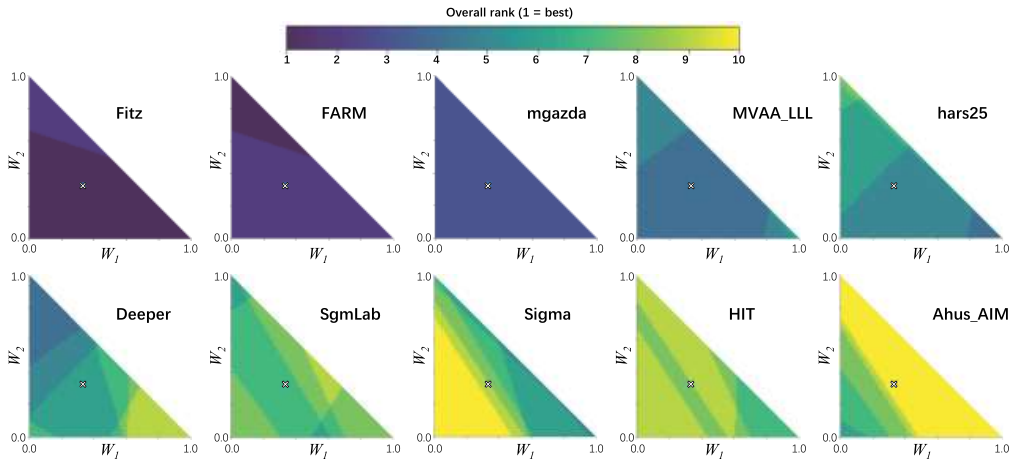}
    \caption{Sensitivity analysis of overall team rankings under different metric-weighting configurations. The ten subplots illustrate the ranking variations of the corresponding teams across the feasible weight space. The horizontal and vertical axes represent the weights assigned to DSC ($W_1$) and ASD ($W_2$), respectively, while the HD weight is defined as $W_3=1-W_1-W_2$. The colour scale represents the overall ranking, ranging from 1 (best) to 10 (worst). The cross marker indicates the original equal-weight configuration ($W_1=W_2=W_3=1/3$). All rankings were calculated based on the weighted scores of Tasks 1 and 3, with Task 2 assigned a fixed score of 100.}
    \label{fig:ranking_sensitivity}
\end{figure*}

\textbf{Table~\ref{tab:top10-detailed-ranking}} presents the detailed rankings and normalized scores of the top 10 teams across the three tasks. Only the results of Tasks~1 and~3 were used to differentiate teams in the final ranking, with Task~2 assigned a fixed score of 100 for all teams. The overall score was calculated as the arithmetic mean of the two task-specific scores and this fixed contribution. Fitz ranked first overall with a total score of 94.07, achieving the highest score in Task~1 (97.04) and a competitive score in Task~3 (85.19). FARM secured second place with 93.09, demonstrating the strongest performance in Task~3 (94.07). mgazda ranked third with 90.62, followed by MVAA\_LLL (81.84), \hlg{hars25} (80.24), Deeper (78.94), and SgmLab (76.75). \hlg{Sigma} and HIT obtained closely matched overall scores of 75.26 and 75.30, respectively, while Ahus\_AIM ranked tenth with 72.97. 

To assess the robustness of the overall ranking to different metric-weighting strategies, we conducted a sensitivity analysis by varying the relative contributions of DSC, ASD, and HD scores. Specifically, the weights were defined as $W_1$, $W_2$, and $W_3=1-W_1-W_2$, corresponding to DSC, ASD, and HD, respectively, subject to $W_1,W_2,W_3\in[0,1]$ and $W_1+W_2+W_3=1$. The weighted task-level scores were recalculated for Tasks 1 and 3, while Task 2 retained its fixed score of 100. The overall score was subsequently calculated as $\mathrm{Total\ Score}=(T_1+100+T_3)/3$. We systematically evaluated 5,151 feasible weight combinations using a grid interval of 0.01 and recalculated the overall scores and rankings of the top 10 teams for each combination.

\textbf{Fig.~\ref{fig:ranking_sensitivity}} illustrates the ranking variations of the 10 teams across the feasible weight space, with each subplot representing an individual team. The horizontal and vertical axes represent the weights assigned to DSC ($W_1$) and ASD ($W_2$), respectively, while the HD weight ($W_3$) is determined by the remaining weight. The colour intensity indicates the overall ranking of each team, with rank 1 representing the highest-performing team. The cross marker indicates the original equal-weight setting ($W_1=W_2=W_3=1/3$).

The results demonstrated that the overall ranking was relatively robust to variations in metric weights, particularly among the top-performing teams. Fitz consistently ranked within the top two positions and achieved the highest overall rank in 82.84\% of the evaluated weight combinations, followed by FARM, which ranked first in 17.16\% of combinations. Notably, mgazda consistently maintained a position within the top three across all evaluated weight configurations. In contrast, teams ranked lower in the baseline evaluation exhibited greater ranking variability, with Sigma showing the widest ranking range (4th--10th). Other teams, including MVAA\_LLL, hars25, Deeper, SgmLab, HIT, and Ahus\_AIM, also exhibited varying degrees of ranking sensitivity. These findings indicate that although the relative ordering of some teams depends on the assigned metric weights, the leading teams demonstrate strong ranking stability.

\section{Discussion}
Accurate segmentation of the mitral valve (MV) is essential for quantitative anatomical assessment, patient-specific intervention planning, and image-guided cardiac procedures. Its clinical utility depends on the reliable delineation of thin, geometrically complex, and deformable valvular structures across different imaging modalities and acquisition conditions. Although automated approaches have advanced MV segmentation in cardiac CT and echocardiography, most existing methods have been developed for individual imaging modalities, leaving their relative strengths and limitations across complementary imaging settings insufficiently investigated. Furthermore, the extension of automated MV segmentation to intraoperative surgical videos introduces additional challenges associated with tissue deformation, instrument occlusion, and partial anatomical visibility. The Mitral Valve Anatomy Analysis (MVAA) challenge was established to address these gaps by providing a unified benchmarking framework across cardiac CT, three-dimensional transesophageal echocardiography (3D TEE), and intraoperative surgical videos. In this study, we systematically analysed the participating methods, focusing on segmentation performance, architectural designs, learning strategies, and modality-specific optimization techniques. The findings provide insights into the development of accurate and generalizable MV segmentation approaches across diverse cardiac imaging scenarios. The main findings are as follows: (1) Segmentation performance varied across imaging modalities and evaluation metrics, indicating that the effectiveness of an approach in one modality does not necessarily translate to other imaging settings. (2) Volumetric segmentation approaches predominantly relied on nnU-Net-based architectures and their variants, whereas surgical video segmentation exhibited greater architectural diversity, with increasing adoption of pretrained visual foundation models and transformer-based frameworks. (3) Semi-supervised learning and pseudo-label-based self-training were widely adopted to exploit unlabelled data in CT and surgical video segmentation, \hlg{although their benefit could not be isolated across teams}. (4) \hlg{Several teams incorporated} anatomical prior knowledge and boundary-aware optimization \hlg{to preserve} the geometric integrity of thin mitral valve structures, whereas surgical video segmentation required more flexible prediction and refinement strategies to accommodate tissue deformation, instrument occlusion, and disconnected regions caused by partial visibility. Collectively, these findings highlight the importance of combining effective visual representations, annotation-efficient learning, and anatomy-aware optimization to advance robust and clinically relevant multimodal MV segmentation.

\subsection{Unique Contributions of MVAA}
\label{sec:unique_contributions}

MVAA advances automated mitral valve (MV) analysis by 
bringing together previously fragmented research efforts 
within a unified multimodal benchmarking framework. 
To the best of our knowledge, it is the first dedicated 
international challenge to systematically evaluate MV 
segmentation across three complementary cardiac imaging 
modalities: cardiac computed tomography (CT), three-dimensional 
transesophageal echocardiography (3D TEE), and intraoperative 
surgical videos. Previous studies have predominantly focused 
on individual modalities. CT-based approaches have investigated 
anatomical modelling, valve extraction, and geometry-aware 
segmentation 
\citep{ionasec2010patient,masuda2024cnn,zheng2024automatic}, 
whereas echocardiographic studies have primarily addressed 
leaflet and annular segmentation through atlas-based methods, 
deep learning, and semi-supervised learning 
\citep{pouch2014fully,CarPat_DeepMitral_MICCAI2021,
munafo2024deep,munafo2026automatic}. 
More recently, surgical vision research has extended automated 
MV analysis to intraoperative settings, encompassing surgical 
workflow understanding and multi-task analysis of valve 
leaflets and surgical instruments 
\citep{lan2025surgformer,mellert2026synergies}. 
Despite these advances, the different imaging modalities have 
largely been investigated independently, with no dedicated 
challenge providing a common framework for evaluating 
segmentation methods across preprocedural, echocardiographic, 
and intraoperative imaging. By integrating these complementary 
modalities, MVAA extends existing modality-specific efforts 
towards a more comprehensive assessment of MV anatomy 
throughout the cardiac intervention pathway. This unified 
setting also provides an opportunity to investigate the extent 
to which anatomical representations and learning strategies 
can be shared across imaging modalities, as well as the 
circumstances in which modality-specific adaptation remains 
necessary.

The development of such a benchmark is closely supported by 
the expansion of publicly accessible data resources. Building 
upon the 175-volume MVSeg2023 dataset for 3D TEE 
\citep{CarPat_MVSeg_MICCAI2023}, MVAA extends the available 
resources by introducing additional CT and intraoperative 
surgical video datasets. The CT collection integrates previously 
published annotated volumes with newly curated expert 
annotations from an independent clinical centre and a large 
unlabelled cardiac CT cohort, providing opportunities to 
investigate semi-supervised learning and cross-centre 
generalization. In particular, the inclusion of independently 
annotated cases from a second institution extends the evaluation 
beyond the original publicly available CT cohort. The surgical 
video dataset further broadens the scope of MV segmentation 
research by providing 1,690 de-identified frames from 102 
patients undergoing thoracoscopic cardiac valve surgery, 
encompassing both manually annotated and unlabelled samples. 
Importantly, patient-level data partitioning ensures that 
frames from the same patient or surgical recording are not 
shared across the training, validation, and test sets, 
providing a more rigorous setting for evaluating generalization 
to unseen surgical cases. This resource complements previous 
surgical video datasets \citep{lan2025surgformer}, which primarily focused on surgical 
workflow recognition and anticipation, and the smaller 
stereo-endoscopic cohort investigated in MiTriSurv for 
multi-task surgical vision \citep{mellert2026synergies}. 
Rather than replacing these modality-specific resources, 
MVAA builds upon them and broadens their scope by bringing 
CT, 3D TEE, and surgical video data into a common challenge 
structure. The resulting combination of annotated and 
unlabelled data provides a valuable foundation for investigating 
annotation-efficient learning, anatomical segmentation, and 
generalization across heterogeneous clinical imaging conditions.

Beyond data and benchmark development, MVAA provides an 
opportunity to examine whether a common modelling framework 
can support MV segmentation across fundamentally different 
imaging modalities. This direction is exemplified by 
MVAA-UniSeg, developed by the overall winning team, which 
explores shared representation learning between cardiac CT 
and 3D TEE through a query-conditioned universal architecture 
with modality-specific task conditioning 
\citep{WuHan_MVAAUniSeg_MICCAISAT2026}. 
Instead of treating each volumetric modality as an entirely 
independent segmentation problem, the approach investigates 
whether shared anatomical representations can facilitate 
knowledge transfer while preserving modality-dependent 
feature extraction. Notably, the same strategy did not 
translate directly to intraoperative surgical videos, for 
which the team retained a dedicated \hlg{frame-based} 
segmentation expert rather than incorporating video into 
the shared volumetric network. \hlg{In the team's validation ablation, a three-task network reached a video DSC of 0.532, against 0.829 for a frame expert that was not part of the submission, whereas joint CT--TEE training gave small gains (0.864 against 0.862 for CT; 0.862 against 0.852 for TEE)}~\citep{WuHan_MVAAUniSeg_MICCAISAT2026}. The resulting system therefore 
combines cross-modal representation learning for CT and 
3D TEE with a modality-specific visual model for surgical 
video, providing an integrated solution across all three 
challenge tasks. This \hlg{single-team result suggests that} shared anatomical representations may 
facilitate knowledge transfer between related volumetric 
modalities, but differences in image formation, dimensionality, 
and visual characteristics can make modality-specific 
architectures more appropriate for other imaging settings. 
In this respect, MVAA provides not only a comparative 
evaluation of existing segmentation methods but also an 
empirical basis for investigating the balance between 
cross-modal knowledge sharing and modality-specific 
representation learning. Together with the diverse 
methodological developments emerging from the participating 
teams, these contributions establish MVAA as a foundation 
for reproducible multimodal MV segmentation research and 
provide new directions towards anatomically faithful, 
annotation-efficient, and clinically relevant cardiac 
image analysis.

\subsection{Architectural Design and Transfer Learning}
\label{sec:discussion_architecture}

The architectural patterns observed in MVAA suggest a modality-dependent relationship between image representation and segmentation strategy. For volumetric cardiac CT and 3D TEE, convolutional encoder--decoder architectures, particularly nnU-Net-based frameworks, remained widely adopted among the participating teams. Their hierarchical feature extraction, multiscale decoding, and data-adaptive preprocessing provide a practical framework for capturing three-dimensional anatomical context while retaining local spatial information. This is particularly relevant to MV segmentation, where the leaflets are thin structures occupying a small proportion of the image volume, making accurate boundary delineation sensitive to spatial resolution and feature downsampling. The widespread adoption of nnU-Net-based methods is also consistent with the effectiveness of self-configuring segmentation pipelines, which jointly adapt preprocessing, spatial resolution, training configurations, and post-processing to the target dataset \citep{isensee2021nnunet}.

In contrast, surgical video segmentation exhibited greater architectural diversity, with widespread adoption of pretrained visual encoders, including DINO-family models and SAM-based architectures. These approaches leverage transferable visual representations to accommodate substantial variations in illumination, tissue appearance, surgical instruments, and viewing conditions, particularly when only a limited number of annotated frames are available. For example, Fitz combined pretrained convolutional models with a DINOv2-based dense prediction model, whereas FARM adapted SAM3 through low-rank adaptation (LoRA) and subsequent pseudo-label-based retraining \citep{WuHan_MVAAUniSeg_MICCAISAT2026,XuJie_From_MICCAISAT2026}. These solutions illustrate different strategies for transferring general-purpose visual representations to the specific requirements of intraoperative MV segmentation. Nevertheless, pretrained encoders alone do not guarantee accurate segmentation; their effectiveness also depends on task-specific adaptation, dense prediction heads, and the availability and quality of supervision.

Importantly, the frequency with which particular architectures were adopted should not be interpreted as evidence of their intrinsic superiority. The observed performance differences across teams reflect the combined effects of network architecture, pretrained representations, supervision strategies, data augmentation, model ensembling, and post-processing, none of which were independently controlled across submissions. Consequently, the benchmark does not establish a universally optimal architecture; rather, it highlights the importance of matching representation learning and segmentation strategies to the characteristics of each imaging modality and the available training data.

Model ensembling further illustrates the importance of complementary learning strategies beyond individual backbone selection. Complementarity may arise from differences in architectural design, training objectives, augmentation strategies, or prediction characteristics, even when individual models share similar encoders. For instance, Fitz combined convolutional models trained with different consistency-learning strategies with a transformer-based model \citep{WuHan_MVAAUniSeg_MICCAISAT2026}. The team reported that combining less-correlated models improved distance-based metrics more effectively than strengthening individual ensemble members. However, additional ensemble members also increase computational and inference costs. Their practical value therefore depends on whether the complementary information they provide yields sufficient improvements in segmentation accuracy and boundary delineation to justify the additional computational requirements.

\subsection{Semi-Supervised Learning Strategies}
\label{sec:discussion_semisupervised}

Annotation scarcity was addressed through several 
complementary uses of unlabelled data, including online 
consistency learning, offline pseudo-label self-training, 
and self-supervised pretraining. These approaches reduce 
dependence on manual annotations through different 
mechanisms. Online consistency learning encourages 
predictions to remain stable under appropriate 
perturbations, while offline self-training allows generated 
masks to be screened before they are incorporated into 
subsequent training. Self-supervised pretraining instead 
learns representations from the images themselves without 
treating predicted segmentation masks as reference 
annotations. The consistency-based approaches developed 
for MVAA extend principles established by FixMatch and 
UniMatch, in which predictions from weakly perturbed 
inputs supervise more strongly perturbed views 
\citep{sohn2020fixmatch,yang2023revisiting}. Their 
application to valve segmentation introduces an additional 
requirement: the perturbations and supervision must 
preserve information about thin and sometimes poorly 
resolved anatomical boundaries.

\hlg{All eight teams that used pseudo-labels for CT filtered them for reliability.} MVAA\_LLL combined prediction 
agreement, boundary confidence, and geometric screening 
before incorporating a pseudo-label-trained member into 
its supervised ensemble. Its development analysis 
indicated that replacing additional supervised members 
did not provide additive benefits. FARM addressed 
prediction reliability through online confidence filtering, 
excluding uncertain voxels from the unsupervised 
objective \citep{LiYil_Mitral_MICCAISAT2026,XuJie_From_MICCAISAT2026}. These 
strategies operate at different stages of training but 
respond to the same concern: errors generated by an 
imperfect model can become reinforced when its 
predictions are reused as supervision. For thin leaflets, 
this risk extends beyond gross localisation failures to 
systematic omissions or displacements along the boundary. 
Selective supervision and appropriate weighting of 
pseudo-label losses therefore provide ways to retain 
useful information while limiting the propagation of 
uncertain predictions.

The balance between reliability and diversity becomes 
particularly important in surgical video. Additional 
frames may expose the model to new patients, instruments, 
viewing conditions, and tissue appearances, but may also 
introduce observations that differ substantially from 
the labelled examples. The participating approaches 
combined confidence-guided consistency learning with 
task-specific representations or filtered pseudo-label 
retraining, illustrating different strategies for exploiting 
the unlabelled video pool 
\citep{WuHan_MVAAUniSeg_MICCAISAT2026,XuJie_From_MICCAISAT2026,LiYil_Mitral_MICCAISAT2026}. 
These findings motivate considering pseudo-label quality 
and data coverage together. Highly conservative filtering 
may reduce erroneous supervision while repeatedly 
excluding ambiguous leaflet edges or uncommon 
appearances, leaving precisely the difficult cases 
insufficiently represented during training.

\subsection{Anatomical Fidelity under Artefacts and Partial Visibility}
\label{sec:discussion_anatomy}

The thin, curved, and deformable geometry of the MV makes 
anatomical fidelity a requirement that extends beyond 
accurate foreground localisation. Regional overlap, 
average surface displacement, and isolated distant 
errors capture different aspects of segmentation quality. 
Predictions with similar Dice similarity coefficients 
(DSC) can therefore differ in their delineation of free 
edges, preservation of leaflet continuity, or inclusion 
of spurious regions. This distinction is consistent with 
established concerns about using individual segmentation 
metrics without considering the anatomical properties 
and intended use of the predictions 
\citep{reinke2024metrics}. In MVAA, it motivates 
analysing how each methodological component addresses 
a specific error, rather than interpreting all improvements 
in overlap or surface distance as equivalent evidence 
of anatomical accuracy.

The participating methods introduced anatomical 
information at different stages of the segmentation 
pipeline. The CT approach of \citet{GazMat_GeometryAware_MICCAISAT2026} 
supplied multiscale derivative and sheetness features 
to make the local geometry of the leaflets explicit 
at the input level. Other methods incorporated 
boundary-sensitive objectives or constrained refinement. 
Ahus\_AIM combined pixel-, region-, and boundary-level 
supervision, while \hlg{Sigma} used a local recovery 
module to restore candidate foreground voxels near 
an existing CT segmentation. The latter was designed 
specifically to recover false-negative boundary regions 
and could not remove false-positive voxels from the 
primary mask. These examples illustrate the importance 
of aligning refinement with the error it is intended to 
correct. Related work in BEAT incorporated distance- 
and topology-based supervision during training, providing 
another route for encouraging geometric consistency 
without adding the corresponding components to 
inference \citep{RegAth_BEAT_MICCAISAT2026}.

The interpretation of post-processing is equally 
important. Removing a distant false-positive component 
can substantially reduce HD without improving the 
delineation of the main leaflet surface. Conversely, 
a local boundary correction may improve ASD while 
leaving the most distant error unchanged. The 
ReGate-MV study provides a relevant example: its 
matched comparisons attributed improvements in 
overlap and ASD to probability composition, whereas 
connected-component repair reduced HD 
\citep{LiYin_ReGateMV_MICCAISAT2026}. These findings suggest that 
surface-based evaluation should be accompanied by 
inspection of the underlying error patterns. They also 
support reporting the effects of refinement and component 
filtering separately, so that improved scores can be 
related to changes in anatomical localisation, boundary 
placement, or false-positive suppression.

Anatomical constraints must nevertheless remain 
consistent with what is visible and how the target is 
annotated. A continuous anatomical structure can appear 
as several disconnected regions in a surgical image 
when instruments obscure intervening tissue. Retaining 
only the largest component can therefore remove valid 
visible regions, while enforcing a complete shape can 
introduce unsupported foreground predictions behind 
an occluder. The final pipelines reflected this distinction: 
Ahus\_AIM omitted morphological and connected-component 
filtering for surgical frames, while \hlg{Sigma} removed 
small components only when their prediction confidence 
was also low~\citep{CheSid_ModalitySpecific_MICCAISAT2026}. Instrument copy-paste augmentation~\citep{GazMat_GeometryAware_MICCAISAT2026,FagEir_Multimodal_MICCAISAT2026} 
provides a complementary example, because the training 
masks must be updated to remove valve pixels newly 
covered by pasted instruments. Such designs preserve 
the distinction between segmenting visible anatomy 
and reconstructing hidden anatomy, which requires 
additional evidence and a different evaluation target.

\subsection{\texorpdfstring{\hlg{Limitations}}{Limitations} and Future Prospects}
Despite the contributions of MVAA, several limitations remain 
and point towards important directions for future research. First, the three imaging modalities were collected from 
independently constructed patient cohorts, without paired 
CT, 3D TEE, and intraoperative surgical videos from the 
same individuals. Consequently, the current benchmark 
evaluates segmentation performance within each modality 
but cannot directly assess whether anatomical information 
extracted from preprocedural imaging can be transferred 
to intraoperative guidance for the corresponding patient. 
This limitation is particularly relevant to patient-specific 
intervention planning, where the three-dimensional anatomy 
reconstructed from preoperative CT or 3D TEE could 
potentially provide spatial constraints for identifying and 
localising the MV during surgery. Establishing longitudinal, 
patient-matched multimodal datasets would enable the 
development of cross-modal anatomical registration and 
knowledge-transfer methods, allowing preoperative 
three-dimensional reconstructions to be aligned with 
intraoperative observations. Such datasets could further 
support the investigation of image-to-image registration, 
anatomical correspondence estimation, and uncertainty-aware 
fusion of preoperative and intraoperative information, 
ultimately facilitating patient-specific surgical navigation. Second, the current surgical video dataset consists of 
conventional two-dimensional RGB frames without calibrated 
depth information or corresponding three-dimensional 
anatomical reconstructions. Although frame-based segmentation 
can identify the visible portions of the MV, it cannot 
directly recover the three-dimensional geometry, depth, 
or spatial configuration of the exposed valve. Consequently, 
the segmented regions cannot be directly registered to 
preoperative three-dimensional CT or TEE reconstructions 
for spatially consistent intraoperative guidance. This 
represents an important gap between anatomical segmentation 
and practical surgical navigation. Future datasets should 
incorporate depth-enabled stereo-endoscopic imaging, 
calibrated camera parameters, and, where feasible, 
synchronized video and three-dimensional anatomical 
information. Stereo reconstruction, structure-from-motion, 
and simultaneous localization and mapping (SLAM) could 
provide additional geometric information for recovering 
the spatial configuration of the surgical field. Combined 
with patient-specific preoperative models, these developments 
could support three-dimensional anatomical registration, 
dynamic tracking of the MV, and augmented-reality 
visualization of patient-specific structures during surgery. Third, the physical units of the surface-based evaluation 
metrics differ between the volumetric and video tasks. 
For CT and 3D TEE, HD and ASD are calculated in 
millimetres using the available voxel-spacing information, 
providing estimates of anatomical boundary discrepancies 
in physical space. In contrast, the corresponding metrics 
for surgical video are expressed in pixels because the 
dataset does not contain camera calibration, depth 
measurements, or reliable physical-scale references. 
Pixel-based distances therefore quantify discrepancies 
in image coordinates rather than actual anatomical 
distances. Their physical interpretation depends on 
factors such as camera-to-target distance, optical 
magnification, viewing angle, and image resolution. 
Accordingly, segmentation errors reported in pixels 
should not be directly compared with those reported 
in millimetres, nor should pixel-level improvements be 
interpreted as equivalent improvements in physical 
anatomical accuracy. Future data collection should 
incorporate camera calibration, stereo depth, and 
suitable scale references, enabling the conversion of 
image-space distances into physically meaningful 
measurements where geometrically justified. \hlg{Fourth, the labelled training sets for CT (27 volumes) and video (180 frames from six patients) were small, and the labelled data came from two centres and one centre, respectively, so generalization beyond these centres remains untested.} Finally, the submitted methods differed simultaneously in architectures, pretraining, data augmentation, supervision, and inference strategies. The independent contribution of individual methodological components therefore cannot be established from the challenge results alone. Controlled ablation studies, computational-efficiency analysis, and prospective clinical evaluation will be necessary to determine the effectiveness and practical applicability of these approaches.

\section{Conclusion}\label{sec:con}
This study presents a comprehensive post-challenge analysis of MVAA, examining the performance and methodological characteristics of automated mitral valve segmentation across three complementary cardiac imaging modalities. \hlg{No team used a single network for all three tasks, and most pipelines were} tailored to modality-specific image characteristics, anatomical complexity, and annotation availability. Volumetric segmentation \hlg{relied mainly on} established convolutional architectures and anatomically informed refinement, whereas intraoperative video analysis places greater emphasis on transferable visual representations, pretrained foundation models, and flexible approaches to partial anatomical visibility. \hlg{Unlabelled data were widely used, but their benefit was tested only in within-team ablations.} Beyond benchmarking segmentation performance, MVAA provides methodological insights into developing robust and generalizable MV analysis systems, emphasizing the importance of balancing anatomical localisation, boundary accuracy, and robustness to pathological variation and imaging artefacts. Future progress will require patient-matched multimodal datasets, depth-aware intraoperative imaging, anatomically consistent annotations, and prospective clinical validation. By establishing a reproducible benchmark across complementary cardiac imaging modalities and characterizing the methodological challenges associated with each modality, MVAA provides a foundation for future research towards anatomically consistent and clinically relevant automated mitral valve analysis.

\section*{CRediT Authorship Contribution Statement}

Jieyun Bai contributed to Conceptualization, Data Curation, 
Formal Analysis, Investigation, Methodology, Project Administration, 
Supervision, Validation, Visualization, Writing--Original Draft, 
and Writing--Review \& Editing. Han Wu, Dinggang Shen, Jie Xu, Bowen Guo, Yi Guo, Yuanyuan Wang, Zeju Li, 
Matej Gazda, David Paik, Zhuohang Li, Hongshun Ling, Harshit Agrawal, 
Yue Qi, Xin Yang, Asuka Shin, Kazuyuki Inoue, Sida Chen, Bo Du, 
Hui Xu, Yue Zhao, Eirik Fagerbakke, Arian Ranjbar, Junxiao Chen, 
Sanket Kachole, Spyridon Bakas, Zi Yang, Yu Fu, Sidratul Montaha, 
Nilanjan Ray, Xinyu Yang, Shunsuke Kikuchi, Han Xu, Roland Eils, 
Yingfa Li, Yu Gu, Julia Mellert, Anja Hennemuth, Jiansong Zhang, 
Linlin Shen, Durgesh Kumar Singh, Anne Schistad Solberg, Donglin Yang, 
Wei Hu, Hang Yang, Daoming Lyu, Meijing Li, Yashu Liu, Runnan He, Xiuyun Liu, 
Abdul Qayyum, Steven A. Niederer, Sihan Chen, Xihe Qiu, and Jianning Chi
contributed to Methodology, Software, Formal Analysis, Investigation, 
Validation, and Writing--Review \& Editing. Rodrigo Medell\'{i}n-Robles contributed to Conceptualization, Formal Analysis, Investigation, Project Administration, Resources, Supervision, Validation, and Writing--Review \& Editing.
Jiake Li, Qinyuan Zeng, Bo Deng, Chingyi Ho, Mohamed Hammad, 
Taiping Qu, Hongkai Zhang, Xiaowei Xu, Fangyijie Wang, Kathleen Curran, 
Hua Lu, Shengjie Liao, Yufei Zhan, Yu Zhang, Mohammad Yaqub, Karim Lekadir, 
Henggui Zhang, Guang Yang, Jichao Zhao, and Xiaoshen Zhang
contributed to Conceptualization, Project Administration, Resources, 
Supervision, and Writing--Review \& Editing. Shuo Li
contributed to Writing--Review \& Editing.

\section*{Funding}
This research was supported by Natural Science Foundation of Guangdong Province (Grant No. 2025A1515220071), the National Natural Science Foundation of China (Grant No. 62671274), and European Research Council (ERC) under the European Union’s Horizon Europe Research and Innovation Programme
(AIMIX project, Grant Agreement No. 101044779).

\section*{Acknowledgements}
We sincerely thank all the organizers of the MVSeg2023 challenge for providing the publicly available 3D transesophageal echocardiography (TEE) dataset. Their valuable contribution has been instrumental in enabling the development of our multimodal mitral valve segmentation challenge (MVAA). We greatly appreciate their efforts in making this dataset available to the research community and supporting further advances in automated mitral valve analysis.

\section*{Declaration of Generative AI and AI-assisted technologies in the writing process} 
 ChatGPT (OpenAI) was used to assist with language editing, grammatical correction, and improving the clarity and readability of the manuscript. It was not used to generate or analyze research data, perform statistical analyses, or draw scientific conclusions. All AI-assisted text was critically reviewed, revised, and verified by the authors. The authors take full responsibility for the scientific content and integrity of the manuscript. All references and citations were independently checked against the original sources by the authors to ensure their accuracy and appropriateness. Claude (Anthropic) was used to assist with the revision of the manuscript. This information has been explicitly disclosed in the manuscript.  
 
\section*{Declaration of competing interest}
\hlg{Harshit} Agrawal is an employee of AIATELLA Oy, Helsinki, 
Finland. Matej Gazda and David Paik are employees of 
Laza Medical, Campbell, CA, USA. Shunsuke Kikuchi is 
an employee of Jmees Inc., Japan. Dinggang Shen serves 
as Co-CEO of Shanghai United Imaging Intelligence Co., 
Ltd., Shanghai, China. These companies had no involvement 
in the study design, data collection, data analysis, 
interpretation of the results, preparation of the manuscript, 
or the decision to submit the manuscript for publication. 
Dinggang Shen, Shuo Li, Jichao Zhao, and Guang Yang 
currently serve or have served as editors or members of 
the Editorial Board of Medical Image Analysis. Given 
their editorial roles, they had no involvement in the peer 
review of this manuscript and had no access to information 
regarding its peer review. Full responsibility for the 
editorial process was delegated to another journal editor. 
The remaining authors declare no competing interests.

\section*{Data availability} 
\begin{itemize}
    \setlength{\itemsep}{2pt}
    
    \item \textbf{Video Presentation:}
    \href{https://youtu.be/_uy07N44NE8}{YouTube}.

    \item \textbf{Datasets:}
    \href{https://drive.google.com/file/d/14WneBUBZ1X4p69tRdRzximNb0IsWuh2B/view?usp=sharing}{Labeled Data};
    \href{https://drive.google.com/file/d/1K4vFo-4pdL1_xt-8msO-32bc2aEdJ7wS/view?usp=sharing}{Unlabeled Data}.

    \item \textbf{Baseline Code:}
    \href{https://github.com/db0725/MVAA}{GitHub}.

    \item \textbf{Top 10 Teams' Source Code (Zenodo):}
    \href{https://zenodo.org/records/25433664}{Fitz},
    \href{https://zenodo.org/records/25433809}{FARM},
    \href{https://zenodo.org/records/25433895}{mgazda},
    \href{https://zenodo.org/records/25433934}{MVAA\_LLL},
    \href{https://zenodo.org/records/25433962}{\hlg{hars25}},
    \href{https://zenodo.org/records/25434265}{Deeper},
    \href{https://zenodo.org/records/25434296}{SgmLab},
    \href{https://zenodo.org/records/25434320}{Sigma},
    \href{https://zenodo.org/records/25434341}{HIT}, and
    \href{https://zenodo.org/records/25434364}{Ahus\_AIM}.

    \item \textbf{MVAA Proceedings:}
    \href{https://papers.miccai.org/miccai-2026-sat/categories/#MVAA}{MICCAI 2026 Satellite Events}.
\end{itemize}

\bibliographystyle{model2-names.bst}\biboptions{authoryear}
\bibliography{refs}
\end{document}